%% file: iclr2027_conference.tex
\documentclass{article}
\usepackage{iclr2027_conference,times}

\usepackage{amsmath,amsfonts,bm}
\input{preamble}

\usepackage{hyperref}
\usepackage{url}

\title{\modelname{}: Warp Every Angle via 3D Geometry for Reference-Guided Image Completion}

\author{
Kiet A. Nguyen\uiucaff
\qquad Aneesh Vartakavi\netflixaff
\qquad Serdar Cellat\netflixaff
\qquad Ismini Lourentzou\uiucaff \\
\uiucaff University of Illinois Urbana-Champaign
\qquad \netflixaff Netflix \\
\texttt{\{kietan2, lourent2\}@illinois.edu}
\qquad
\texttt{\{aneeshvartakavi, serdarcellat\}@gmail.com} \\[10pt]
\multicolumn{1}{c}{%
    \href{https://plan-lab.github.io/weave}{%
        \textcolor{illinoisorange}{plan-lab.github.io/weave}}}
}

\iclrfinalcopy
\begin{document}

\maketitle

\input{figures/0_teaser}

\begin{abstract}
\input{sections/0_abstract}
\end{abstract}

\input{sections/1_intro}
\input{sections/2_related_work}
\input{sections/3_method}
\input{sections/4_experiments}
\input{sections/5_conclusion}
\input{sections/6_statements}

\bibliography{iclr2027_conference}
\bibliographystyle{iclr2027_conference}

\newpage
\appendix
\input{sections/X_suppl}

\end{document}

%% file: preamble.tex
\usepackage[table,dvipsnames]{xcolor}

\usepackage{graphicx}
\usepackage{subcaption}
\usepackage{booktabs}
\usepackage{multirow}
\usepackage{wrapfig}

\usepackage{algorithm}
\usepackage{algpseudocode}

\usepackage{amssymb}
\usepackage{bbm}
\usepackage{pifont}

\usepackage{enumitem}

\usepackage{inconsolata}
\DeclareFontFamily{OMS}{zi4}{}
\DeclareFontShape{OMS}{zi4}{m}{n}{<-> ssub * cmsy/m/n}{}

\usepackage{tikz}
\usetikzlibrary{shapes.geometric,decorations.pathreplacing,positioning}

\definecolor{illinoisorange}{HTML}{FF5F05}
\definecolor{netflixred}{HTML}{E50914}
\definecolor{warpLegendPurple}{HTML}{982BDA}

\newcommand{\modelname}{\textsc{Weave}}
\newcommand{\modelnamesd}{\textsc{Weave}\textsubscript{[UN]}}

\newcommand{\tbd}{\textemdash}
\newcommand{\eg}{\textit{e.g.}}
\newcommand{\cmark}{\ding{51}}
\newcommand{\xmark}{\ding{55}}

\newcommand{\uiucaff}{
  \textsuperscript{\textcolor{illinoisorange}{\ding{170}}}
}
\newcommand{\netflixaff}{
  \textsuperscript{\textcolor{netflixred}{\ding{169}}}
}

\DeclareRobustCommand{\querysymbol}{
  \tikz[baseline=-0.5ex]{
    \node[star, star points=5, star point ratio=2.2,
          draw=black, fill=yellow, line width=0.35pt,
          inner sep=0pt, minimum size=1.8ex] {};
  }
}

\DeclareRobustCommand{\masksymbol}{
  \tikz[baseline=-0.5ex]{
    \node[rectangle, draw=none, fill=warpLegendPurple!35,
          inner sep=0pt, minimum size=1.4ex] {};
  }
}

\DeclareRobustCommand{\zoomsymbol}{
  \tikz[baseline=-0.5ex]{
    \node[rectangle, draw=warpLegendPurple, fill=none,
          line width=0.8pt,
          inner sep=0pt, minimum size=1.4ex] {};
  }
}

\definecolor{clo}{HTML}{D7191C}
\definecolor{cmid}{HTML}{FFFFBF}
\definecolor{chi}{HTML}{1A9641}

\newcommand{\mdseimg}[1]{\shortstack{\includegraphics[width=.138\linewidth]{#1}\\[-2pt]\phantom{\scriptsize $\Delta R=00.0^\circ$}}}
\newcommand{\mdseref}[2]{\shortstack{\includegraphics[width=.138\linewidth]{#1}\\[-2pt]\scriptsize #2}}
\newcommand{\mdseout}[2]{\shortstack{\includegraphics[width=.138\linewidth]{#1}\\[-2pt]\scriptsize PSNR$_{\mathrm{mask}}=#2$\,dB}}

%% file: figures/0_teaser.tex
\begin{figure}[h]
    \centering
    \vspace{-0.9cm}
    \includegraphics[width=\linewidth]{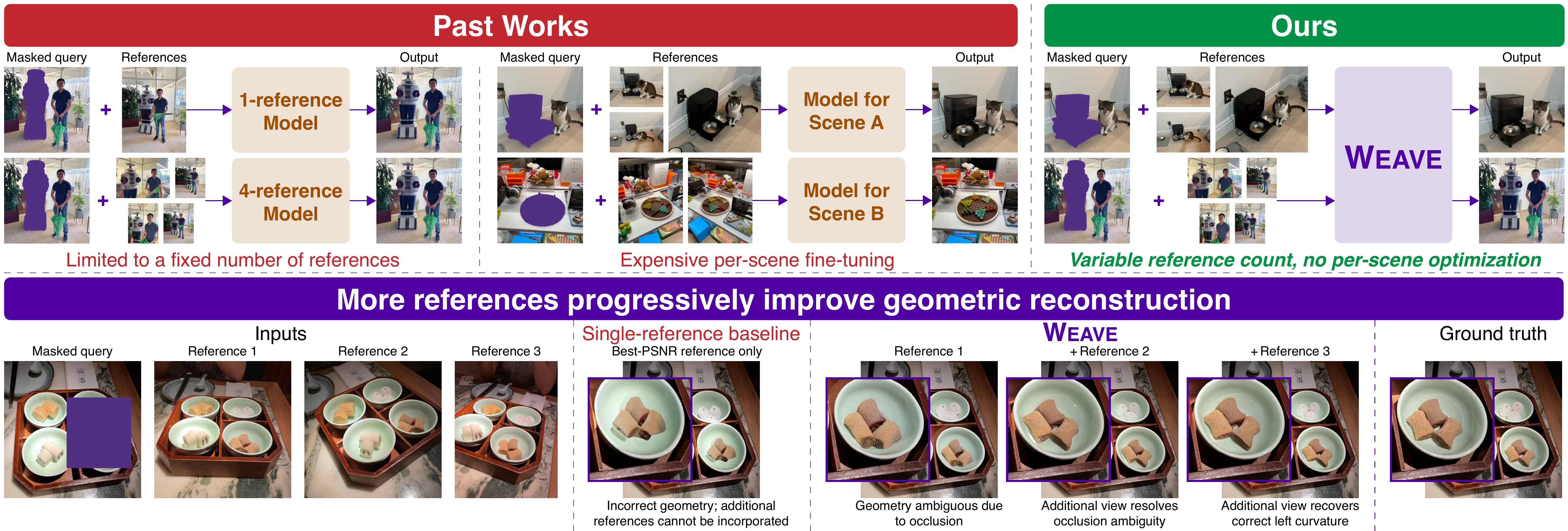}
    \vspace{-0.7cm}
    \caption{\textbf{\modelname{} enables generalized reference-guided image completion.} \emph{Top:} Unlike prior methods that use a fixed number of references or require costly per-scene optimization, \modelname{} handles variable reference counts with a single feed-forward model, achieving stronger performance at low inference cost (Table~\ref{tab:runtime}). \emph{Bottom:} Additional views provide complementary evidence, allowing \modelname{} to resolve occlusions, improve local appearance, and better recover target geometry.}
    \label{fig:teaser}
\end{figure}

%% file: sections/0_abstract.tex
Reference-guided image completion uses auxiliary views of a scene to reconstruct missing image content faithfully. Existing approaches often require per-scene optimization, pairwise alignment, or a fixed number of reference images, limiting their flexibility and practical use. We introduce \modelname{}, a feed-forward framework that supports variable numbers of references without per-scene fine-tuning. \modelname{} uses camera poses and depths predicted by a strong frozen geometry model to reproject each reference into the target view. These projections form two complementary conditioning inputs: a merged query warp (Q-Warp) providing a target-aligned estimate, and separate reference warps (R-Warps) retaining view-specific details and disagreements that merging would discard. \modelname{} combines these inputs with the original references to resolve cross-view discrepancies and synthesize the missing content. Experiments on MegaDepth and RealBench show consistent improvements with both MM-DiT and U-Net backbones. \modelname{} achieves state-of-the-art reconstruction performance on both benchmarks, outperforming scene-finetuned methods on RealBench without test-time optimization.

%% file: sections/1_intro.tex
\section{Introduction}

Conventional image completion methods produce visually convincing results, but may hallucinate scene content absent from the original image~\citep{rombach2022high, suvorov2022resolution, podell2024sdxl, gong2025onereward}. Reference-guided image completion addresses this limitation by providing the model with alternate views of the same scene, which is critical for applications requiring visual fidelity and geometric accuracy.
However, recovering exact visual fidelity is inherently challenging. Reference images are rarely captured from the target’s viewpoint, introducing parallax, scale variations, and non-linear perspective distortions across views. Furthermore, complex 3D scenes cause disocclusions and self-occlusions, leaving target regions visible in only a subset of views or hidden entirely. Handling these discrepancies requires accurate spatial correspondence and reasoning about the underlying 3D geometry across substantially different viewpoints.

Existing approaches generally follow two paradigms. Explicit geometric methods first estimate cross-view geometry (\eg, depth, camera pose) and then warp observed pixels from the reference images into the target view~\citep{zhou2021transfill,zhao2023geofill,liu2025transref}. Warping preserves reference appearance where correspondence is accurate, but becomes unreliable under occlusions, disocclusions, or geometric misalignment, particularly when target regions are not clearly visible in the references. Generative methods instead condition a diffusion model on reference images and use its learned prior to synthesize missing target content~\citep{tang2024realfill,cao2024leftrefill,liu2025corrfill}. These methods can generate plausible content despite incomplete visibility, but may misplace structures or alter scene details without spatial correspondence across viewpoints. Prior methods also introduce practical constraints. Some require per-scene optimization at test time, resulting in tens of minutes of computation for each scene~\citep{tang2024realfill,lin2026geocomplete}. Others are designed for a fixed number of reference images, limiting flexibility when the number of available views varies across scenes~\citep{cao2024leftrefill,liu2025corrfill}.

We propose \modelname{} (\underline{\textbf{W}}arp \underline{\textbf{E}}very \underline{\textbf{A}}ngle \underline{\textbf{V}}ia 3D g\underline{\textbf{E}}ometry), a feed-forward framework that uses a frozen pretrained geometry model to ground a generative denoising prior~\citep{liu2023flow,labs2024flux,labs2025flux2} in jointly estimated scene geometry.
Unlike prior work, \modelname{} supports a variable number of references without test-time fine-tuning.
We condition the generative model on two representations derived from reference-to-target correspondences. A \textit{Query Warp (Q-Warp)} merges reprojected references into a target-view estimate, providing consolidated context for the missing region. Because merging can discard source identity and conflicting observations, \textit{Reference Warps (R-Warps)} retain each reprojected reference separately, preserving view-specific details. The model jointly attends to both, using the Q-Warp for target-view context and the R-Warps to resolve ambiguity from correspondence errors, occlusions, and appearance differences.

Our dual-path conditioning generalizes across generative architectures. We instantiate \modelname{} with the FLUX.2 [klein] 4B MM-DiT backbone~\citep{labs2025flux2}, and \modelnamesd{} with Stable Diffusion 2 Inpainting~\citep{rombach2022high} for fair comparison with prior methods using the same backbone. Across the MegaDepth and RealBench benchmarks, \modelname{} achieves state-of-the-art reconstruction fidelity. On RealBench, \modelname{} surpasses the strongest scene-optimized baseline in PSNR$_\mathrm{mask}$ without per-scene optimization. Our contributions are:
\begin{itemize}[itemsep=1pt, topsep=2pt, parsep=0pt, partopsep=0pt]

\item We introduce \textbf{\modelname{}}, a feed-forward framework for reference-guided image completion that supports variable reference counts without per-scene fine-tuning.

\item Our proposed \textbf{dual-path geometric conditioning} combines a merged Q-Warp with per-reference R-Warps to preserve complementary and conflicting observations.

\item Our framework generalizes across backbones. Both MM-DiT and U-Net instantiations improve reconstruction on MegaDepth and RealBench, with \modelname{} achieving state-of-the-art masked-region PSNR on RealBench, surpassing scene-optimized methods.

\end{itemize}

%% file: sections/2_related_work.tex
\section{Related Work}
\label{sec:related_work}

\noindent \textbf{Reference-Guided Image Completion.}
Early pixel transport methods geometrically warp reference pixels~\citep{zhou2021transfill,zhao2023geofill}, while TransRef~\citep{liu2025transref} learns to align and fuse reference features. Among diffusion methods, RealFill~\citep{tang2024realfill} adapts the model per scene, while BlipFill~\citep{wang2024blipfill} uses averaged BLIP-2 subject embeddings to guide subject-specific fine-tuning. LeftRefill~\citep{cao2024leftrefill} avoids test-time optimization but requires a trained checkpoint for each fixed reference count; CorrFill~\citep{liu2025corrfill} keeps model weights fixed but optimizes latents during sampling. For human completion across pose changes, CompleteMe~\citep{tsai2025completeme} uses human-specific training and reference masks. GeoComplete~\citep{lin2026geocomplete} combines geometry with diffusion through projected point-cloud conditioning, but retains per-scene fitting.
In contrast, \modelname{} supports variable reference counts with a single model, generalizing across different domains without per-scene fitting or human-specific supervision.

\noindent \textbf{Geometry-Guided Image Generation.}
A broader line of research integrates 3D structure into generative models to improve cross-view consistency. Epipolar attention restricts cross-view attention to candidate correspondences along epipolar lines~\citep{huang2024epidiff,kant2024spad}; these geometric constraints also enable training-free retrieval of reference features to guide novel-view synthesis~\citep{ye2025synthesizing}. Other methods optimize 3D scenes using 2D inpainting priors~\citep{mirzaei2023spin,chen2024mvip}, with RefFusion~\citep{mirzaei2024reffusion} and IMFine~\citep{shi2025imfine} additionally adapting diffusion models to each scene. GenWarp~\citep{seo2024genwarp} uses warped coordinate embeddings to guide attention over unwarped source features for single-image novel-view synthesis.
However, epipolar-based approaches assume specified camera poses for view synthesis, while scene-based methods require per-scene optimization.
\modelname{} instead uses geometry jointly estimated from the masked target and references by a frozen pretrained model to reproject multiple references into the target view, enabling feed-forward completion without scene optimization.

\noindent \textbf{Feed-Forward Geometry Estimation.}
Recent work makes cross-view geometry more accessible through feed-forward 3D prediction. 
DUSt3R~\citep{wang2024dust3r} predicts pairwise pointmaps followed by global alignment, while MASt3R~\citep{leroy2024grounding} adds dense matching and metric-scale predictions. Fast3R~\citep{yang2025fast3r} processes multiple views jointly, and VGGT~\citep{wang2025vggt} jointly predicts cameras, depth, pointmaps, and tracks. VGGT-$\Omega$~\citep{wang2026vggt} simplifies this architecture to predict cameras and depth more efficiently. These models recover geometry but do not address how incomplete or conflicting projections should guide image completion. \modelname{} uses pretrained 3D information to align reference observations and a generative prior to correct unreliable projections and fill gaps in reference coverage.

%% file: sections/3_method.tex
\section{Method}
\label{sec:method}
Our goal is to recover missing content in a partially observed target image using reference views of the same scene.
As shown in Fig.~\ref{fig:arch}, \modelname{} uses geometry predicted by a frozen pretrained model to reproject reference observations into the target frame, providing aligned evidence for generation.

Formally, let $\mathbf{I}_0 \in \mathbb{R}^{3 \times H_0 \times W_0}$ denote the target image and $\mathbf{M} \in \{0,1\}^{H_0 \times W_0}$ a binary mask, where $\mathbf{M}=1$ indicates the unknown region; the observed target is thus
$
\mathbf{I}_0^{m}
=
\mathbf{I}_0 \odot (\mathbf{1}-\mathbf{M})
\in \mathbb{R}^{3 \times H_0 \times W_0}
$. We are also given $N$ reference images $\{\mathbf{I}_j\}_{j=1}^{N}$ depicting the same scene from different viewpoints, where
$
\mathbf{I}_j \in \mathbb{R}^{3 \times H_j \times W_j}
$.
The number of available references $N$ may vary across examples and between training and inference. We train a completion model $\mathcal{F}_{\theta}$ that predicts
\begin{equation}
\hat{\mathbf{I}}_0
=
\mathcal{F}_{\theta}
\left(
\mathbf{I}_0^{m},
\mathbf{M},
\{\mathbf{I}_j\}_{j=1}^{N}
\right)
\in \mathbb{R}^{3 \times H_0 \times W_0}.
\end{equation}
The completed image should preserve the observed target pixels,
$
(\mathbf{1}-\mathbf{M}) \odot \hat{\mathbf{I}}_0
\approx
(\mathbf{1}-\mathbf{M}) \odot \mathbf{I}_0,
$
while recovering the underlying scene appearance within the masked region $\mathbf{M} \odot \hat{\mathbf{I}}_0$.

\subsection{\modelname{} Overview}
\label{sec:method:model}

\noindent \textbf{Geometry estimation.}
We jointly estimate the geometry of the masked target and all $N$ reference views using a frozen pretrained geometry foundation model. Given $\{\mathbf{I}_0^{m},\mathbf{I}_1,\ldots,\mathbf{I}_N\}$, the geometry encoder $\Phi$ predicts an extrinsic matrix $\mathbf{E}_j=[\mathbf{R}_j\,|\,\mathbf{t}_j]\in\mathbb{R}^{3\times4}$, an intrinsic matrix $\mathbf{K}_j\in\mathbb{R}^{3\times3}$, and a dense metric depth map $\mathbf{D}_j\in\mathbb{R}^{H_j\times W_j}$ for every frame:
\begin{equation}
\left\{
(\mathbf{E}_j,\mathbf{K}_j,\mathbf{D}_j)
\right\}_{j=0}^{N}
=
\Phi\left(
\mathbf{I}_0^{m},
\mathbf{I}_1,\ldots,\mathbf{I}_N
\right).
\label{eq:phi}
\end{equation}
The target remains masked, with reference-to-mask attention blocked in $\Phi$ to prevent leakage; the pretrained encoder estimates geometry for all views in one forward pass.

\input{figures/3_arch}

\noindent \textbf{Dual-path conditioning.}
Using the estimated geometry, we construct two complementary target-aligned
conditioning representations. Our \emph{reference warps} (\textbf{R-Warps}) independently
reproject each reference into the target frame while preserving its
view-specific evidence. Keeping these projections separate allows the generator
to compare observations across views when estimated correspondences disagree.
Concretely, for each reference view $j$, we use its predicted depth to back-project every
pixel through the source camera, transform the resulting 3D point into the
target camera frame using the relative pose derived from $\mathbf{E}_j$ and
$\mathbf{E}_0$, and project it through the target intrinsics $\mathbf{K}_0$.
Forward splatting with a z-buffer retains the nearest point when multiple
pixels from the same reference map to the same target location. We write this
operation as
\begin{equation}
(\mathbf{W}_j,\mathbf{C}_j,\mathbf{Z}_j)
=
\operatorname{Warp}\left(
\mathbf{I}_j
\,\middle|\,
\mathbf{D}_j,
\mathbf{K}_j,
\mathbf{K}_0,
\mathbf{R}_{0j},
\mathbf{t}_{0j}
\right),
\qquad j\in\{1,\ldots,N\},
\label{eq:warpop}
\end{equation}
where $\mathbf{W}_j\in\mathbb{R}^{3\times H_0\times W_0}$ is the reprojected
reference, $\mathbf{C}_j\in\{0,1\}^{H_0\times W_0}$ indicates valid coverage,
and $\mathbf{Z}_j\in\mathbb{R}^{H_0\times W_0}$ stores the corresponding
depth in the target camera frame. We apply a morphological fill to close small
holes introduced by forward splatting.

We then construct the \emph{query warp} (\textbf{Q-Warp}) by merging
R-Warps into a single target-aligned estimate. For each target pixel $\mathbf u$,
we select the frontmost projected
observation:
\begin{equation}
j^\star(\mathbf u)
=
\arg\min_{j:\mathbf{C}_j(\mathbf{u})=1}
\mathbf Z_j(\mathbf u).
\label{eq:union-zbuffer}
\end{equation}
The resulting depth-buffered union is
\begin{equation}
\widetilde{\mathbf C}^{\cup}(\mathbf u)
=
\mathbbm{1}\!\left[\sum_j \mathbf{C}_j(\mathbf{u}) > 0\right],
\qquad
\widetilde{\mathbf W}^{\cup}(\mathbf u)
=
\begin{cases}
\mathbf W_{j^\star(\mathbf u)}(\mathbf u),
&\widetilde{\mathbf C}^{\cup}(\mathbf u) = 1,\\
\mathbf 0, & \text{otherwise}.
\end{cases}
\label{eq:union-warp}
\end{equation}
We apply a morphological fill to close small holes, yielding
$(\mathbf W^\cup,\mathbf C^\cup)$. The union retains the frontmost
reprojected observation at each target location and is inserted into the masked target:
\begin{equation}
\bar{\mathbf{W}}
=
\mathbf{I}_0^{m}
+
\mathbf{W}^{\cup}
\odot
\left(
\mathbf{M}\odot\mathbf{C}^{\cup}
\right)
\in\mathbb{R}^{3\times H_0\times W_0},
\label{eq:merged-fill}
\end{equation}
where masks are broadcast across color channels. The resulting Q-Warp preserves
the observed target, fills masked pixels supported by at least one reference,
and leaves unsupported pixels empty.

\noindent \textbf{Geometry-aligned conditioning.}
Our primary \modelname{} model uses an MM-DiT backbone \citep{esser2024scaling}. The generator receives the Q-Warp $\bar{\mathbf{W}}$, the raw references $\{\mathbf{I}_j\}_{j=1}^{N}$, and the R-Warps $\{\mathbf{W}_j\}_{j=1}^{N}$. The raw references preserve appearance and context that may be lost through incomplete or inaccurate reprojection.
Let $\mathcal{E}$ denote the VAE encoder and $\operatorname{Tok}$ the patchification and token-projection operation. We encode the three inputs as $\mathbf{s}^{\mathrm{q}}
=\operatorname{Tok}\!\left(\mathcal{E}(\bar{\mathbf{W}})\right)$, $\mathbf{s}^{\mathrm{ref}}_j
=\operatorname{Tok}\!\left(\mathcal{E}(\mathbf{I}_j)\right)$, and $\mathbf{s}^{\mathrm{warp}}_j
=\operatorname{Tok}\!\left(\mathcal{E}(\mathbf{W}_j)\right)$ for $j\in\{1,\ldots,N\}$,
where each block lies in $\mathbb{R}^{L\times d}$ for a block-specific token count $L$ and hidden dimension $d$. We concatenate them with the patchified noisy target latent:
\begin{equation}
\left[
\operatorname{Tok}(\mathbf{z}_\tau)
\;\middle|\;
\mathbf{s}^{\mathrm{q}}
\;\middle|\;
\mathbf{s}^{\mathrm{ref}}_1,\ldots,\mathbf{s}^{\mathrm{ref}}_N
\;\middle|\;
\mathbf{s}^{\mathrm{warp}}_1,\ldots,\mathbf{s}^{\mathrm{warp}}_N
\right].
\label{eq:mmdit-seq}
\end{equation}
Joint attention combines the merged Q-Warp with the per-view warped and raw reference evidence. Text conditioning uses a fixed completion instruction across all examples, supplied through the backbone's standard text-conditioning pathway; details in Appendix~\ref{sec:app:impl}.

\noindent \textbf{U-Net adaptation.}
To test \modelname{}'s transferability beyond MM-DiTs and enable comparison
with prior U-Net-based methods, we instantiate it on a U-Net backbone, denoted
\modelnamesd{}. We concatenate the four-channel VAE encoding of the Q-Warp with the standard nine-channel inpainting input, yielding a
$13$-channel U-Net input. The raw references and their individually
query-aligned R-Warps are encoded by a trainable ReferenceNet
\citep{hu2024animate}. At each self-attention layer, the denoiser queries attend
to keys and values from both its own tokens and the cached reference tokens.
Appendix \ref{sec:app:impl} formalizes our adaptation process in detail.

\subsection{Training Objective}
\label{sec:method:objective}
We train both backbones with latent-space denoising objective
$\mathcal{L}
=
\mathbb{E}_{\mathbf{z}_0,\boldsymbol{\epsilon},\tau}
\left[
\left\|
f_{\theta}(\mathbf{z}_{\tau}, \mathcal{C}, \tau)
-
\mathbf{u}^{\star}
\right\|_2^2
\right]$,
where $\mathbf{z}_0$ is the target latent,
$\boldsymbol{\epsilon}\sim\mathcal{N}(\mathbf{0},\mathbf{I})$, and
$\mathcal{C}$ denotes the masked query and reference-image conditioning.
For \modelname{}, we use rectified-flow training~\citep{liu2023flow}:
$\mathbf{z}_{\tau}=(1-\tau)\mathbf{z}_0+\tau\boldsymbol{\epsilon}$ and
$\mathbf{u}^{\star}=\boldsymbol{\epsilon}-\mathbf{z}_0$.
For \modelnamesd{}, we use standard DDPM $\epsilon$-prediction, with
$\mathbf{u}^{\star}=\boldsymbol{\epsilon}$.
At inference, both variants use fixed model weights and their native sampling
procedures.

%% file: figures/3_arch.tex
\begin{figure}[t]
    \centering
    \includegraphics[width=\linewidth]{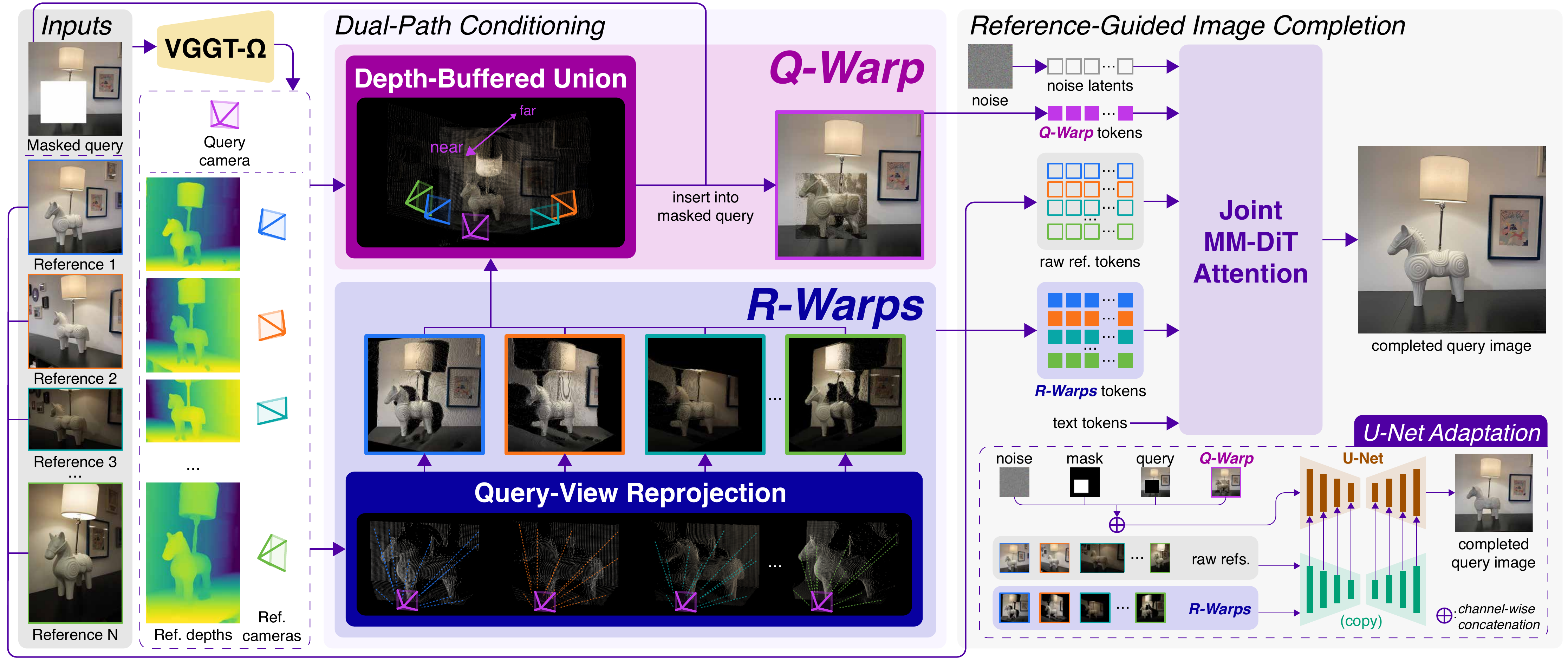}
    \vspace{-0.6cm}
    \caption{\textbf{\modelname{} overview.} \modelname{} completes a masked target from variable references by grounding a generative model in 3D geometry. Estimated camera poses and depths are used to reproject each reference into the target frame as a geometry-aligned conditioning stream. We propose a novel Dual-Path Conditioning approach comprising a query warp (Q-Warp) and spatially aligned reference warps (R-Warps) to unify multiple references for image completion.}
    \label{fig:arch}
    \vspace{-0.3cm}
\end{figure}

%% file: sections/4_experiments.tex
\section{Experiments}
\label{sec:experiments}

\input{tables/4_main_results_megadepth}
\subsection{Experimental Setup}
\label{sec:exp:setup}

\noindent\textbf{Datasets.}
We train \modelname{} on MegaDepth~\citep{li2018megadepth} and evaluate in-domain performance using one and four references, following prior work~\citep{cao2024leftrefill,liu2025corrfill}. We additionally evaluate out-of-distribution generalization on RealBench~\citep{tang2024realfill}, which contains diverse real-world scenes with multiple reference views; further details in Appendix~\ref{sec:app:datasets}.

\textbf{Baselines.} We compare \modelname{} against baselines spanning four paradigms: reference-guided specialists~\citep{cao2024leftrefill, liu2025corrfill, zhou2021transfill}, per-scene optimization approaches~\citep{tang2024realfill, lin2026geocomplete}, generic single-view inpainters~\citep{rombach2022high, adobe2024photoshop, yang2023paint}, and zero-shot multimodal foundation models~\citep{wu2025qwenimagetechnicalreport, deng2025emerging, google2026nanobananapro, labs2024flux, labs2025flux2, openai2026gptimage2}. 
Because LeftRefill is trained on MegaDepth and CorrFill builds on its pretrained model, neither is zero-shot on MegaDepth; the remaining baselines are evaluated without MegaDepth training. Since LeftRefill and CorrFill support only one reference with their available checkpoints, we follow RealFill~\citep{tang2024realfill} to sample one reference from the available set for multi-reference evaluation.

\textbf{Metrics.}
For MegaDepth, we report PSNR and SSIM~\citep{wang2004image} for structural fidelity, LPIPS~\citep{zhang2018unreasonable} and DreamSim~\citep{fu2023dreamsim} for perceptual similarity, CLIP and DINO~\citep{radford2021learning,caron2021emerging} feature similarity. For RealBench, following RealFill~\citep{tang2024realfill}, we compute PSNR$_\mathrm{mask}$, SSIM$_\mathrm{mask}$, and LPIPS$_\mathrm{mask}$ only over the masked region, alongside full-image DreamSim, CLIP, and DINO.

\noindent\textbf{Implementation details.}
Both backbones use a frozen VGGT-$\Omega$-1B~\citep{wang2026vggt}
model to estimate camera poses and depths from the masked query and
raw references. During training, we sample $N\in\{1,\ldots,4\}$
references per example. Following LeftRefill~\citep{cao2024leftrefill},
we use correspondence-aware masks derived from LoFTR matches for
$25\%$ of examples and random synthetic masks for the remainder.
We fine-tune the FLUX.2 [klein] 4B and SD2-Inpainting backbones
for $24{,}000$ and $8{,}000$ steps, respectively.
Appendix~\ref{sec:app:impl} provides full training and inference settings.

\subsection{Main Results}
\label{sec:exp:main}

\noindent\textbf{In-domain (MegaDepth).}
Table~\ref{tab:megadepth} reports results on MegaDepth with one and four references.
\modelnamesd{}, our Stable Diffusion 2
Inpainting (SD2I) variant, reaches $26.01$ PSNR with one reference, outperforming the
SD2I-based LeftRefill and CorrFill baselines by $1.26$ and $1.29$\,dB,
respectively. Our primary MM-DiT model, \modelname{}, performs best overall,  exceeding the strongest evaluated foundation model,
FLUX.1 Fill [dev], by $2.50$\,dB. It also outperforms Nano Banana
Pro and GPT Image 2, with corresponding improvements across
all metrics.
With four references, both variants improve further: \modelnamesd{} reaches
$26.48$ PSNR, while \modelname{} reaches $28.28$ PSNR. \modelname{} exceeds
Nano Banana Pro and GPT Image 2 by $3.19$ and $4.11$\,dB,
respectively, and achieves the best LPIPS, DreamSim, and DINO alongside comparable CLIP scores.

\noindent\textbf{Generalization (RealBench).}
Table~\ref{tab:realbench} reports zero-shot generalization to multi-reference RealBench scenes. Among SD2I-based methods without per-scene fine-tuning, \modelnamesd{} achieves the highest PSNR$_\mathrm{mask}$ at $15.58$\,dB, outperforming CorrFill and LeftRefill by $3.48$ and $3.29$\,dB. Unlike CorrFill, which performs test-time latent optimization, \modelnamesd{} is fully feed-forward, and it exceeds RealFill by $0.80$\,dB despite RealFill requiring roughly an hour of per-scene fine-tuning. Our primary \modelname{} further improves performance, surpassing GeoComplete by $1.03$\,dB while remaining feed-forward. It also achieves the best LPIPS$_\mathrm{mask}$ and DreamSim, with comparable SSIM$_\mathrm{mask}$, and exceeds Nano Banana Pro by $4.79$\,dB. Overall, \modelname{} achieves the strongest RealBench reconstruction performance among evaluated methods without per-scene optimization.

\input{tables/4_main_results_realbench}

\subsection{Ablations}
\label{sec:exp:ablation}
\input{tables/4_ablations}

Table~\ref{tab:abl-warp-arch} isolates the contributions of raw references,
Q-Warp, and R-Warps on RealBench. Conditioning on raw references alone achieves
$12.90$ PSNR$_\mathrm{mask}$ on \modelnamesd{} and $15.99$ on
\modelname{}. Adding Q-Warp results in
gains of $1.17$ and $1.03$\,dB, respectively, while adding R-Warps produces
larger improvements of $1.85$ and
$2.19$\,dB over raw references. Combining all three inputs yields
gains over raw references by
$2.68$ and $2.36$\,dB. This progression shows that both forms of geometric
conditioning improve reconstruction, with R-Warps providing the larger
individual contribution.

The two warp representations are also complementary. Starting from raw
references and Q-Warp, adding R-Warps improves PSNR$_\mathrm{mask}$ by
$1.51$\,dB on \modelnamesd{} and $1.33$\,dB on \modelname{}. Conversely,
adding Q-Warp to raw references and R-Warps yields gains of
$0.83$ and $0.17$\,dB. Raw references remain useful alongside both geometric
paths: adding them to Q-Warp-plus-R-Warps improves
PSNR$_\mathrm{mask}$ by $0.13$ and $0.42$\,dB, respectively.
Therefore, R-Warps supply the strongest
geometric cue, while Q-Warp and raw references provide beneficial complementary
information.

\input{figures/4_incremental}

The full configuration achieves the best PSNR$_\mathrm{mask}$,
SSIM$_\mathrm{mask}$, and LPIPS$_\mathrm{mask}$ on both backbones.
For DreamSim, the full \modelname{} configuration ties the best result at
$0.027$. On \modelnamesd{}, raw references plus R-Warps is marginally better
($0.075$ vs.~$0.077$). Overall, the ablation demonstrates that the largest gains come from
geometry-aligned reference conditioning, while the merged Q-Warp and raw
references provide complementary information that further improves the full
model.

\subsection{Analysis}
\label{sec:analysis}

\noindent\textbf{Reference count.}
We observe that additional references improve \modelname{}, whereas directly providing multiple raw, unregistered views to several zero-shot image editors reduces their reconstruction performance. As shown in Table~\ref{tab:megadepth}, increasing the reference count from one to four reduces PSNR for Qwen Image Edit 2511 ($17.64$ to $15.74$) and FLUX.2 [klein] 4B ($19.11$ to $17.70$), whereas \modelnamesd{} improves by $0.47$\,dB to $26.48$ and \modelname{} by $0.79$\,dB to $28.28$. With four references, our models outperform specialists LeftRefill and CorrFill, as well as foundation models Nano Banana Pro and GPT Image 2; \modelname{} also achieves the best LPIPS ($0.033$) and DreamSim ($0.012$).
Qualitatively, Figs.~\ref{fig:teaser} (bottom) and \ref{fig:incremental} show the completion progressively approaching the ground truth as references are added. In the former, successive references resolve an occluded region of the dessert and recover the target curvature more faithfully. In Fig.~\ref{fig:incremental}, from a single oblique view, the inscription is illegible and the model generates plausible but incorrect lettering. As more frontal views become available, the prediction incrementally refines the engraving, demonstrating that each reference contributes complementary evidence. 

Appendix~\ref{sec:app:refcount} further compares fixed- and
variable-reference training. Training with one to four
references achieves an average of $17.91$ PSNR$_{\mathrm{mask}}$
across reference counts on RealBench, compared with $17.50$
for the best fixed-count configuration. The same model
also generalizes to five references at inference, despite
seeing at most four during training. 
We also examine sensitivity to reference ordering, with full details in Appendix~\ref{sec:app:ordering}. Across eight random
orderings per RealBench scene with at least three references, reconstruction quality varies
by only $0.163$ dB for \modelname{} and $0.037$ dB for
\modelnamesd{}. Thus, although reference ordering can affect
individual predictions, both backbones maintain relatively
stable reconstruction accuracy.
\looseness-1

\input{figures/4_view_separation}

\noindent \textbf{Robustness to viewpoint changes and geometry errors.}
We examine how \modelname{} performs under large viewpoint changes and inaccurate geometry (full details in Appendix~\ref{sec:app:robustness}). For natural viewpoint change, we group RealBench scenes by the estimated rotation between the target and its nearest reference. As shown in Fig.~\ref{fig:view-separation}, neither backbone shows a consistent decline in performance as separation increases. Even when the nearest reference is at least $20^\circ$ away, \modelname{} and \modelnamesd{} achieve $18.55$ and $16.03$ PSNR$_{\mathrm{mask}}$, comparable to their overall averages of $18.35$ and $15.58$.\looseness-1

We further test robustness to geometry errors by perturbing the estimated camera poses and reference depth scales used to construct Q-Warp and R-Warps, while keeping the input images fixed. We use three perturbation levels calibrated against VGGT-$\Omega$ errors on MegaDepth. We also simulate missing warp evidence by removing subsets of R-Warps, dropping spatial patches, or removing all warp inputs. Table~\ref{tab:robustness} reports the results on RealBench. Under the strongest perturbation, \modelname{} retains $16.33$ PSNR$_{\mathrm{mask}}$ versus $18.35$ with clean geometry, while \modelnamesd{} achieves $14.43$ versus $15.58$. Both still outperform clean Nano Banana Pro ($13.56$ PSNR$_{\mathrm{mask}}$), the best baseline without per-scene fine-tuning. Removing subsets of R-Warps has little effect, whereas spatial corruption and complete warp removal cause larger drops. These results show that both backbones tolerate the tested geometry errors while benefiting from warp-based conditioning.

\input{tables/4_robustness}

\noindent \textbf{Attention.}
Fig.~\ref{fig:attn-mechanism} shows how R-Warps align reference content with the target, allowing masked target tokens to attend near the same grid position in each warped view. Quantitatively, $49.9\%$ of R-Warp attention falls within a two-token radius of the co-located target position, \textit{vs.} $1.2\%$ under uniform attention. Moreover, diffusing attention over the combined raw-reference and R-Warp tokens at temperature $T=2$, while preserving their total attention mass, reduces PSNR$_\mathrm{mask}$ by $4.94$\,dB; applying the same operation to text attention reduces it by only $0.26$\,dB. These results indicate that the model uses the aligned reference content and relies on selective attention over reference tokens for accurate completion. Appendix~\ref{sec:app:attention} provides additional details.

\input{figures/4_attention}

\noindent \textbf{Inference efficiency.}
Table~\ref{tab:runtime} compares reconstruction quality and per-scene runtime on RealBench. \modelname{} achieves the highest PSNR$_\mathrm{mask}$ ($18.35$\,dB) in $16.1$\,s on average on an A100 GPU without per-scene tuning. RealFill~\citep{tang2024realfill} and GeoComplete~\citep{lin2026geocomplete} require approximately one hour on an A100 GPU and 72 minutes on a 24\,GB GPU per scene,\footnote{GeoComplete's runtime is taken from \citet{lin2026geocomplete}, as no public checkpoint was available for direct measurement. They report 72 minutes for GeoComplete and 48 minutes for RealFill on the same 24\,GB GPU. For context, A100 measurements are $\sim16.1$\,s for \modelname{} and $\sim1$ hour for RealFill~\citep{tang2024realfill}.}
respectively, while trailing \modelname{} by $3.57$ and $1.03$\,dB PSNR$_\mathrm{mask}$. For the single-reference baselines, processing all references independently yields estimated total runtimes of $126.6$\,s for CorrFill~\citep{liu2025corrfill} and $11.2$\,s for LeftRefill~\citep{cao2024leftrefill}. \modelname{} outperforms CorrFill and LeftRefill by $6.25$ and $6.06$\,dB PSNR$_\mathrm{mask}$, respectively, despite CorrFill's use of test-time latent optimization.

\input{tables/4_efficiency}

\noindent \textbf{Alternative conditioning mechanisms.}
We compare several ways of incorporating estimated geometry
under the same training protocol, with full details in Appendix~\ref{app:injection}.
Directly injecting VGGT-$\Omega$ features provides little
improvement over raw-reference conditioning (15.99
PSNR$_{\mathrm{mask}}$), while an epipolar attention bias
increases performance to $16.80$. Supplying warped images
through channel concatenation achieves $17.04$, compared
with $18.35$ for \modelname{}'s separate warp tokens.
These results support using spatially aligned reference
observations as separate inputs to the generator's
joint attention rather than combining them into a fixed
channel representation.

\noindent \textbf{Additional benchmarks.}
We evaluate \modelname{} on two additional single-reference benchmarks. On the RealEstate10K Small Set~\citep{zhou2021transfill}, with nearly aligned views, \modelname{} achieves the best PSNR (38.94 dB) and LPIPS (0.007), outperforming specialized pixel-transfer methods. On CompleteMe~\citep{tsai2025completeme}, featuring substantial human pose changes, \modelname{} leads on four of seven metrics, ties for best on DreamSim, and ranks second on the remaining two without human-specific training. These results demonstrate zero-shot generalization across near-aligned scenes and non-rigid human completion. Appendix~\ref{sec:app:additional-benchmarks} provides full quantitative and qualitative results.

\input{figures/4_megadepth_qual}
\input{figures/4_realbench_qual}

\noindent \textbf{Qualitative analysis.}
Fig.~\ref{fig:qual_megadepth_1ref} shows single-reference completion on MegaDepth, where both \modelname{} variants better preserve landmark structure while several baselines alter architectural details or omit visible elements. Fig.~\ref{fig:qual_realbench} shows multi-reference completion on RealBench: our models faithfully recover the figurine's shape and texture (row~1), stairway and vegetation (row~2), building window pattern (row~3), and rooftop railing and cityscape (row~4), while baselines introduce texture, structural, and content errors. Both backbones recover the overall scene well, with \modelname{} retaining finer details. Appendices~\ref{sec:app:additional-benchmarks}, \ref{sec:app:additional-quals}, and \ref{sec:app:limitations} provide additional qualitative examples.

%% file: tables/4_main_results_megadepth.tex
\begin{table}[t]\centering\small
\caption{\textbf{Reference-based inpainting on MegaDepth.}
\textbf{Bold} and \underline{underlined} indicate best and
second-best scores. $^\dagger$ Only single-reference
checkpoints available; one reference sampled per scene.}\looseness-1
\vspace{-0.3cm}
\label{tab:megadepth}
\resizebox{\linewidth}{!}{%
\begin{tabular}{l cccccc}
\toprule
Method & PSNR$\uparrow$ & SSIM$\uparrow$ & LPIPS$\downarrow$ & DreamSim$\downarrow$ & CLIP$\uparrow$ & DINO$\uparrow$ \\
\midrule
\rowcolor{gray!40} \multicolumn{7}{c}{\textbf{Single-image (1 reference)}}\\
BAGEL \citep{deng2025emerging} & 16.12 & 0.813 & 0.203 & 0.225 & 0.863 & 0.841 \\
Qwen Image Edit 2511 \citep{wu2025qwenimagetechnicalreport}  & 17.64 & 0.830 & 0.192 & 0.245 & 0.849 & 0.840  \\
FLUX.2 [klein] 4B \citep{labs2025flux2} & 19.11 & 0.831 & 0.140 & 0.101 & 0.944 & 0.911 \\
FLUX.2 [klein] 9B \citep{labs2025flux2} & 21.06 & 0.850 & 0.112 & 0.071 & 0.962 & 0.944 \\
FLUX.2 [dev] \citep{labs2025flux2} & 22.30 & 0.872 & 0.098 & 0.073 & 0.957 & 0.940 \\
GPT Image 2 \citep{openai2026gptimage2}   & 24.41 & 0.893 & 0.057 & 0.022 & 0.988 & 0.983 \\
Nano Banana Pro \citep{google2026nanobananapro} & 24.48 & 0.894 & 0.088 & 0.058 & 0.971 & 0.956 \\
FLUX.1 Fill [dev] \citep{labs2024flux} & 24.99 & 0.901 & 0.062 & 0.034 & 0.978 & 0.973 \\
\midrule
CorrFill \citep{liu2025corrfill} & 24.72 & 0.897 & 0.052 & 0.021 & \textbf{0.992} & 0.981 \\
LeftRefill \citep{cao2024leftrefill} & 24.75 & 0.897 & 0.051 & 0.021 & \textbf{0.992} & 0.981 \\
\rowcolor{Plum!15} \textbf{\modelnamesd}  & \underline{26.01} & \underline{0.907} & \underline{0.049} & \underline{0.019} & 0.987 & 0.982 \\
\rowcolor{Plum!15} \textbf{\modelname} & \textbf{27.49} & \textbf{0.918} & \textbf{0.037} & \textbf{0.014} & \underline{0.990} & \textbf{0.990} \\
\midrule
\rowcolor{gray!40} \multicolumn{7}{c}{\textbf{Multi-image (4 references)}}\\
BAGEL \citep{deng2025emerging} & 16.19 & 0.808 & 0.208 & 0.250 & 0.865 & 0.816 \\
Qwen Image Edit 2511 \citep{wu2025qwenimagetechnicalreport}& 15.74 & 0.803 & 0.231 & 0.362 & 0.759 & 0.754 \\
FLUX.2 [klein] 4B \citep{labs2025flux2} & 17.70 & 0.813 & 0.177 & 0.146 & 0.925 & 0.881 \\
FLUX.2 [dev] \citep{labs2025flux2}& 18.65 & 0.830 & 0.162 & 0.136 & 0.924 & 0.894 \\
FLUX.2 [klein] 9B \citep{labs2025flux2} & 19.50 & 0.832 & 0.141 & 0.112 & 0.945 & 0.913  \\
GPT Image 2 \citep{openai2026gptimage2}  & 24.17 & 0.891 & 0.060 & 0.022 & 0.988 & 0.982 \\
Nano Banana Pro \citep{google2026nanobananapro} & 25.09 & 0.901 & 0.078 & 0.047 & 0.976 & 0.964 \\
\midrule
CorrFill$^\dagger$~\citep{liu2025corrfill}   & 23.71 & 0.890 & 0.063 & 0.034 & 0.988 & 0.970 \\
LeftRefill$^\dagger$~\citep{cao2024leftrefill}& 23.80 & 0.890 & 0.062 & 0.034 & 0.988 & 0.970 \\
\rowcolor{Plum!15} \textbf{\modelnamesd} & \underline{26.48} & \underline{0.911} & \underline{0.046} & \underline{0.016} & \textbf{0.992} & \underline{0.984} \\
\rowcolor{Plum!15} \textbf{\modelname} & \textbf{28.28} & \textbf{0.925} & \textbf{0.033} & \textbf{0.012} & \underline{0.991} & \textbf{0.991} \\
\bottomrule
\end{tabular}}
\vspace{-0.4cm}
\end{table}

%% file: tables/4_main_results_realbench.tex
\begin{table}[t]\centering\small
\caption{\textbf{Zero-shot RealBench completion}.
\protect\colorbox{gray!20}{\protect\smash[b]{Gray}} rows show per-scene fine-tuned models; \textbf{bold} and \underline{underlined} scores indicate the best and second best without per-scene fine-tuning. $^\dagger$ Only single-reference
checkpoints available; one reference sampled per scene.}
\vspace{-0.3cm}
\label{tab:realbench}
\resizebox{\linewidth}{!}{%
\begin{tabular}{l cccccc}
\toprule
Method & PSNR$_{\mathrm{mask}}\uparrow$ & SSIM$_{\mathrm{mask}}\uparrow$ & LPIPS$_{\mathrm{mask}}\downarrow$ & DreamSim$\downarrow$ & CLIP$\uparrow$ & DINO$\uparrow$ \\
\midrule
Paint-by-Example \citep{yang2023paint}               & 10.13 & 0.244 & 0.642 & 0.196 & 0.837 & 0.808 \\
BAGEL \citep{deng2025emerging}                       & 10.33 & 0.250 & 0.628 & 0.179 & 0.873 & 0.857 \\
Qwen Image Edit 2511 \citep{wu2025qwenimagetechnicalreport} & 10.34 & 0.255 & 0.668 & 0.211 & 0.851 & 0.820 \\
SD2-Inpaint \citep{rombach2022high}                  & 10.63 & 0.282 & 0.605 & 0.213 & 0.874 & 0.831 \\
Adobe Generative Fill \citep{adobe2024photoshop}     & 10.92 & 0.311 & 0.598 & 0.212 & 0.898 & 0.851 \\
FLUX.2 [dev] \citep{labs2025flux2}                   & 10.97 & 0.280 & 0.583 & 0.116 & 0.918 & 0.904 \\
FLUX.2 [klein] 4B \citep{labs2025flux2}              & 11.65 & 0.288 & 0.549 & 0.104 & 0.925 & 0.911 \\
CorrFill$^\dagger$ \citep{liu2025corrfill}                      & 12.10 & 0.360 & 0.451 & 0.095 & 0.919 & 0.916 \\
GPT Image 2 \citep{openai2026gptimage2}   & 12.14 & 0.339 & 0.478 & 0.090 & 0.940 & 0.923 \\
FLUX.2 [klein] 9B \citep{labs2025flux2}              & 12.17 & 0.311 & 0.517 & 0.109 & 0.921 & 0.910 \\
LeftRefill$^\dagger$ \citep{cao2024leftrefill}                 & 12.29 & 0.364 & 0.461 & 0.108 & 0.900 & 0.916 \\
FLUX.1 Fill [dev] \citep{labs2024flux}               & 12.81 & 0.334 & 0.534 & 0.168 & 0.847 & 0.828 \\
TransFill \citep{zhou2021transfill}                  & 13.28 & 0.404 & 0.542 & 0.192 & 0.866 & 0.860 \\
Nano Banana Pro \citep{google2026nanobananapro}               & 13.56 & 0.371 & 0.434 & 0.077 & 0.943 & 0.937 \\
\rowcolor{gray!20} RealFill \citep{tang2024realfill} & 14.78 & 0.424 & 0.431 & 0.077 & 0.962 & 0.948 \\
\rowcolor{gray!20} GeoComplete \citep{lin2026geocomplete} & 17.32 & 0.578 & 0.197 & 0.036 & 0.987 & 0.986 \\
\midrule
\rowcolor{Plum!15} \textbf{\modelnamesd} & \underline{15.58} & \underline{0.450} & \underline{0.342} & \underline{0.077} & 0.926 & 0.931 \\
\rowcolor{Plum!15} \textbf{\modelname} & \textbf{18.35} & \textbf{0.576} & \textbf{0.166} & \textbf{0.027} & \textbf{0.976} & \textbf{0.976} \\
\bottomrule
\end{tabular}}
\vspace{-0.4cm}
\end{table}

%% file: tables/4_ablations.tex
\begin{table}[t]
\centering\small
\caption{\textbf{Architecture ablation}. We compare combinations of raw references, Q-Warp, and R-Warps on RealBench across both the U-Net and MM-DiT backbones.}
\vspace{-0.3cm}
\label{tab:abl-warp-arch}
\begin{tabular}{c ccc cccc}
\toprule
& raw refs. & Q-Warp & R-Warps & PSNR$_{\mathrm{mask}}\uparrow$ & SSIM$_{\mathrm{mask}}\uparrow$ & LPIPS$_{\mathrm{mask}}\downarrow$ & DreamSim$\downarrow$ \\
\midrule
\multirow{7}{*}{\rotatebox{90}{\textbf{\modelnamesd}}}
& \color{Plum}{\cmark} & \color{gray!50}{\xmark} & \color{gray!50}{\xmark} & 12.90 & 0.338 & 0.456 & 0.097 \\
& \color{gray!50}{\xmark} & \color{Plum}{\cmark} & \color{gray!50}{\xmark} & 13.11 & 0.371 & 0.449 & 0.145 \\
& \color{Plum}{\cmark} & \color{Plum}{\cmark} & \color{gray!50}{\xmark} & 14.07 & 0.378 & 0.411 & 0.091 \\
& \color{Plum}{\cmark} & \color{gray!50}{\xmark} & \color{Plum}{\cmark} & 14.75 & 0.425 & 0.353 & \textbf{0.075} \\
& \color{gray!50}{\xmark} & \color{gray!50}{\xmark} & \color{Plum}{\cmark} & 14.78 & 0.422 & 0.354 & 0.079 \\
& \color{gray!50}{\xmark} & \color{Plum}{\cmark} & \color{Plum}{\cmark} & 15.45 & 0.437 & 0.355 & 0.082 \\
& \color{Plum}{\cmark} & \color{Plum}{\cmark} & \color{Plum}{\cmark} & \textbf{15.58} & \textbf{0.450} & \textbf{0.342} & \underline{0.077} \\
\midrule
\multirow{7}{*}{\rotatebox{90}{\textbf{\modelname}}}
& \color{Plum}{\cmark} & \color{gray!50}{\xmark} & \color{gray!50}{\xmark} & 15.99 & 0.497 & 0.250 & 0.035 \\
& \color{gray!50}{\xmark} & \color{Plum}{\cmark} & \color{gray!50}{\xmark} & 16.08 & 0.469 & 0.264 & 0.048 \\
& \color{Plum}{\cmark} & \color{Plum}{\cmark} & \color{gray!50}{\xmark} & 17.02 & 0.511 & 0.197 & 0.030 \\
& \color{gray!50}{\xmark} & \color{gray!50}{\xmark} & \color{Plum}{\cmark} & 17.71 & 0.560 & 0.189 & 0.032 \\
& \color{gray!50}{\xmark} & \color{Plum}{\cmark} & \color{Plum}{\cmark} & 17.93 & 0.562 & 0.186 & 0.032 \\
& \color{Plum}{\cmark} & \color{gray!50}{\xmark} & \color{Plum}{\cmark} & 18.18 & 0.575 & 0.171 & \textbf{0.027} \\
& \color{Plum}{\cmark} & \color{Plum}{\cmark} & \color{Plum}{\cmark} & \textbf{18.35} & \textbf{0.576} & \textbf{0.166} & \textbf{0.027} \\
\bottomrule
\end{tabular}
\end{table}

%% file: figures/4_incremental.tex
\begin{figure*}[t]
  \centering
  \graphicspath{{fig034/}}
  \setlength{\tabcolsep}{1.5pt}
  \vspace{-0.2cm}
  \resizebox{\linewidth}{!}{
  \begin{tabular}{@{}c|cccc@{}}
    Masked query & \textbf{1 reference} & \textbf{+ reference 2} & \textbf{+ reference 3} & \textbf{+ reference 4} \\
    \includegraphics[width=0.2\linewidth]{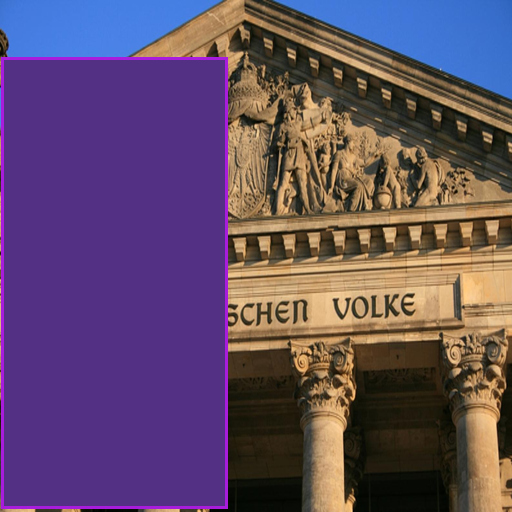} &
    \includegraphics[width=0.2\linewidth]{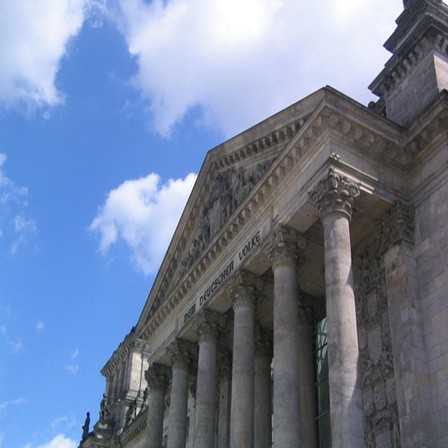} &
    \includegraphics[width=0.2\linewidth]{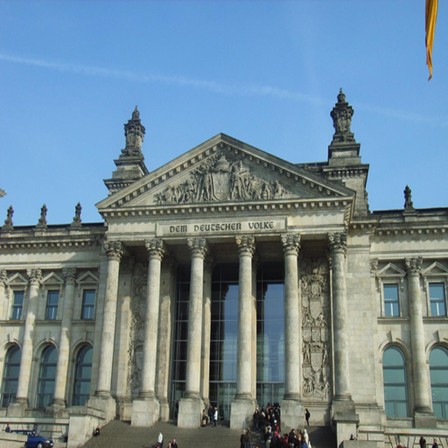} &
    \includegraphics[width=0.2\linewidth]{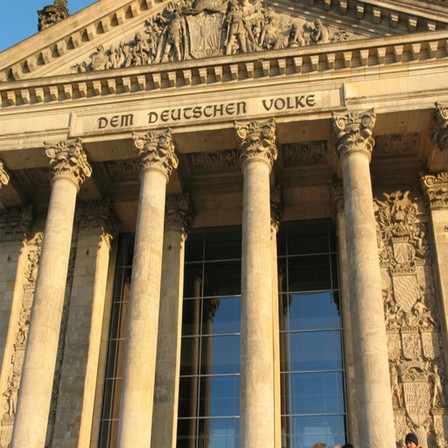} &
    \includegraphics[width=0.2\linewidth]{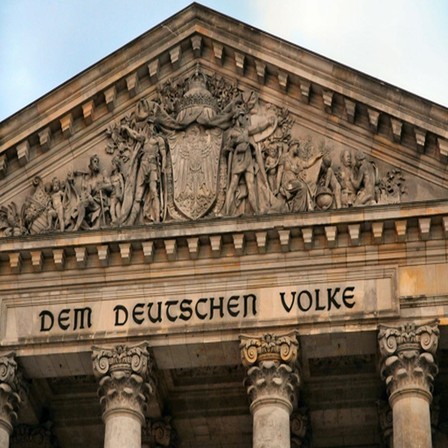} \\
    Ground truth & \multicolumn{4}{c}{\textbf{Predictions}} \\
    \includegraphics[width=0.2\linewidth]{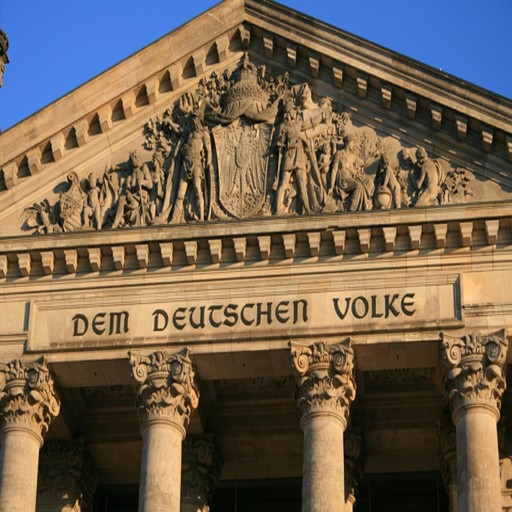} &
    \includegraphics[width=0.2\linewidth]{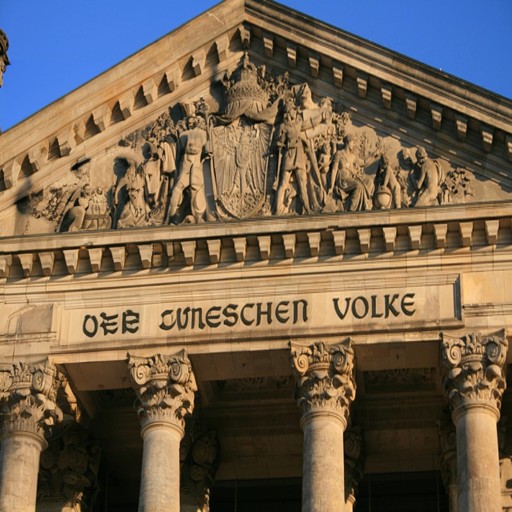} &
    \includegraphics[width=0.2\linewidth]{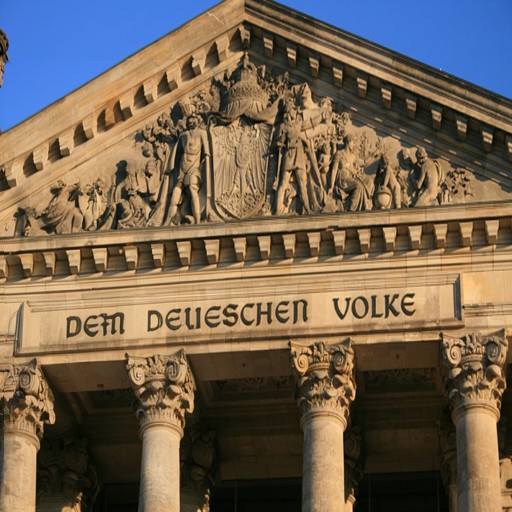} &
    \includegraphics[width=0.2\linewidth]{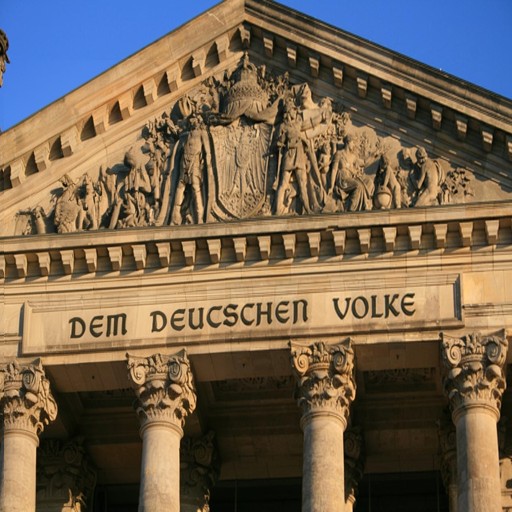} &
    \includegraphics[width=0.2\linewidth]{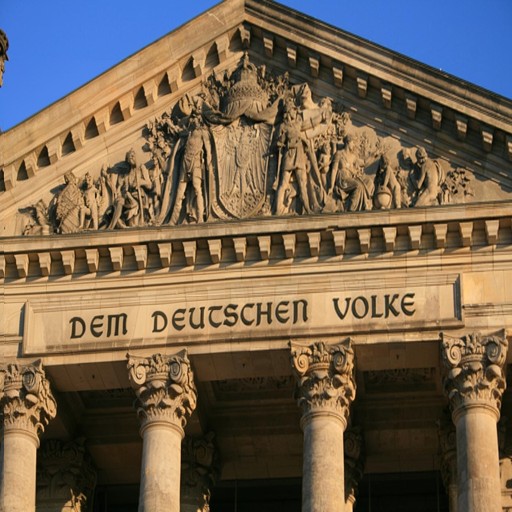} \\
    \includegraphics[width=0.2\linewidth]{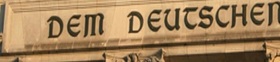} &
    \includegraphics[width=0.2\linewidth]{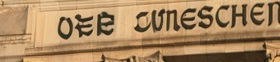} &
    \includegraphics[width=0.2\linewidth]{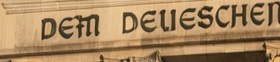} &
    \includegraphics[width=0.2\linewidth]{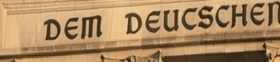} &
    \includegraphics[width=0.2\linewidth]{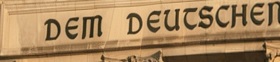} \\
  \end{tabular}
  }
  \vspace{-0.3cm}
  \caption{\textbf{Adding references incrementally refines \modelname{} prediction.}}
  \label{fig:incremental}
  \vspace{-0.5cm}
\end{figure*}

%% file: figures/4_view_separation.tex
\begin{wrapfigure}{r}{0.46\textwidth}
\centering
\small
\vspace{-1em}
\includegraphics[width=\linewidth]{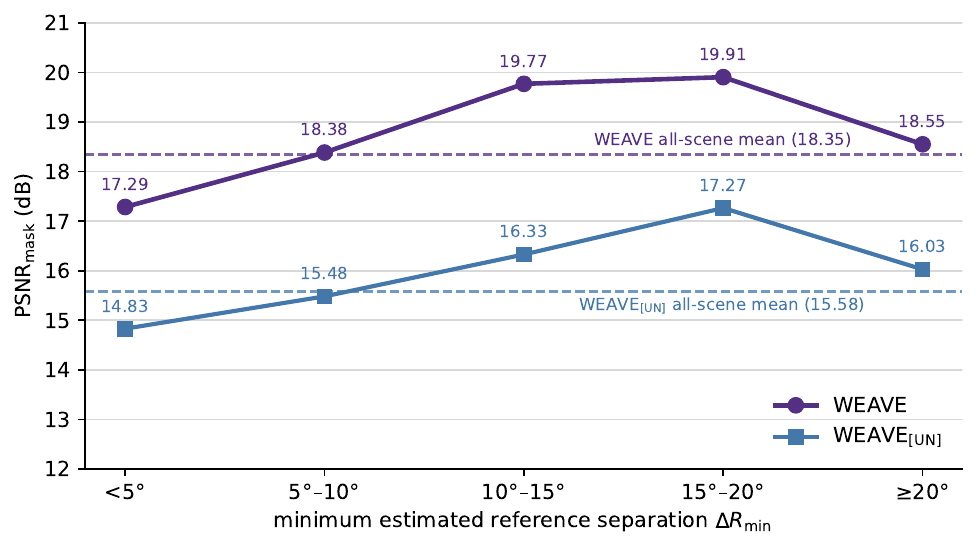}
\vspace{-2.5em}
\caption{\textbf{Performance by natural view separation on RealBench.}}
\label{fig:view-separation}
\vspace{-1em}
\end{wrapfigure}

%% file: tables/4_robustness.tex
\begin{table}[t!]
\centering
\setlength{\tabcolsep}{3pt}
\caption{\textbf{\modelname{}'s geometry and warp-availability robustness on RealBench (PSNR$_\mathrm{mask}$).}}
\vspace{-0.3cm}
\label{tab:robustness}
\resizebox{0.99\linewidth}{!}{%

\begin{tabular}{@{}lccccccc@{}}
\toprule
& \multicolumn{4}{c}{pose/depth jitter
$\{\sigma_{\rm pose},\sigma_{\rm depth}\}$}
& \multicolumn{3}{c}{warp-availability failure} \\
\cmidrule(lr){2-5}\cmidrule(l){6-8}
Method
& clean
& $\{0.005,0.040\}$
& $\{0.010,0.080\}$
& $\{0.020,0.160\}$
& R-Warp subset
& $4{\times}4$ patches
& all removed \\
\midrule
Nano Banana Pro (clean)
& \cellcolor{gray!40} & \cellcolor{gray!40} & \cellcolor{gray!40} & \cellcolor{gray!40}13.56 & \cellcolor{gray!40} & \cellcolor{gray!40} & \cellcolor{gray!40} \\
\textbf{\modelnamesd{}}
& \underline{15.58}
& \underline{15.28}
& \underline{14.83}
& \underline{14.43}
& \underline{15.27}
& \underline{14.00}
& 12.15 \\
\textbf{\modelname{}}
& \textbf{18.35}
& \textbf{17.82}
& \textbf{17.16}
& \textbf{16.33}
& \textbf{18.01}
& \textbf{16.57}
& \textbf{14.31} \\
\bottomrule
\end{tabular}%
}
\vspace{-0.6cm}
\end{table}

%% file: figures/4_attention.tex
\begin{figure*}[t]
  \centering
  \setlength{\tabcolsep}{1.5pt}
  \renewcommand{\arraystretch}{1.0}
  {\footnotesize
  \begin{tabular}{@{}cccc|cc@{}}

    raw ref.~1 & raw ref.~2 & raw ref.~3 & raw ref.~4 &
    \textbf{Masked target} & \textbf{Ground truth} \\

    \includegraphics[width=0.155\linewidth]{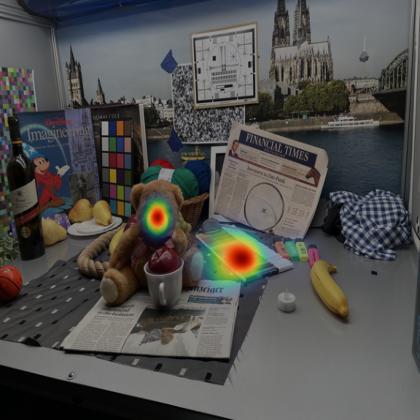} &
    \includegraphics[width=0.155\linewidth]{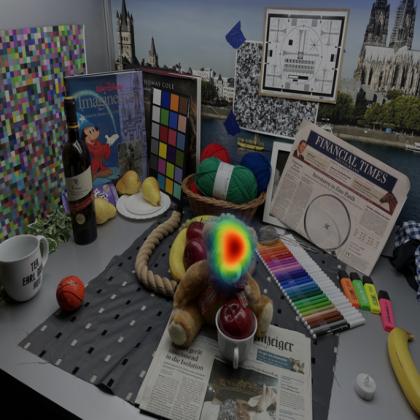} &
    \includegraphics[width=0.155\linewidth]{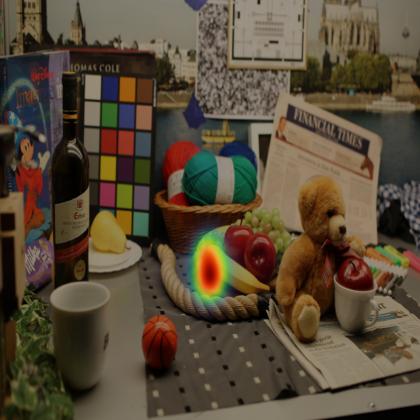} &
    \includegraphics[width=0.155\linewidth]{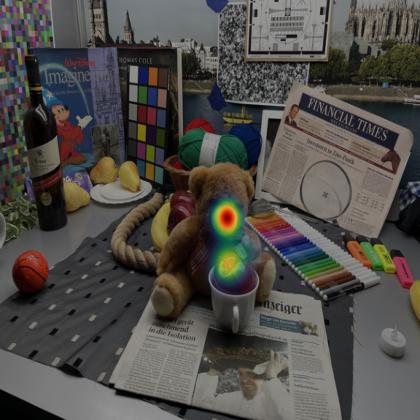} &
    \includegraphics[width=0.155\linewidth]{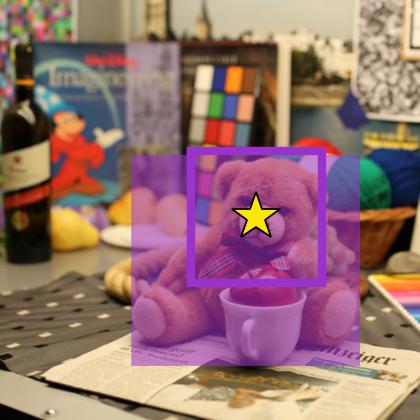} &
    \includegraphics[width=0.155\linewidth]{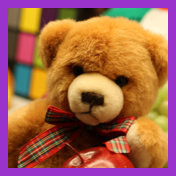}

    \\
\cline{5-6}
\multicolumn{4}{c|}{} &
\multicolumn{2}{c}{\rule{0pt}{2.5ex}\textbf{Predictions}} \\
R-Warp~1 & R-Warp~2 & R-Warp~3 & R-Warp~4 &
Base (no warps) & \modelname{} \\

    \includegraphics[width=0.155\linewidth]{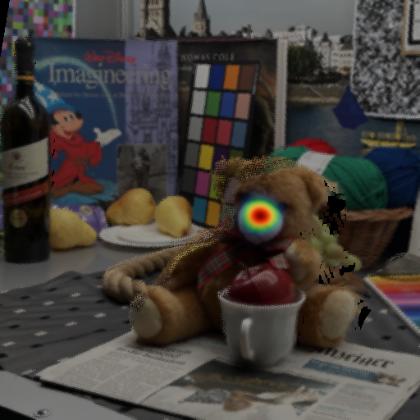} &
    \includegraphics[width=0.155\linewidth]{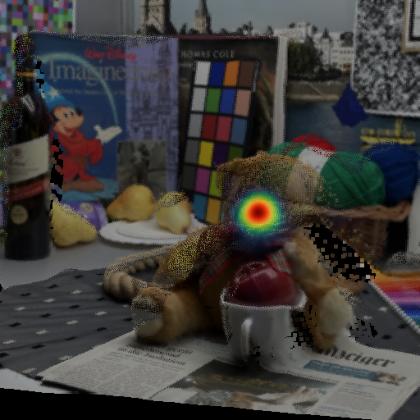} &
    \includegraphics[width=0.155\linewidth]{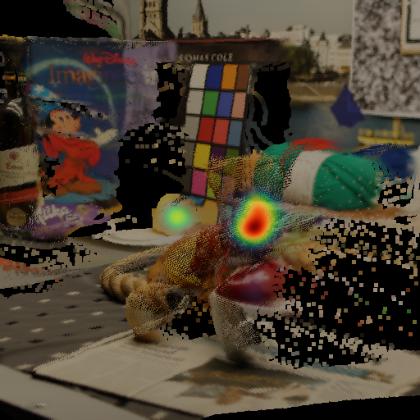} &
    \includegraphics[width=0.155\linewidth]{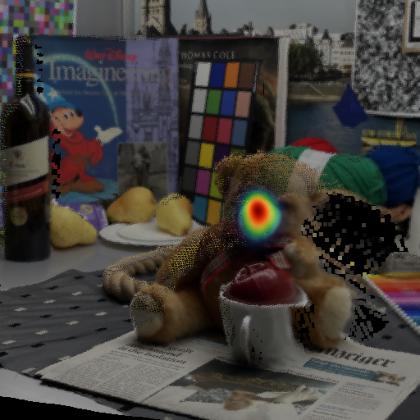} &
    \includegraphics[width=0.155\linewidth]{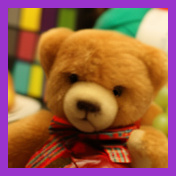} &
    \includegraphics[width=0.155\linewidth]{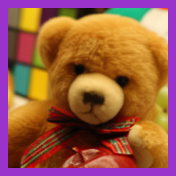}
  \end{tabular}
  }
  \vspace{-0.3cm}
  \caption{\textbf{Warp conditioning aligns reference attention with the target.}
\textit{Left}: attention from the marked target location to raw references (top)
and R-Warps (bottom), with each column showing the same reference view.
\textit{Right}: the masked target and ground-truth crop, alongside the baseline
and \modelname{} predictions. \modelname{} more closely recovers the
teddy bear's facial details and proportions.
In the masked target, \querysymbol{} marks the query pixel, \masksymbol{} indicates the masked region whose original pixels are hidden
from the model, and \zoomsymbol{} identifies the zoomed region and
corresponding crops.}
  \label{fig:attn-mechanism}
\end{figure*}

%% file: tables/4_efficiency.tex
\begin{table}[t]\centering\small
\vspace{-0.1cm}
\caption{\textbf{Per-scene computational cost on RealBench.}
$^\dagger$ Paired times indicate measured single-reference runtime / estimated total runtime over all references.}
\vspace{-0.3cm}
\label{tab:runtime}
\resizebox{\linewidth}{!}{%
\begin{tabular}{l l c c c}
\toprule
Method & Test-time optimization & Time\,/\,scene & Hardware & PSNR$_\mathrm{mask}\uparrow$ \\
\midrule
\rowcolor{gray!40} \multicolumn{5}{c}{\textbf{Per-scene optimized}}\\
GeoComplete \citep{lin2026geocomplete} & LoRA, 2000 steps        & $\sim$72 min & 24\,GB & 17.32 \\
RealFill \citep{tang2024realfill}      & LoRA, 2000 steps        & $\sim$1 hour & A100 & 14.78 \\
CorrFill \citep{liu2025corrfill}       & per-image latent optimization   & $\sim$39.1\,s / $\sim$126.6\,s$^\dagger$  & A100 & 12.10 \\
\midrule
\rowcolor{gray!40} \multicolumn{5}{c}{\textbf{No test-time optimization}}\\
LeftRefill \citep{cao2024leftrefill}   & none & $\sim$3.5\,s / $\sim$11.2\,s$^\dagger$ & A100 & 12.29 \\
\rowcolor{Plum!15}
\textbf{\modelname{}}           & none & $\sim$16.1\,s & A100 & \textbf{18.35} \\
\bottomrule
\end{tabular}
}
\vspace{-0.2cm}
\end{table}

%% file: figures/4_megadepth_qual.tex
\begin{figure*}[t]
\centering
\setlength{\tabcolsep}{1.5pt}\renewcommand{\arraystretch}{1}
\resizebox{\linewidth}{!}{%
\begin{tabular}{ccccccccc}
Reference & Masked query & FLUX.2 [klein] 4B & Nano Banana Pro & LeftRefill& CorrFill & \textbf{\modelnamesd} & \textbf{\modelname} & Ground Truth \\
\includegraphics[width=0.2\linewidth]{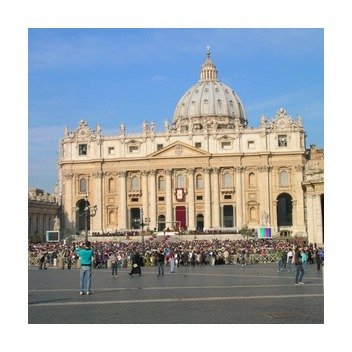} & \includegraphics[width=0.2\linewidth]{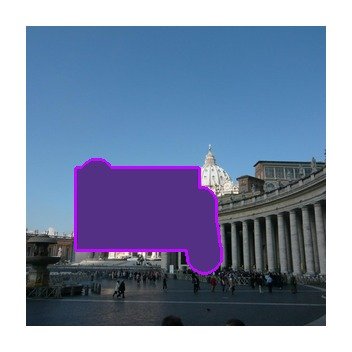} & \includegraphics[width=0.2\linewidth]{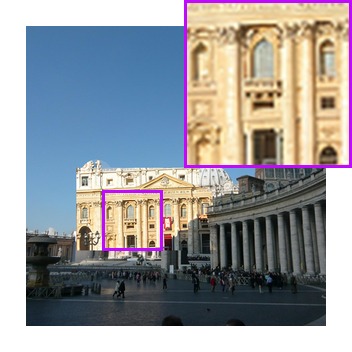} & \includegraphics[width=0.2\linewidth]{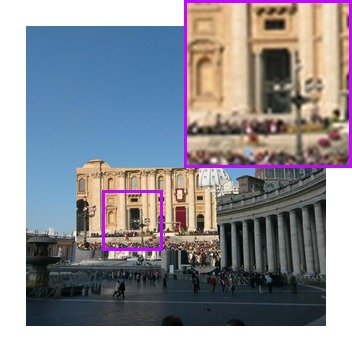} & \includegraphics[width=0.2\linewidth]{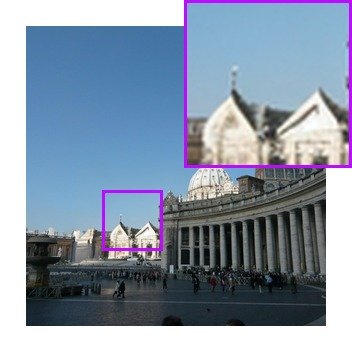} & \includegraphics[width=0.2\linewidth]{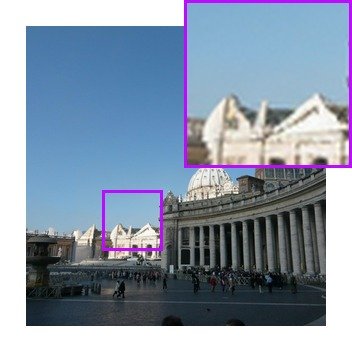} & \includegraphics[width=0.2\linewidth]{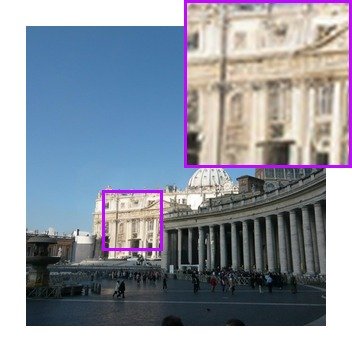} & \includegraphics[width=0.2\linewidth]{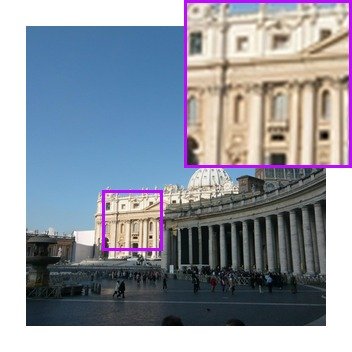} & \includegraphics[width=0.2\linewidth]{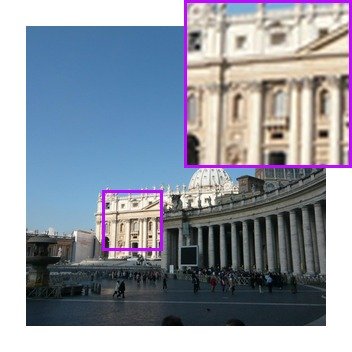} \\
\includegraphics[width=0.2\linewidth]{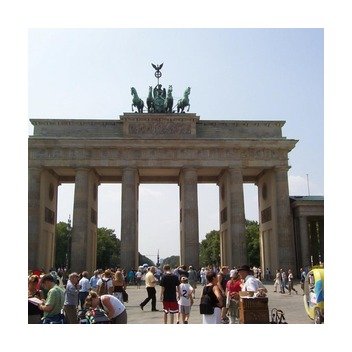} & \includegraphics[width=0.2\linewidth]{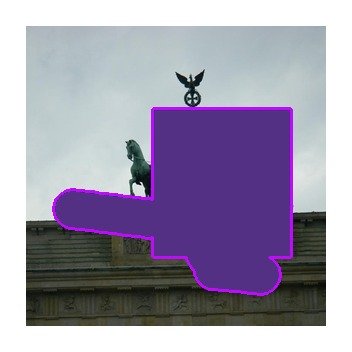} & \includegraphics[width=0.2\linewidth]{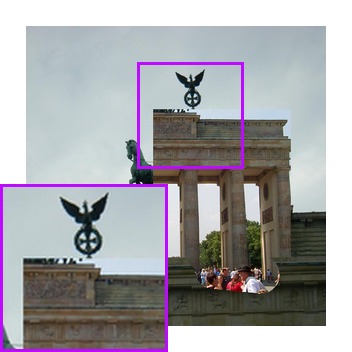} & \includegraphics[width=0.2\linewidth]{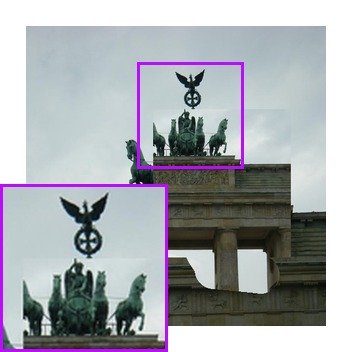} & \includegraphics[width=0.2\linewidth]{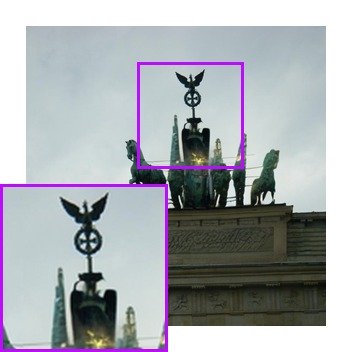} & \includegraphics[width=0.2\linewidth]{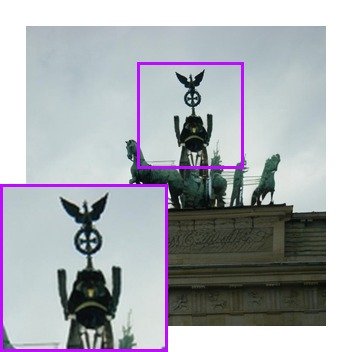} & \includegraphics[width=0.2\linewidth]{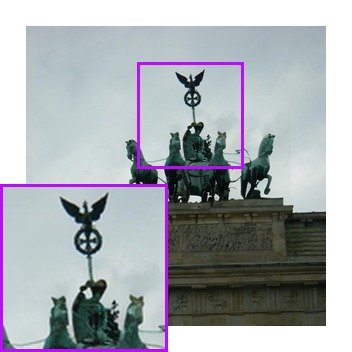} & \includegraphics[width=0.2\linewidth]{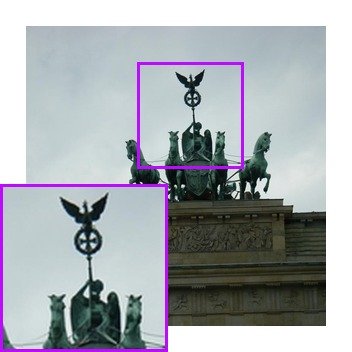} & \includegraphics[width=0.2\linewidth]{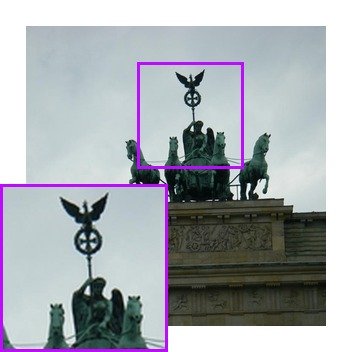} \\
\includegraphics[width=0.2\linewidth]{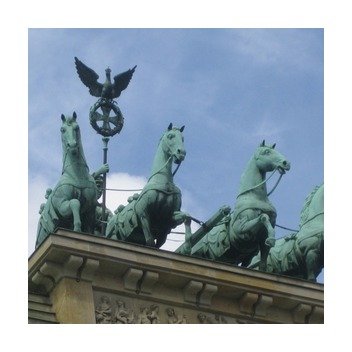} & \includegraphics[width=0.2\linewidth]{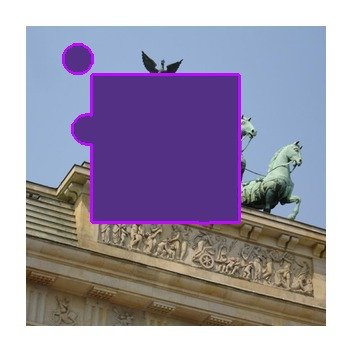} & \includegraphics[width=0.2\linewidth]{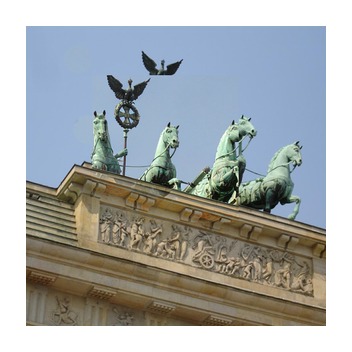} & \includegraphics[width=0.2\linewidth]{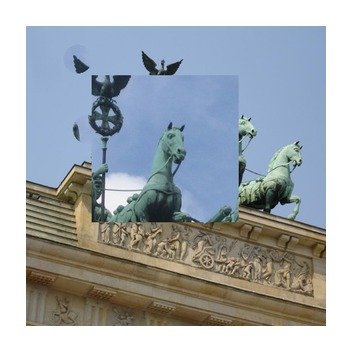} & \includegraphics[width=0.2\linewidth]{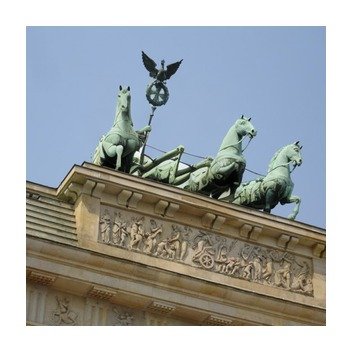} & \includegraphics[width=0.2\linewidth]{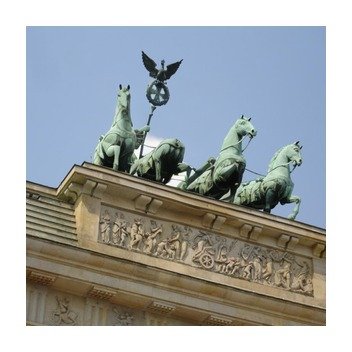} & \includegraphics[width=0.2\linewidth]{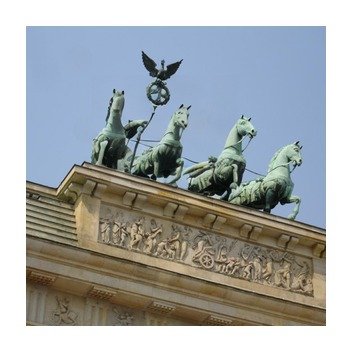} & \includegraphics[width=0.2\linewidth]{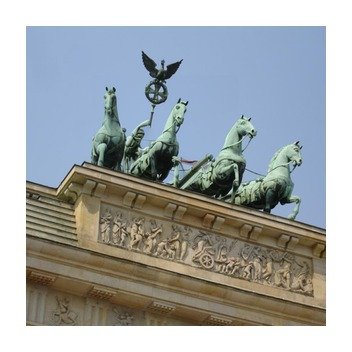} & \includegraphics[width=0.2\linewidth]{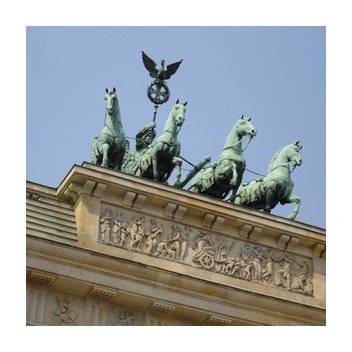} \\
\includegraphics[width=0.2\linewidth]{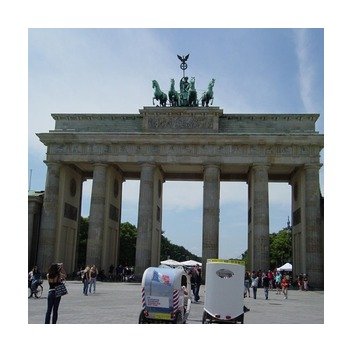} & \includegraphics[width=0.2\linewidth]{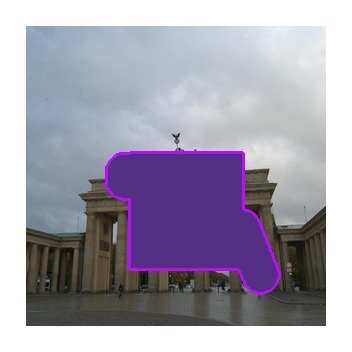} & \includegraphics[width=0.2\linewidth]{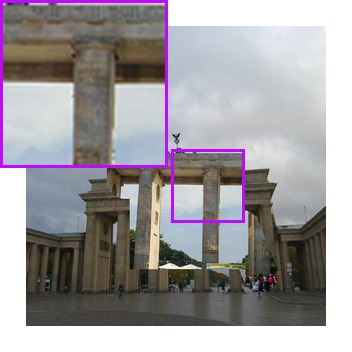} & \includegraphics[width=0.2\linewidth]{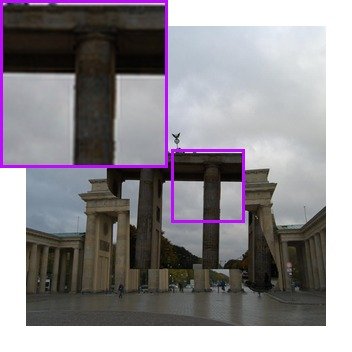} & \includegraphics[width=0.2\linewidth]{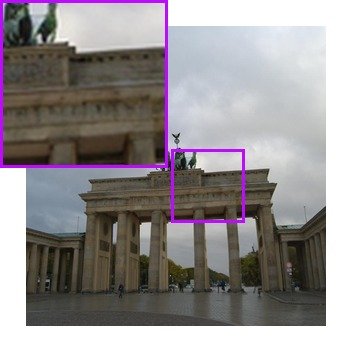} & \includegraphics[width=0.2\linewidth]{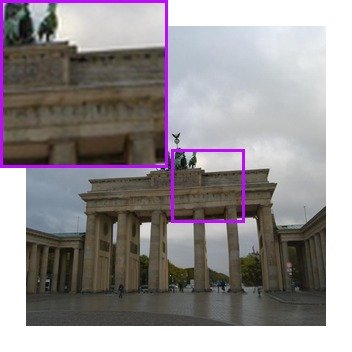} & \includegraphics[width=0.2\linewidth]{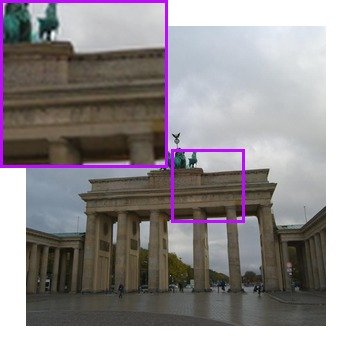} & \includegraphics[width=0.2\linewidth]{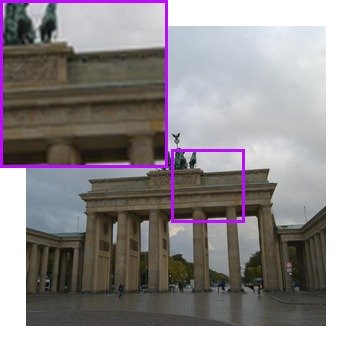} & \includegraphics[width=0.2\linewidth]{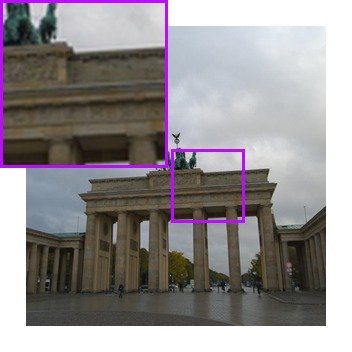} \\
\end{tabular}%
}
\vspace{-0.4cm}
\caption{\textbf{Single-reference image completion on MegaDepth.}}
\label{fig:qual_megadepth_1ref}
\end{figure*}

%% file: figures/4_realbench_qual.tex
\begin{figure*}[t]\centering
\setlength{\tabcolsep}{1pt}\renewcommand{\arraystretch}{0.3}
\resizebox{\linewidth}{!}{%
\begin{tabular}{cccccccc}
 {References} & {Masked query} & {FLUX.2 [klein] 4B} & {Nano Banana Pro} & {LeftRefill\textsuperscript{\textdagger}} & {\textbf{\modelnamesd}} & {\textbf{\modelname}} & {Ground Truth} \\[1pt]
\includegraphics[width=0.2\linewidth]{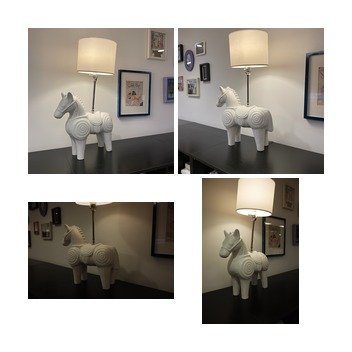} & \includegraphics[width=0.2\linewidth]{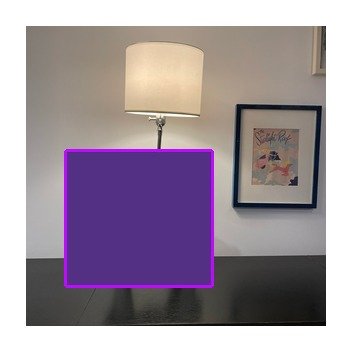} & \includegraphics[width=0.2\linewidth]{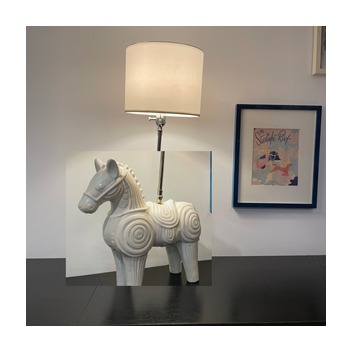} &  \includegraphics[width=0.2\linewidth]{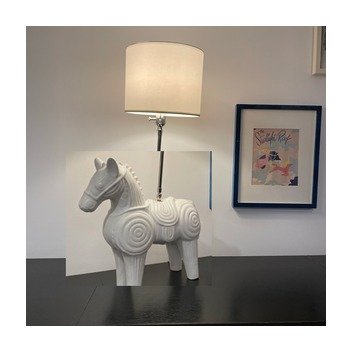} & \includegraphics[width=0.2\linewidth]{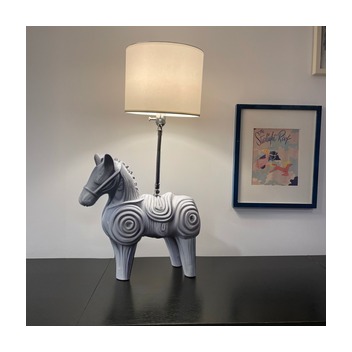} & \includegraphics[width=0.2\linewidth]{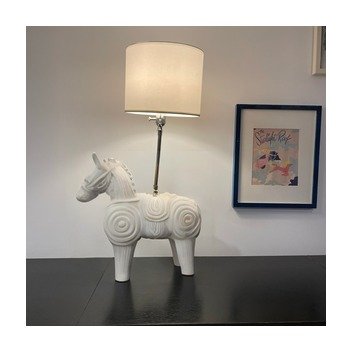} & \includegraphics[width=0.2\linewidth]{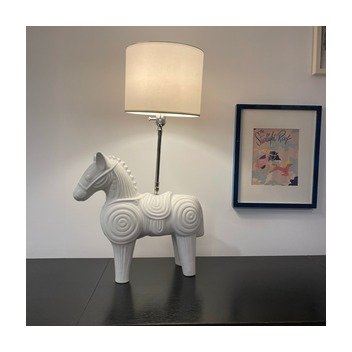} & \includegraphics[width=0.2\linewidth]{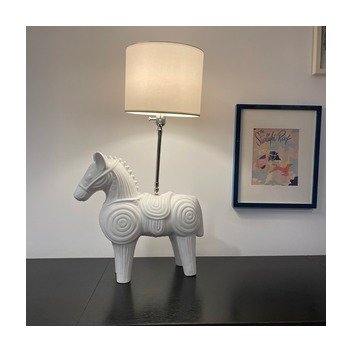} \\
\includegraphics[width=0.2\linewidth]{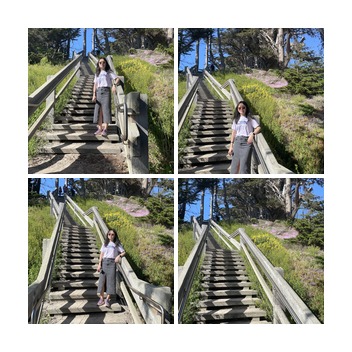} & \includegraphics[width=0.2\linewidth]{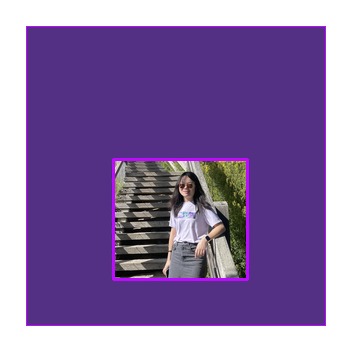} & \includegraphics[width=0.2\linewidth]{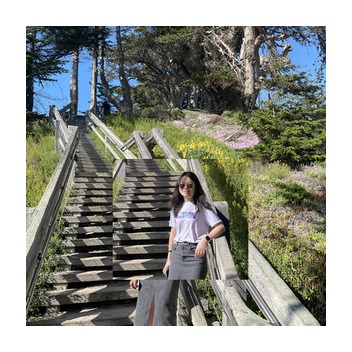} & \includegraphics[width=0.2\linewidth]{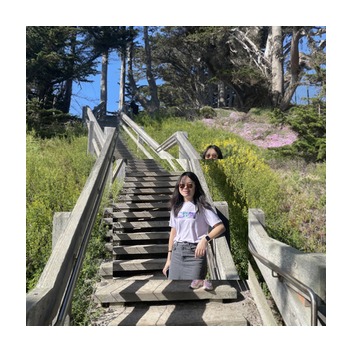} & \includegraphics[width=0.2\linewidth]{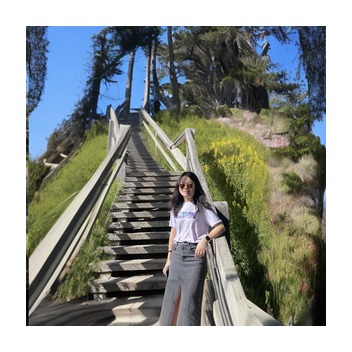} & \includegraphics[width=0.2\linewidth]{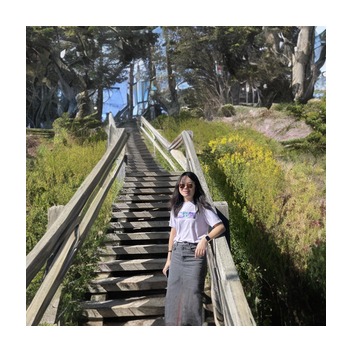} & \includegraphics[width=0.2\linewidth]{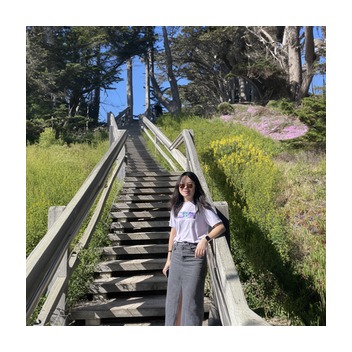} & \includegraphics[width=0.2\linewidth]{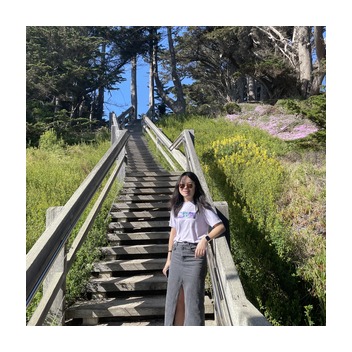} \\
\includegraphics[width=0.2\linewidth]{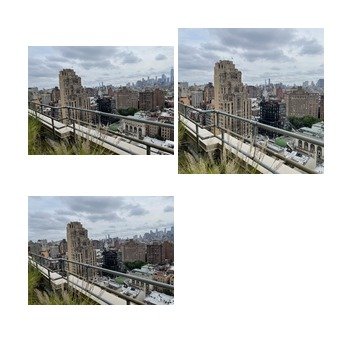} & \includegraphics[width=0.2\linewidth]{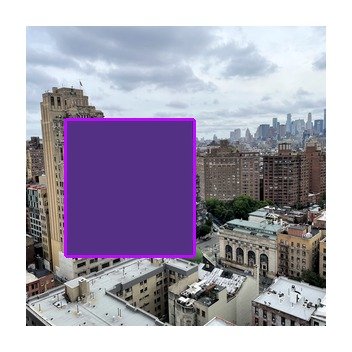} & 
\includegraphics[width=0.2\linewidth]{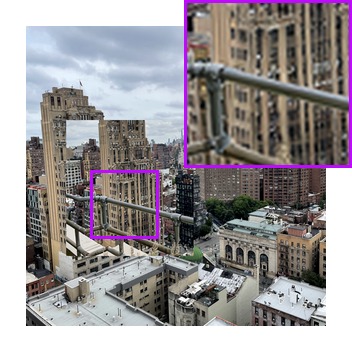} & \includegraphics[width=0.2\linewidth]{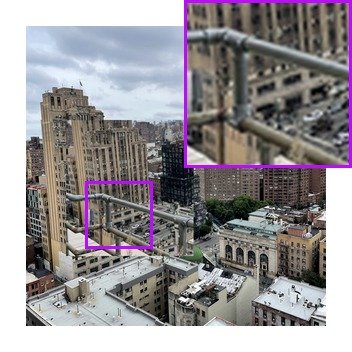} & \includegraphics[width=0.2\linewidth]{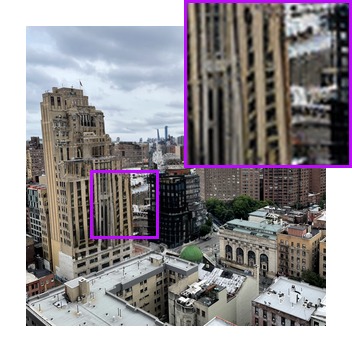} & \includegraphics[width=0.2\linewidth]{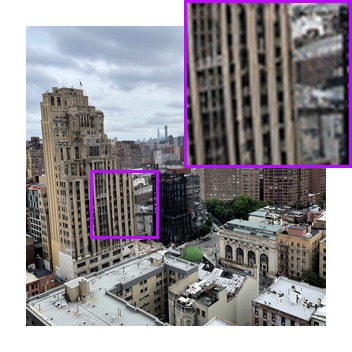} & \includegraphics[width=0.2\linewidth]{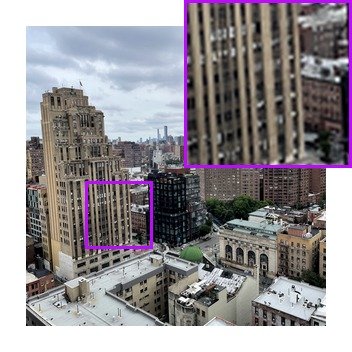} & \includegraphics[width=0.2\linewidth]{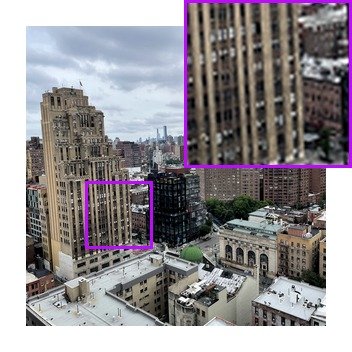} \\
\includegraphics[width=0.2\linewidth]{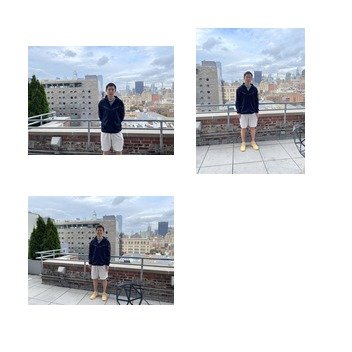} & \includegraphics[width=0.2\linewidth]{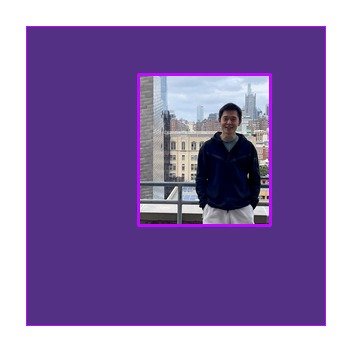} & \includegraphics[width=0.2\linewidth]{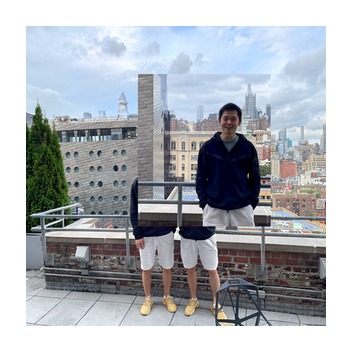} & \includegraphics[width=0.2\linewidth]{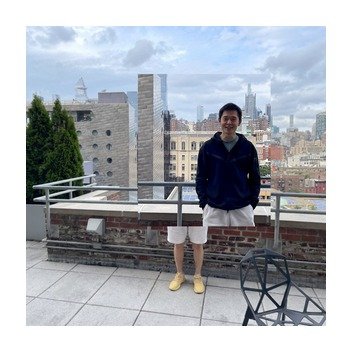} & \includegraphics[width=0.2\linewidth]{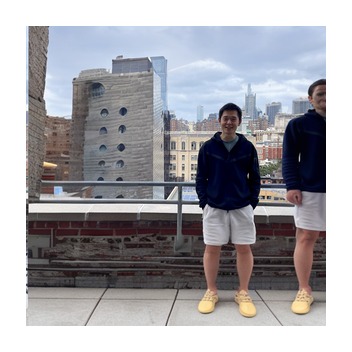} & \includegraphics[width=0.2\linewidth]{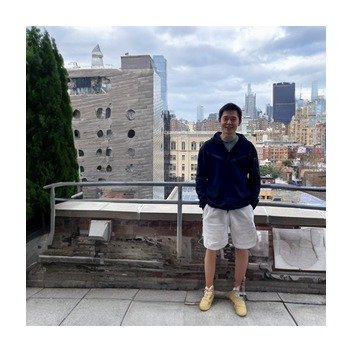} & \includegraphics[width=0.2\linewidth]{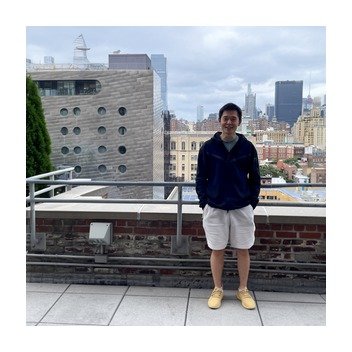} & \includegraphics[width=0.2\linewidth]{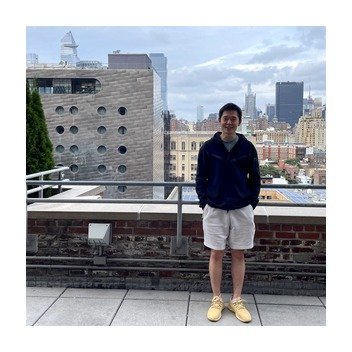} \\
\end{tabular}
}
\vspace{-0.4cm}
\caption{\textbf{Zero-shot multi-reference image completion on RealBench.} \textsuperscript{\textdagger}: The best prediction is shown for one-reference LeftRefill against all references.}
\label{fig:qual_realbench}
\vspace{-0.2cm}
\end{figure*}

%% file: sections/5_conclusion.tex
\section{Conclusion}
\label{sec:conclusion}

We present \modelname{}, a method for reference-guided image completion that uses feed-forward geometry estimates to align reference views. Our dual-path conditioning includes Q-Warp, which provides a merged target-aligned estimate, and R-Warps, which preserve individual observations for the generator to compare and reconcile. Our primary MM-DiT-based \modelname{} model and its U-Net adaptation \modelnamesd{} both support variable reference counts without test-time optimization. \modelname{} achieves state-of-the-art reconstruction performance on MegaDepth and RealBench, surpassing scene-optimized baselines on RealBench with fully feed-forward inference.

%% file: sections/6_statements.tex
\subsection*{AI use statement}
In this work, we did not use generative AI for any tasks requiring disclosure, as these were either performed entirely by the authors or were not applicable to this work. We used generative AI for tasks for which disclosure is recommended: editing and optimizing code to improve experimental efficiency, obtaining feedback on the presentation of experimental results, and refining individual sentences to improve readability and correct grammatical errors.

All AI-assisted code changes were reviewed and tested by the authors, and all AI-assisted suggestions concerning the presentation of results and manuscript text were reviewed before inclusion. Generative AI was not used to determine the scientific conclusions of the work. We take responsibility for the final content of this work, including all text, claims, code, and artifacts produced with the aid of generative AI.

\subsection*{Ethics statement}
To support ethical and responsible use, our data are drawn from publicly available sources and prior works in accordance with applicable ethical standards. This framework is intended for research and should not be used for harmful or malicious purposes. We encourage downstream users to apply the technology responsibly and in accordance with relevant ethical and legal guidelines. The authors declare no conflicts of interest related to this work.

\subsection*{Reproducibility statement}
We support reproducibility by providing complete training and evaluation hyperparameters, together with detailed implementation information, in Appendix~\ref{sec:app:impl}. Where applicable, we also include pseudocode and experiment-specific implementation details. These materials are intended to enable replication of our experimental results.

%% file: sections/X_suppl.tex
\input{sections/X_datasets}

\input{sections/X_implementation}

\section{Additional Experiments}

\input{sections/X_reference_count}

\input{sections/X_ordering}

\input{sections/X_robustness}

\input{sections/X_attention}

\input{sections/X_backbone_scaling}

\input{sections/X_injection}

\section{Additional Benchmark Results}
\label{sec:app:additional-benchmarks}

\input{sections/X_realestate10k}

\input{sections/X_completeme}

\input{figures/X_realestate10k_qual}
\input{figures/X_completeme_qual}

\input{sections/X_additional_quals}

\input{figures/X_megadepth_multiref_qual}

\input{figures/X_megadepth_diverse_qual}

\input{sections/X_failures}

%% file: sections/X_datasets.tex
\section{Dataset Details}
\label{sec:app:datasets}

We use MegaDepth for training and in-domain evaluation, and RealBench to evaluate out-of-distribution generalization. Each completion example consists of a masked target image and reference views of the same scene, with the original target serving as ground truth.

\paragraph{MegaDepth.}
MegaDepth~\citep{li2018megadepth} contains Internet photographs of landmarks and was originally introduced for single-image depth estimation. Its public release covers 196 locations, with camera parameters and depth maps reconstructed using COLMAP structure-from-motion and multi-view stereo. The photographs capture the same structures under different viewpoints, lighting conditions, and occlusions, making them useful for learning to complete images from reference observations. We construct completion examples by masking a target photograph and selecting other views of the same scene as references. During training, we sample between one and four references per example; in-domain evaluation uses one-reference and four-reference configurations. Our model estimates its conditioning geometry directly from the masked target and references using the frozen geometry encoder $\Phi$, instead of using ground truth scene information. We obtain train and test data for MegaDepth following LeftRefill \citep{cao2024leftrefill}.

\paragraph{RealBench.}
RealBench, introduced by RealFill~\citep{tang2024realfill}, contains 33 scenes: 23 for outpainting and 10 for inpainting. Each scene provides a target image, a binary mask, and one to five reference images. The benchmark includes indoor and outdoor scenes with substantial differences in viewpoint, lighting, focus, and subject pose across images. These conditions test whether a model trained on landmark photographs can recover scene-specific content from casually captured references. We evaluate on all 33 scenes using the provided masks and available reference views, without per-scene fine-tuning or test-time optimization; no scenes are used for training.

%% file: sections/X_implementation.tex
\section{Implementation Details}
\label{sec:app:impl}
Both \modelname{} and \modelnamesd{} use a frozen VGGT-$\Omega$-1B geometry encoder\footnote{\url{https://hf.co/facebook/VGGT-Omega/blob/main/vggt_omega_1b_512.pt}.} with 512\,px inputs, a confidence threshold of $0.5$, and mask dilation of $2$. The predicted depth and camera parameters are used to construct Q-Warp and R-Warps, which condition the generator alongside the raw references. Both models are trained on MegaDepth with one to four references per example. We use co-visible masks derived from LoFTR correspondences for $25\%$ of training examples and random synthetic masks otherwise.
Each backbone's frozen text encoder processes the same instruction:
\emph{``Fill in the blacked-out region of the first image, keeping it faithful and consistent with the content, lighting, and details of the reference images.''}
Table~\ref{tab:impl} summarizes the training and inference settings.
\input{tables/X_hyperparameters}

\paragraph{\modelname{}.}
We fine-tune the undistilled FLUX.2-klein-base-4B transformer\footnote{\url{https://hf.co/black-forest-labs/FLUX.2-klein-base-4B}.} in bfloat16 using its rectified-flow objective with logit-normal noise sampling. Images are resized to approximately $512^2$ pixels while preserving their aspect ratio, with both dimensions rounded to multiples of $32$. Q-Warp, raw references, and R-Warps are encoded as separate token blocks and concatenated with the target tokens. We use a micro-batch size of one to accommodate varying image dimensions and reference counts. Training runs on eight H200 GPUs on a single node, without optimizer offload.

\paragraph{\modelnamesd{}.}
We fine-tune Stable Diffusion 2 Inpainting\footnote{\url{https://hf.co/nlightcho/stable-diffusion-2-inpainting} (community upload).} and its ReferenceNet copy in float32. Images are resized with the longer side set to $512$ and edge-padded to $512\times512$. The Q-Warp latent is concatenated with the denoiser input, increasing it from nine to $13$ channels. A trainable ReferenceNet processes the raw references and R-Warps, supplying keys and values to the denoiser's corresponding self-attention layers. After inference, we composite the generated region with the observed target pixels following LeftRefill \citep{cao2024leftrefill}.

We provide our U-Net adaptation process in detail. Formally, let
$\downarrow$ denote nearest-neighbor downsampling to the latent resolution.
\modelnamesd{}'s denoiser input is
\begin{equation}
\mathbf{x}_t =
\left[
\mathbf z_t
\;\middle|\;
\downarrow\mathbf M
\;\middle|\;
\mathcal E(\mathbf I_0^m)
\;\middle|\;
\mathcal E(\bar{\mathbf W})
\right],
\label{eq:sd2-input}
\end{equation}
where the four blocks have $4$, $1$, $4$, and $4$ channels,
respectively. Thus, the Q-Warp latent augments the
standard nine-channel inpainting input to $13$ channels. We initialize the
weights connected to the four added channels to zero, preserving pretrained
behavior at initialization. The ReferenceNet is initialized as a deep copy of the pretrained Stable Diffusion 2 Inpainting U-Net (\textit{i.e.}, \emph{before} the denoiser’s input projection is expanded with the extra channels).

The raw references and R-Warps are processed in a separate reference write
pass. For each $\mathbf R\in\{\mathbf I_1,\ldots,\mathbf I_N,
\mathbf W_1,\ldots,\mathbf W_N\}$, the ReferenceNet receives the standard
no-hole inpainting input
\begin{equation}
\mathbf{x}^{\mathrm{ref}}(\mathbf R)
=
\left[
\mathcal E(\mathbf R)
\;\middle|\;
\mathbf 0
\;\middle|\;
\mathcal E(\mathbf R)
\right]
\end{equation}
at timestep zero. Let $\mathbf H_\ell$ denote the normalized denoiser tokens
entering self-attention layer $\ell$, and let
$\mathbf H^{\mathrm{ref}}_{\ell,j}$ and
$\widetilde{\mathbf H}^{\mathrm{ref}}_{\ell,j}$ denote the corresponding
cached ReferenceNet tokens for $\mathbf I_j$ and $\mathbf W_j$, respectively.
We concatenate all cached reference tokens,
\begin{equation}
\mathbf H_\ell^{\mathrm{cache}}
=
\left[
\mathbf H^{\mathrm{ref}}_{\ell,1}
\;\middle|\;\cdots\;\middle|\;
\mathbf H^{\mathrm{ref}}_{\ell,N}
\;\middle|\;
\widetilde{\mathbf H}^{\mathrm{ref}}_{\ell,1}
\;\middle|\;\cdots\;\middle|\;
\widetilde{\mathbf H}^{\mathrm{ref}}_{\ell,N}
\right],
\label{eq:sd2-ref-cache}
\end{equation}
and compute self-attention as
\begin{align}
\mathbf Q_\ell &= \mathbf H_\ell\mathbf W_\ell^Q, \\
\mathbf K_\ell &=
\left[
\mathbf H_\ell
\;\middle|\;
\mathbf H_\ell^{\mathrm{cache}}
\right]\mathbf W_\ell^K,
\\
\mathbf V_\ell &=
\left[
\mathbf H_\ell
\;\middle|\;
\mathbf H_\ell^{\mathrm{cache}}
\right]\mathbf W_\ell^V, \\
\operatorname{Attn}_\ell &=
\operatorname{softmax}\!\left(
\frac{\mathbf Q_\ell\mathbf K_\ell^\top}{\sqrt{d}}
\right)\mathbf V_\ell .
\label{eq:sd2-ref-attn}
\end{align}
Thus, denoiser queries attend jointly to their own tokens and to cached tokens
from every raw reference and R-Warp. Text cross-attention is unchanged.
Because the reference tokens are concatenated along the sequence dimension,
the same weights support a variable number of references $N$. After inference,
we composite the generated content within $\mathbf M$ with the observed target
pixels.

\noindent \textbf{Baselines.} For all methods we evaluate ourselves, we use the same target image, reference images, and evaluation mask. We preserve the observed target pixels before computing metrics: given a raw prediction \(y\), target \(x\), and binary hole mask \(m\), the evaluated image is \(m\odot y+(1-m)\odot x\). Thus, changes outside the masked region do not affect the evaluation.

\noindent \textit{(1) Zero-shot image editors.} For Qwen Image Edit~\citep{wu2025qwenimagetechnicalreport}, BAGEL~\citep{deng2025emerging}, and all FLUX.2 variants~\citep{labs2025flux2}, we provide the masked query as the first image, followed by the references. Since these zero-shot models do not accept a separate binary mask through their evaluated interfaces, the missing region is blacked out in the query image. Nano Banana Pro~\citep{google2026nanobananapro} uses the same input format, while GPT Image 2~\citep{openai2026gptimage2} receives an explicit RGBA edit mask, with the hole transparent and the observed region opaque. All text-conditioned baselines use the same completion instruction as \modelname{}. We use a fixed protocol for each model without per-example prompt tuning or best-of-multiple output selection.\looseness-1

\noindent \textit{(2) Inpainting baselines.} FLUX.1 Fill [dev]~\citep{labs2024flux}, Paint-by-Example~\citep{yang2023paint}, LeftRefill~\citep{cao2024leftrefill} and CorrFill~\citep{liu2025corrfill} use their respective inpainting interfaces with the same target mask. Since LeftRefill and CorrFill support only a single reference in their available implementations, we follow RealFill~\citep{tang2024realfill} to sample one reference per scene for multi-reference evaluation.

\noindent \textit{(3) Results from prior work.} The RealBench results for SD2-Inpaint~\citep{rombach2022high}, Adobe Generative Fill~\citep{adobe2024photoshop}, TransFill~\citep{zhou2021transfill}, RealFill~\citep{tang2024realfill}, and GeoComplete~\citep{lin2026geocomplete} (Table~\ref{tab:realbench}) are taken from prior publications~\citep{lin2026geocomplete, tang2024realfill} and follow their respective evaluation protocols.

%% file: tables/X_hyperparameters.tex
\begin{table}[htbp]
\centering
\small
\caption{\textbf{Training and inference settings.}}
\vspace{-0.3cm}
\begin{tabular}{lll}
\toprule
& \textbf{\modelname{}} & \textbf{\modelnamesd{}} \\
\midrule
Backbone           & FLUX.2-klein-base-4B & SD2 inpainting \\
Parameterization   & Rectified flow & $\epsilon$-prediction \\
Fine-tuning        & Full & Full \\
Precision          & bfloat16 & float32 \\
Resolution         & Variable, area $\approx 512^2$ & $512\times512$ \\
\midrule
Optimizer          & AdamW & AdamW \\
Learning rate      & $3\times10^{-5}$ & $3\times10^{-5}$ \\
LR schedule        & Cosine & Cosine to $0$ \\
Warmup steps       & $200$ & $120$ \\
Gradient clipping  & $1.0$ & $1.0$ \\
Micro-batch / GPU  & $1$ & $1$ \\
Grad. accumulation & $1$ & $8$ \\
GPUs               & $8\times$H200 & $2\times$H200 \\
Effective batch    & $8$ & $16$ \\
Sharding           & DeepSpeed ZeRO-2 & DeepSpeed ZeRO-2 \\
Peak memory / GPU  & $\sim$30 GiB & $\sim$31 GiB \\
Grad. checkpointing & Yes & Yes \\
Training steps     & $24{,}000$ & $8{,}000$ \\
Seed               & $0$ & $0$ \\
\midrule
Sampling           & Rectified flow & DPM++ 2M Karras \\
Sampling steps     & $28$ & 25 \\
Guidance scale     & $1.0$ & $7.5$ \\
\bottomrule
\end{tabular}
\label{tab:impl}
\end{table}

%% file: sections/X_reference_count.tex
\subsection{Reference-Count Generalization}
\label{sec:app:refcount}

\input{tables/4_n_refs_heatmaps}

Table~\ref{tab:nrefs} compares the number of references used during training
with those available at inference. The columns indicate the maximum number of
references supplied at inference: for evaluation budget $K$, each scene $s$ uses
the first $\min(K,n_s)$ references from its fixed canonical ordering, where
$n_s$ is the number available for that scene. Every entry averages over the same 33 RealBench scenes.
Sampling $N\in\{1,\ldots,4\}$ during
training achieves the highest average PSNR$_\mathrm{mask}$ ($17.91$\,dB)
across one to five inference references. In contrast, fixed-count training is
less robust when the number of available references changes: the strongest
fixed-count setting, $N=2$, reaches an average of $17.50$\,dB, $0.41$\,dB
below our variable-count training scheme. 

\input{tables/X_fifth_reference}

The $N\in\{1,\ldots,4\}$ model also
outperforms every alternative training configuration at all five evaluated
reference counts.
Under this training scheme, performance increases from $16.91$\,dB with one
reference to $17.84$, $18.17$, and $18.29$\,dB with two, three, and four
references, respectively. Notably, the same model reaches $18.35$\,dB with
five references, despite never observing five-reference examples during
training. Extending the training range to $N\in\{1,\ldots,5\}$ does not improve
this generalization and instead lowers the average to $17.17$\,dB. These
results support variable-count training with $N\in\{1,\ldots,4\}$ as a robust
choice across different numbers of available reference views.\looseness-1

Additionally, to understand the similar performance between four- and five-reference evaluation settings, we conduct a paired inference analysis on the six RealBench scenes with five references to assess the contribution of the fifth view. We hold the \modelname{} model, target, first four
ordered references, mask, and sampling seed fixed, then add only the fifth
reference. Table~\ref{tab:fifth-ref-probe} shows that the fifth reference
increases warp-union coverage by $1.86$ percentage points
($0.9795\rightarrow0.9981$), but changes mean PSNR$_\mathrm{mask}$ by only
$+0.002$\,dB. This average obscures heterogeneous scene-level effects, ranging
from $-1.09$ to $+0.69$\,dB. Thus, the fifth view is not uniformly redundant:
it can provide additional geometric support without improving the \emph{average}
reconstruction quality. This pattern is consistent with additional views
sometimes providing complementary evidence and sometimes introducing
conflicting or low-quality evidence.\looseness-1

Together, these results support variable-reference completion as a setting in
which complementary views can improve reconstruction, while also showing that additional references are not uniformly beneficial. Training with variable
reference counts allows \modelname{} to exploit this evidence without assuming
a fixed number of views or requiring retraining when additional references
are available.

%% file: tables/4_n_refs_heatmaps.tex
\begin{wraptable}{r}{0.57\linewidth}
\vspace{-1.0em}
\centering
\small
\caption{\textbf{Reference-count generalization for \modelname{}.}
Colors indicate performance:
\protect\colorbox{clo}{\strut low}
$\rightarrow$
\protect\colorbox{cmid}{\strut mid}
$\rightarrow$
\protect\colorbox{chi}{\strut high}.}
\label{tab:nrefs}
\setlength{\tabcolsep}{3.2pt}
\renewcommand{\arraystretch}{1.10}
\vspace{-0.2cm}
\resizebox{\linewidth}{!}{%
\begin{tabular}{lcccccc}
\toprule
Train $\downarrow$ / Max. eval refs. $\rightarrow$ & 1 & 2 & 3 & 4 & 5 & Avg. \\
\midrule
$N{=}1$
& \cellcolor{cmid!64!clo}16.22
& \cellcolor{cmid!58!clo}16.13
& \cellcolor{cmid!59!clo}16.15
& \cellcolor{cmid!83!clo}16.52
& \cellcolor{cmid!84!clo}16.53
& 16.31 \\

$N{=}2$
& \cellcolor{cmid!61!clo}16.18
& \cellcolor{chi!59!cmid}17.72
& \cellcolor{chi!66!cmid}17.82
& \cellcolor{chi!71!cmid}17.90
& \cellcolor{chi!71!cmid}17.90
& 17.50 \\

$N{=}3$
& \cellcolor{cmid!20!clo}15.53
& \cellcolor{chi!23!cmid}17.15
& \cellcolor{chi!57!cmid}17.68
& \cellcolor{chi!77!cmid}18.00
& \cellcolor{chi!82!cmid}18.08
& 17.29 \\

$N{=}4$
& \cellcolor{cmid!0!clo}15.21
& \cellcolor{chi!17!cmid}17.05
& \cellcolor{chi!44!cmid}17.48
& \cellcolor{chi!75!cmid}17.96
& \cellcolor{chi!71!cmid}17.91
& 17.12 \\

$N{=}5$
& \cellcolor{cmid!39!clo}15.83
& \cellcolor{chi!38!cmid}17.38
& \cellcolor{chi!66!cmid}17.82
& \cellcolor{chi!87!cmid}18.15
& \cellcolor{chi!85!cmid}18.12
& 17.46 \\

$N \in \{1,2\}$
& \cellcolor{cmid!69!clo}16.30
& \cellcolor{chi!60!cmid}17.73
& \cellcolor{chi!46!cmid}17.51
& \cellcolor{chi!60!cmid}17.73
& \cellcolor{chi!56!cmid}17.67
& 17.39 \\

$N \in \{1,2,3\}$
& \cellcolor{cmid!62!clo}16.19
& \cellcolor{chi!54!cmid}17.63
& \cellcolor{chi!78!cmid}18.01
& \cellcolor{chi!81!cmid}18.06
& \cellcolor{chi!79!cmid}18.03
& 17.58 \\

$\mathbf{N \in \{1,2,3,4\}}$ (\modelname)
& \cellcolor{chi!8!cmid}\textbf{16.91}
& \cellcolor{chi!67!cmid}\textbf{17.84}
& \cellcolor{chi!88!cmid}\textbf{18.17}
& \cellcolor{chi!96!cmid}\textbf{18.29}
& \cellcolor{chi!100!cmid}\textbf{18.35}
& \textbf{17.91} \\

$N \in \{1,2,3,4,5\}$
& \cellcolor{cmid!42!clo}15.88
& \cellcolor{chi!17!cmid}17.05
& \cellcolor{chi!30!cmid}17.26
& \cellcolor{chi!59!cmid}17.71
& \cellcolor{chi!73!cmid}17.93
& 17.17 \\
\bottomrule
\end{tabular}%
}
\vspace{-1.0em}
\end{wraptable}

%% file: tables/X_fifth_reference.tex
\begin{wraptable}{r}{0.33\textwidth}
\centering
\vspace{-0.4cm}
\small
\setlength{\tabcolsep}{4pt}
\caption{\textbf{Paired fifth-reference diagnostic.}
}
\label{tab:fifth-ref-probe}
\vspace{-0.2cm}
\resizebox{\linewidth}{!}{
\begin{tabular}{lrrrr}
\toprule
& \multicolumn{2}{c}{PSNR$_\mathrm{mask}$ $\uparrow$}
& \multicolumn{2}{c}{Warp coverage $\uparrow$} \\
\cmidrule(lr){2-3}\cmidrule(lr){4-5}
Scene & $N{=}4$ & $\Delta_{5-4}$ & $N{=}4$ & $\Delta_{5-4}$ \\
\midrule
0  & 14.54 & +0.34 & 1.0000 & +0.0000 \\
4  & 16.75 & +0.69 & 1.0000 & +0.0000 \\
6  & 14.10 & +0.02 & 1.0000 & +0.0000 \\
9  & 17.61 & -1.09 & 0.9704 & +0.0217 \\
10 & 20.43 & -0.22 & 0.9064 & +0.0898 \\
17 & 21.37 & +0.26 & 1.0000 & +0.0000 \\
\midrule
Mean & 17.47 & \textbf{+0.002} & 0.9795 & \textbf{+0.0186} \\
\bottomrule
\end{tabular}
}
\vspace{-0.5cm}
\end{wraptable}

%% file: sections/X_ordering.tex
\subsection{Reference-Order Sensitivity}
\label{sec:app:ordering}

We evaluate whether reconstruction quality remains stable when the reference images are reordered, comparing both backbones with and without warp conditioning. For each RealBench scene with at least three references, we generate completions under $K=8$ random reference orderings while holding the reference set and initial noise fixed.
Within the masked region, we measure \emph{output agreement}, the mean pairwise PSNR between completions from different orderings, and \emph{quality variation}, the standard deviation of PSNR against ground truth across orderings. Higher output agreement indicates more similar predictions, while lower quality variation indicates more consistent reconstruction accuracy. Both statistics are averaged across scenes.

\input{tables/X_ordering}

Table~\ref{tab:perm} shows that both variants maintain consistent reconstruction quality across the tested orderings, with average quality variation of $0.163$\,dB for \modelname{} and $0.037$\,dB for \modelnamesd{}. For \modelname{}, warp conditioning also increases output agreement from $24.5$ to $28.6$\,dB and reduces quality variation from $0.201$ to $0.163$\,dB. For \modelnamesd{}, the no-warp control produces nearly identical outputs across orderings; adding warps decreases output agreement from $64.3$ to $32.1$\,dB and increases quality variation from $0.001$ to $0.037$\,dB. Although reordering can therefore change the generated content, its effect on reconstruction quality remains small on average for both variants, supporting their robustness to reference order under the tested conditions.

%% file: tables/X_ordering.tex
\begin{wraptable}{r}{0.50\textwidth}
\centering
\small
\vspace{-1em}
\setlength{\tabcolsep}{4pt}
\caption{\textbf{Sensitivity to reference order.}
Output agreement measures pairwise PSNR$_\mathrm{mask}$ across eight orderings; quality variation is the standard deviation of PSNR$_\mathrm{mask}$ against ground truth.}
\label{tab:perm}
\resizebox{\linewidth}{!}{
\begin{tabular}{@{}lcc@{}}
\toprule
Model & Output agreement $\uparrow$ & Quality variation $\downarrow$ \\
\midrule
FLUX, no warps & 24.5 & 0.201 \\
\modelname{} & 28.6 & 0.163 \\
\midrule
SD2 Inpaint, no warps & 64.3 & 0.001 \\
\modelnamesd{} & 32.1 & 0.037 \\
\bottomrule
\end{tabular}
}
\vspace{-0.3cm}
\end{wraptable}

%% file: sections/X_robustness.tex
\input{figures/4_robustness}

\subsection{Robustness to Natural View Separation and Geometry Error}
\label{sec:app:robustness}

To test whether \modelname{} remains reliable when reference evidence is challenging,
we separately examine naturally separated query vs. reference views and controlled errors in the
pose and depth used to construct its warp inputs.

\noindent \textbf{Natural view separation.}
For a query and its references, we define a scene's
natural view separation as the nearest reference's frozen VGGT-$\Omega$ estimated relative
rotation,
\begin{equation}
\Delta R_{\min}=\min_i\ \arccos\!\left(
\frac{\operatorname{tr}(\hat R_q\hat R_i^{\mathsf T})-1}{2}\right),
\end{equation}
where $\hat R_q$ and $\hat R_i$ are the estimated query and reference rotations. We evaluate our model across levels of natural view separation, grouping scenes by $\Delta R_{\min}$; a larger $\Delta R_{\min}$ indicates that no reference is closely aligned with the query.

Fig.~\ref{fig:view-separation}
displays our model performance against $\Delta R_{\min}$ bins.
As discussed in Section~\ref{sec:analysis}, neither backbone shows a consistent decline in performance as viewpoint separation increases. In particular, across all RealBench scenes, \modelname{}'s per-scene Pearson correlation between \(\Delta R_{\min}\) and PSNR\(_{\mathrm{mask}}\) is \(r=+0.23\) (\(p=0.20\)). Although scene content and mask difficulty also vary with viewpoint, these results suggest that neither backbone consistently degrades when no closely aligned reference is available.

Fig.~\ref{fig:megadepth-view-separation-examples-2} compares \modelname{} against two strong publicly available multi-reference baselines, Nano Banana Pro and FLUX.2 [klein] 9B, using the same four references. PSNR$_{\mathrm{mask}}$ is computed exclusively within the masked region and is thus unaffected by background compositing. In the top row, the closest reference differs by only $9.4^\circ$ in estimated rotation but depicts the basilica in a tight, upward-looking crop. Both baselines fail to reconstruct the target structure, whereas \modelname{} recovers the façade's columns and windows from the query viewpoint. In the bottom row, references range from wide views of the gate to a roofline close-up, with a minimum rotation difference of $20.8^\circ$. Nano Banana Pro performs relatively well but achieves lower PSNR$_{\mathrm{mask}}$ than \modelname{}, while FLUX.2 [klein] 9B hallucinates a fifth horse and introduces lower-right artifacts. With a 4B backbone, less than half the parameter count of the 9B baseline, \modelname{} preserves target-view structure in both examples, including the gate's decorative frieze and rooftop sculpture silhouettes.

\input{figures/X_geometry_calibration}

\noindent \textbf{Controlled geometry error.} We also evaluate \modelname{} under test-time errors in the geometry used to make its warp inputs
without retraining. The target image and raw reference images stay fixed; only the Q-Warp and
R-Warps change. For reference $i$, let its predicted camera be $[R_i\mid t_i]$ and depth be $D_i$.
We draw $\omega_i,\rho_i\sim\mathcal{N}(0,\sigma_{\rm pose}^2I)$ and
$\epsilon_i\sim\mathcal{N}(0,\sigma_{\rm depth}^2)$, then perturb the geometry as
\begin{equation}
\tilde R_i=\exp([\omega_i]_\times)R_i,\qquad
\tilde t_i=\exp([\omega_i]_\times)t_i+\rho_i,\qquad
\tilde D_i=e^{\epsilon_i}D_i.
\end{equation}
We then rebuild Q-Warp and R-Warps from the perturbed geometry; the query camera is unchanged. We also test three availability failures: removing all warped inputs, removing a random
nonempty subset of R-Warps, and independently zeroing cells of a $4\times4$ warp grid with
probability $0.5$. Visual examples for our perturbation experiments are shown in Fig.~\ref{fig:robustness}.

Fig.~\ref{fig:vggt-rotation-calibration} illustrates that
both pose and depth sweeps are on a meaningful scale. For pose, on a fixed sample of 100 held-out MegaDepth pairs, we run
VGGT-$\Omega$ on the same masked-query/reference inputs used for warping and compare its predicted
relative rotation with MegaDepth's SfM relative rotation. The observed errors have median $0.47^\circ$, 75th percentile $0.74^\circ$,
and 90th percentile $1.32^\circ$. The median rotations
caused by $\sigma_{\rm pose}=0.005$, $0.010$, and $0.020$ are respectively $0.44^\circ$,
$0.88^\circ$, and $1.77^\circ$. Thus, $\sigma_{\rm pose}=0.005$ and $0.010$ cover the typical-to-high observed error range, while $\sigma_{\rm pose}=0.020$ provides a conservative high-error condition beyond it.

For depth, the perturbation is one log-normal scale factor per reference, so we measure relative
depth \emph{scale} mismatch rather than pixelwise depth error. On 100 held-out MegaDepth pairs with MVS
depth maps for both views, we robustly align VGGT depth and MVS depth within each frame, then take
the difference between the reference and query log-scale offsets. The absolute mismatch has median $0.0281$, 75th percentile $0.0510$, and
90th percentile $0.0956$. Similarly to pose, the first two settings cover the empirically observed mismatch distribution, whereas $\sigma_{\rm depth}=0.160$ deliberately tests a substantially larger relative scale error.

We compare our perturbed performance against Nano Banana Pro, the strongest baseline without per-scene fine-tuning.
Table~\ref{tab:robustness} shows \modelname{}'s and \modelnamesd{}'s reconstruction fidelity under different levels of geometry perturbations and warp-availability failures.
\modelname{}'s performance remains substantially above Nano Banana Pro across the entire
geometric perturbation range. Our PSNR$_{\mathrm{mask}}$ is $18.35$ when clean and
$17.82$, $17.16$, and $16.33$ under
$\{0.005,0.040\}$, $\{0.010,0.080\}$, and $\{0.020,0.160\}$, respectively.
Thus, even at the upper perturbation level, \modelname{} exceeds Nano Banana Pro
($13.56$) by $2.77$\,dB. \modelnamesd{} shows the
same ordering: $15.58$, $15.28$, $14.83$, and $14.43$ across these four
conditions, remaining above Nano Banana Pro throughout.

\input{figures/X_robustness_examples}

The three rightmost columns isolate warp availability from geometry, where the indicated warp evidence is removed. Removing a
random nonempty subset of R-Warps has a small effect on both backbones
($18.35\!\rightarrow\!18.01$ for \modelname{} and
$15.58\!\rightarrow\!15.27$ for \modelnamesd{}), and both remain above Nano Banana Pro. Dropping independent $4{\times}4$ warp-grid cells is a
stronger partial failure: \modelname{} retains $16.57$
PSNR$_{\mathrm{mask}}$, while \modelnamesd{} reaches $14.00$, still outperforming Nano Banana Pro. Removing all warped inputs has the largest effect,
reducing \modelname{} to $14.31$ and \modelnamesd{} to $12.15$
PSNR$_{\mathrm{mask}}$. Thus, both models tolerate partial loss of geometric
evidence, while the full-removal ablation directly confirms that the Q-Warp and R-Warps
make a significant contribution to our performance. Our primary \modelname{} remains
above the next best baseline even with no warp inputs.\looseness-1

\input{figures/X_perturbation_examples}
\input{figures/X_qwarp_corrections}

Fig.~\ref{fig:robustness-examples} also gives qualitative controlled-error
examples. For both scenes, the target and raw references are fixed; only Q-Warp
and R-Warps are rebuilt using
$(\sigma_{\rm pose},\sigma_{\rm depth})=(.020,.160)$. The clean-to-perturbed
PSNR$_{\mathrm{mask}}$ changes are modest
($20.15\rightarrow19.53$ for the top scene and $17.33\rightarrow17.17$ for the
bottom scene) with little visible change in the outputs, consistent with the aggregate robustness results above. Additionally, Fig.~\ref{fig:qwarp-corrections} shows that \modelname{} can recover plausible scene structure from imperfect Q-Warps. In the natural example, the Q-Warp misprojects parts of the table and neon sign, yet the completed image restores a coherent tabletop and sign outline. In the controlled example, pose and depth perturbations to the Q-Warp distort the paintings and surrounding wall, while the completion recovers clean frame boundaries and consistent wall geometry. Removing R-Warps causes the completions to follow the faulty Q-Warp more closely, carrying over errors in proportions and spatial layout. With R-Warps, the model recovers geometry closer to the ground truth.\looseness-1

Together, these experiments show that \modelname{} tolerates substantial pose and relative depth-scale errors, as well as partial loss of warped evidence. Performance degrades more substantially when warp information is heavily corrupted or removed entirely, further demonstrating the importance of geometry-aligned conditioning.\looseness-1

%% file: figures/4_robustness.tex
\begin{figure*}[t]
\centering
\setlength{\tabcolsep}{1pt}
\renewcommand{\arraystretch}{1.0}
\begin{tabular}{@{}c c c | c c c @{}}
& & & \multicolumn{3}{c}{\textbf{pose/depth jitter $\{\sigma_{\rm pose},\sigma_{\rm depth}\}$}} \\
& fixed input & clean & $\{0.005,0.040\}$ & $\{0.010,0.080\}$ & $\{0.020,0.160\}$ \\
Q-Warp &
\includegraphics[width=.155\linewidth]{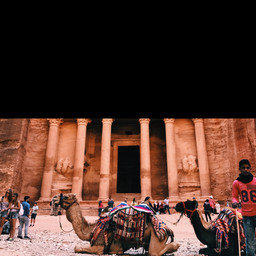} &
\includegraphics[width=.155\linewidth]{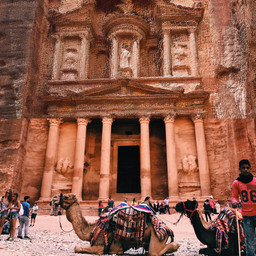} &
\includegraphics[width=.155\linewidth]{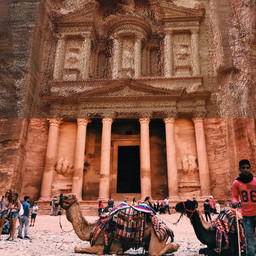} &
\includegraphics[width=.155\linewidth]{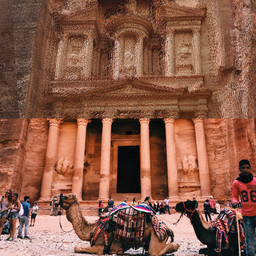} &
\includegraphics[width=.155\linewidth]{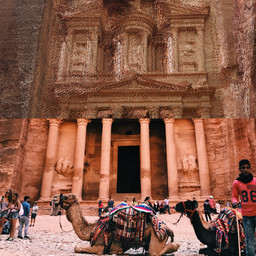} \\
R-Warp $j$ &
\includegraphics[width=.155\linewidth]{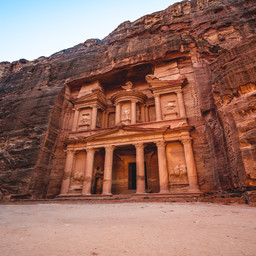} &
\includegraphics[width=.155\linewidth]{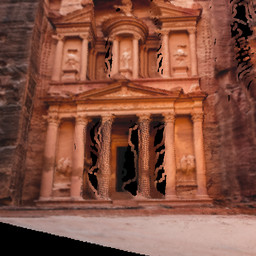} &
\includegraphics[width=.155\linewidth]{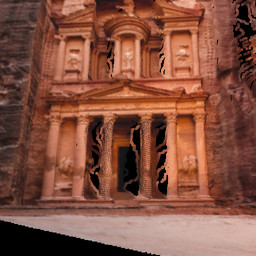} &
\includegraphics[width=.155\linewidth]{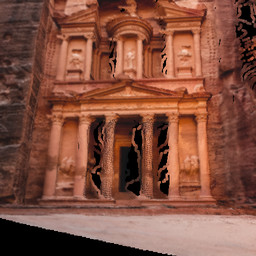} &
\includegraphics[width=.155\linewidth]{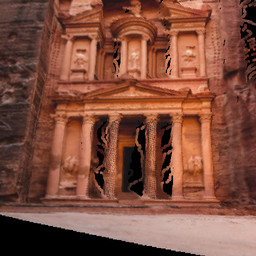} \\
\end{tabular}

\vspace{.35em}

\begin{tabular}{@{}c c c | c c c@{}}
& & & \multicolumn{3}{c}{\textbf{warp-availability failures}} \\
& fixed input & clean & drop R-Warp $j$ & $4{\times}4$ patches & no warps \\
Q-Warp &
\includegraphics[width=.155\linewidth]{assets/robustness_conditions/blacked_target.jpg} &
\includegraphics[width=.155\linewidth]{assets/robustness_conditions/clean_merged_fill.jpg} &
\includegraphics[width=.155\linewidth]{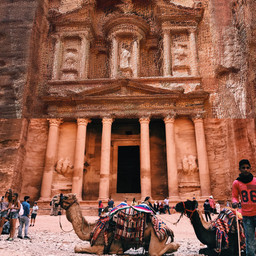} &
\includegraphics[width=.155\linewidth]{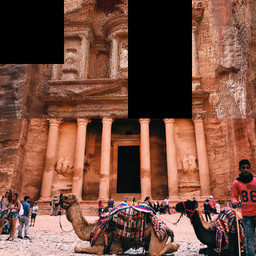} &
\includegraphics[width=.155\linewidth]{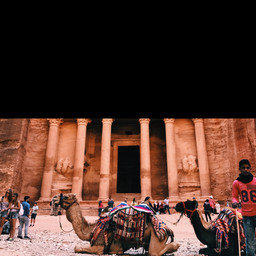} \\
R-Warp $j$ &
\includegraphics[width=.155\linewidth]{assets/robustness_conditions/raw_reference_selected.jpg} &
\includegraphics[width=.155\linewidth]{assets/robustness_conditions/clean_rwarp_selected.jpg} &
\includegraphics[width=.155\linewidth]{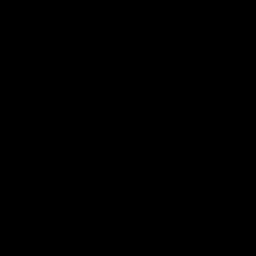} &
\includegraphics[width=.155\linewidth]{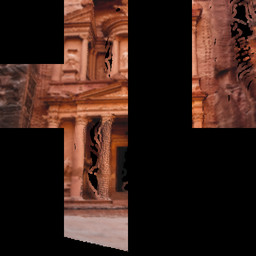} &
\includegraphics[width=.155\linewidth]{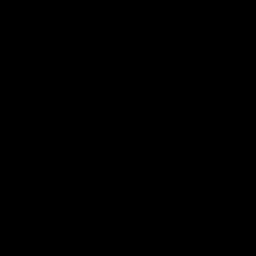} \\
\end{tabular}
\vspace{-0.2cm}
\caption{\textbf{Inference-time geometry and warp-availability intervention examples.}
\emph{Top:} three paired pose/depth jitter settings used in Table~\ref{tab:robustness}; \emph{Bottom:} warp-availability failures. Each row begins with its fixed source image, followed by the conditioning images supplied to
the model.}
\label{fig:robustness}
\vspace{-0.2cm}
\end{figure*}

%% file: figures/X_geometry_calibration.tex
\begin{figure}[t]\centering
\includegraphics[width=.495\linewidth]{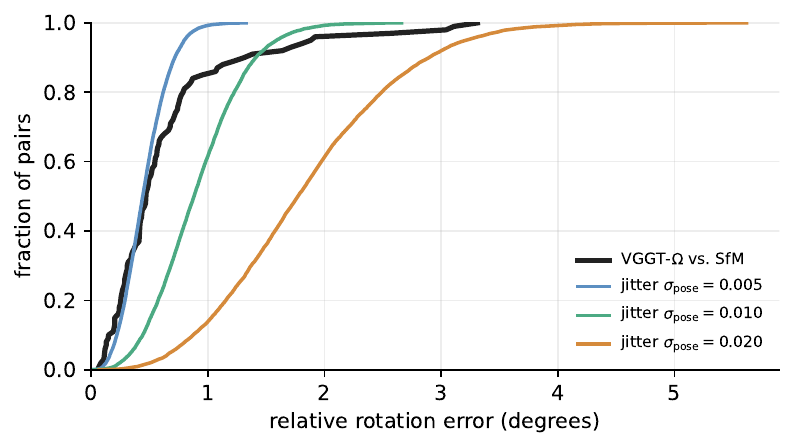}\hfill
\includegraphics[width=.495\linewidth]{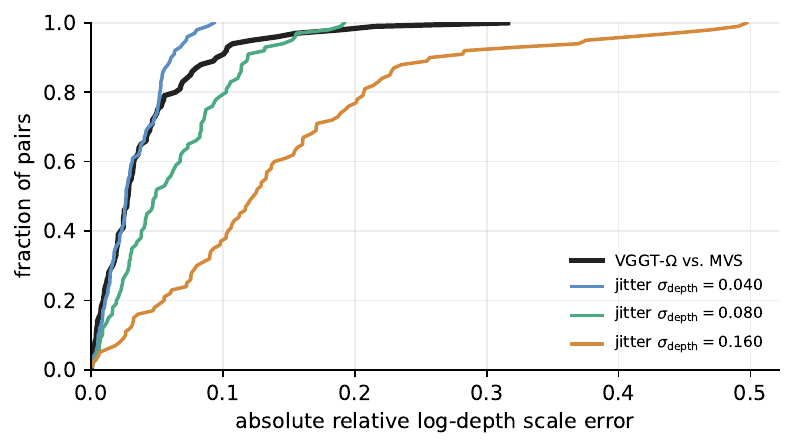}
\vspace{-0.4cm}
\caption{\textbf{Calibrating synthetic geometry jitter.} \emph{Left:} VGGT-$\Omega$'s predicted relative rotation with SfM relative rotation (black). \emph{Right:} VGGT-$\Omega$'s relative depth-scale mismatch with MVS (black).}
\label{fig:vggt-rotation-calibration}
\vspace{-0.3cm}
\end{figure}

%% file: figures/X_robustness_examples.tex
\begin{figure*}[t]
\centering
\setlength{\tabcolsep}{1pt}
\renewcommand{\arraystretch}{0.9}
\resizebox{\linewidth}{!}{%
\begin{tabular}{ccccccccc}
{Masked query} & {Reference 1} & {Reference 2} & {Reference 3} &
{Reference 4} & FLUX.2 [klein] 9B & Nano Banana Pro & \textbf{\modelname{}} & {Ground truth} \\
\mdseimg{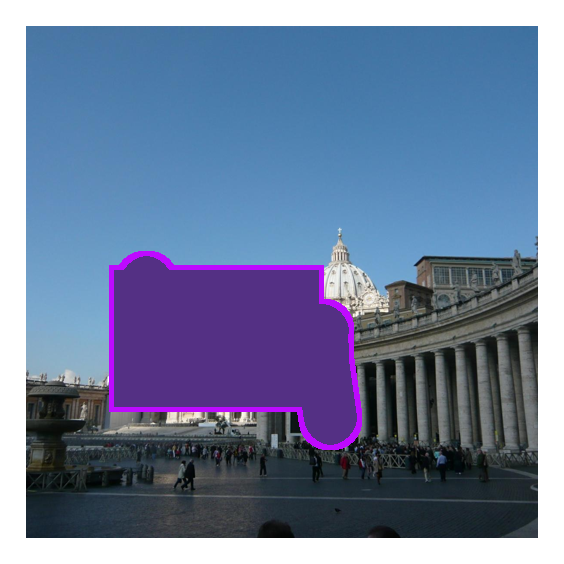}
& \mdseref{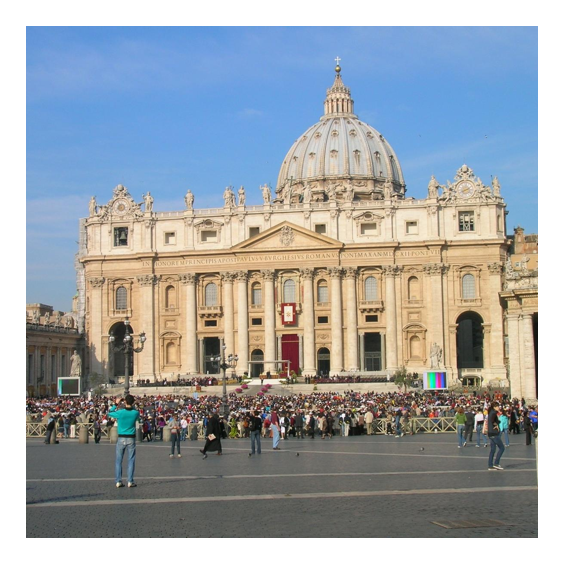}{$\Delta R=14.4^\circ$}
& \mdseref{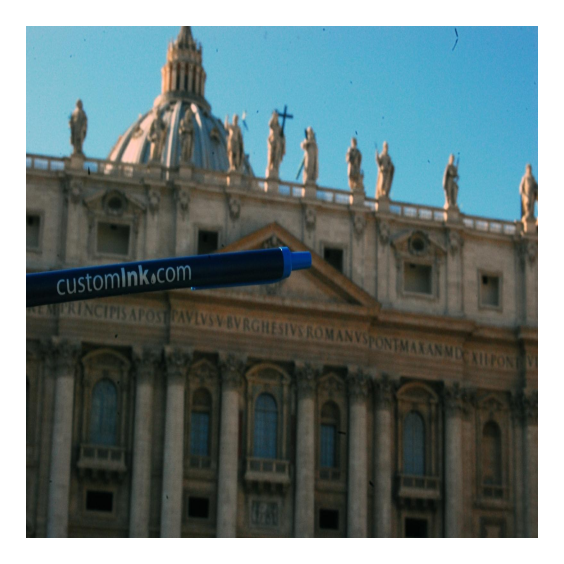}{$\Delta R=32.3^\circ$}
& \mdseref{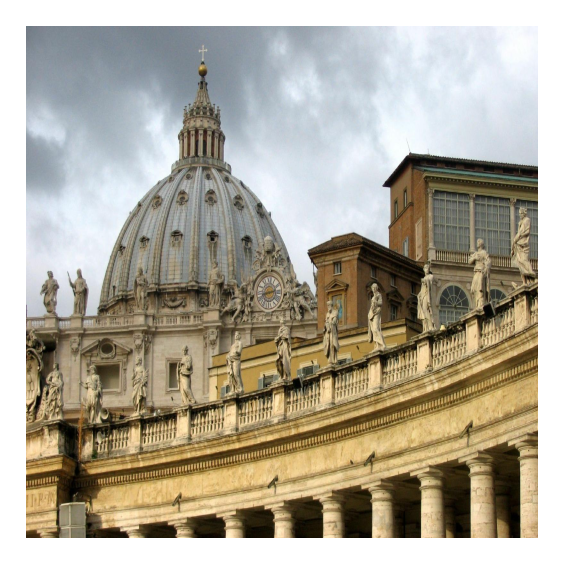}{$\Delta R=9.4^\circ$}
& \mdseref{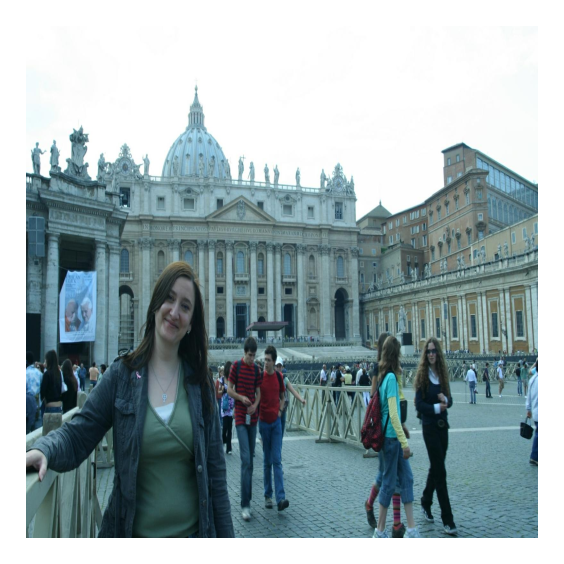}{$\Delta R=39.4^\circ$}
& \mdseout{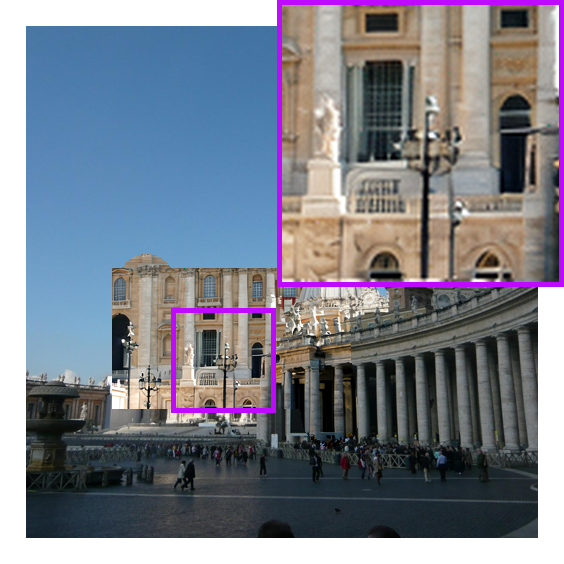}{10.80}
& \mdseout{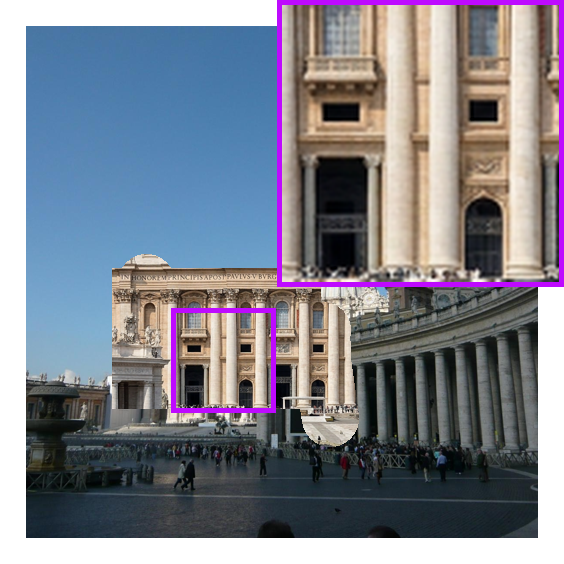}{8.81}
& \mdseout{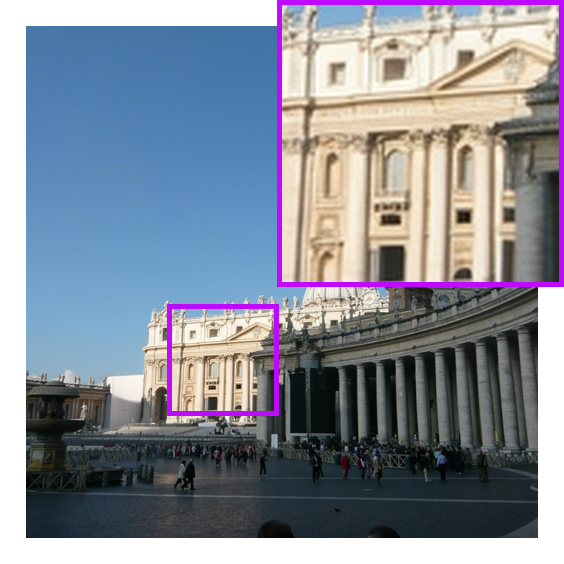}{16.42}
& \mdseimg{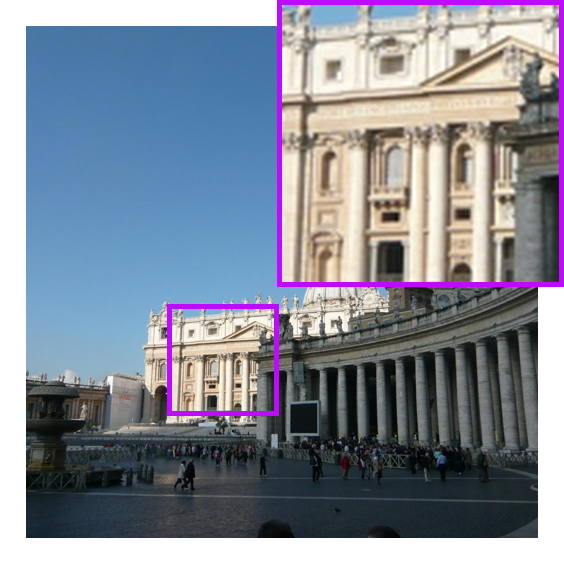} \\[2pt]
\mdseimg{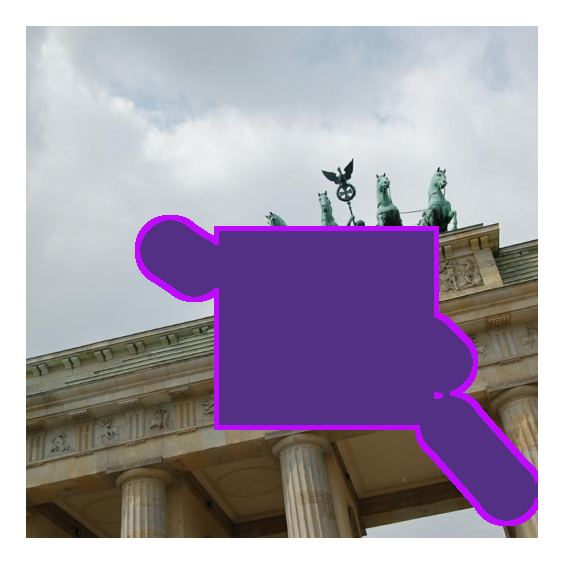}
& \mdseref{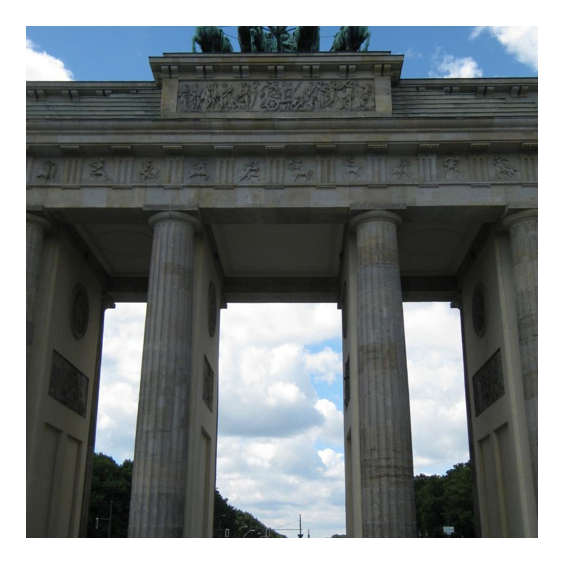}{$\Delta R=21.4^\circ$}
& \mdseref{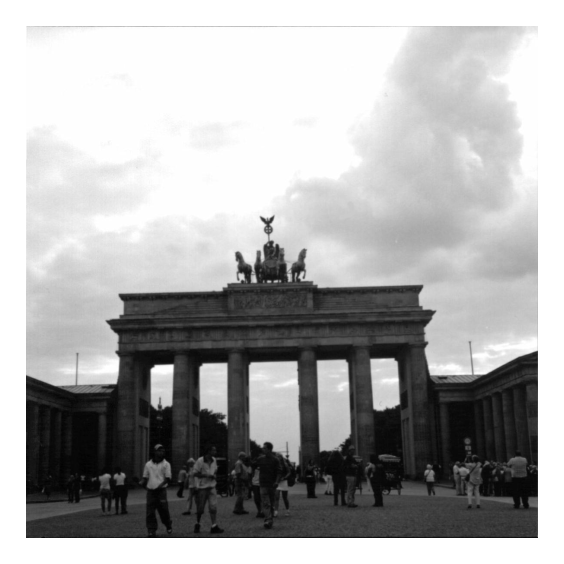}{$\Delta R=26.0^\circ$}
& \mdseref{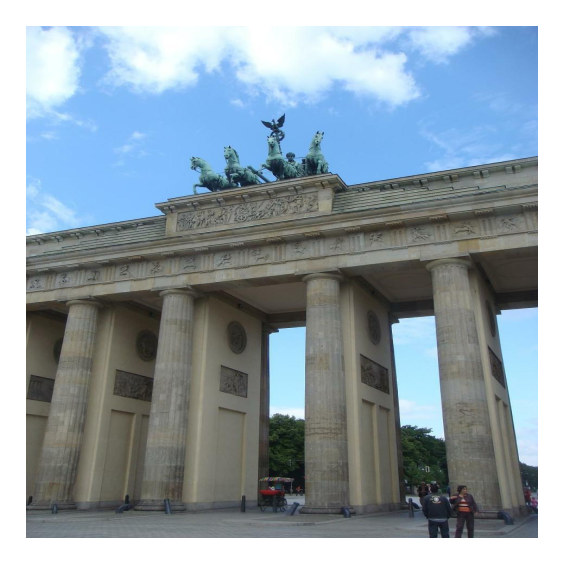}{$\Delta R=20.8^\circ$}
& \mdseref{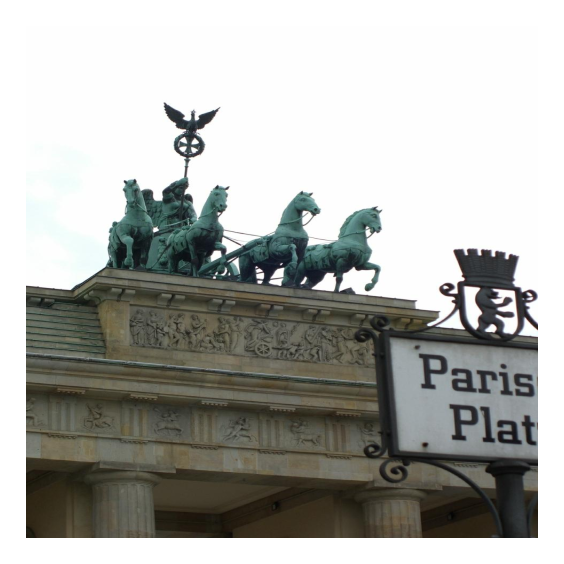}{$\Delta R=41.3^\circ$}
& \mdseout{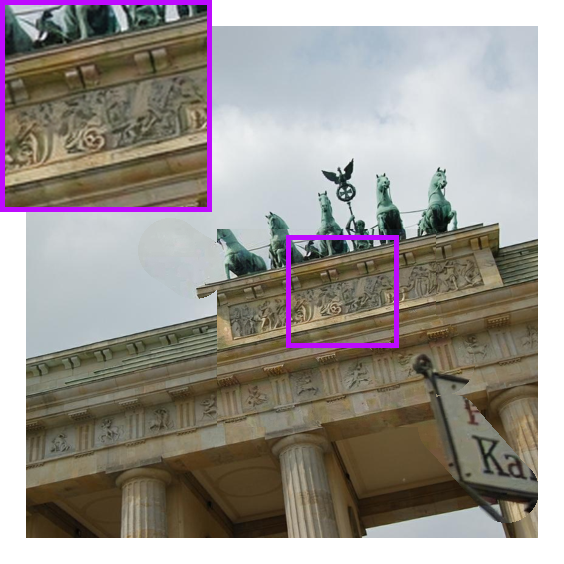}{15.05}
& \mdseout{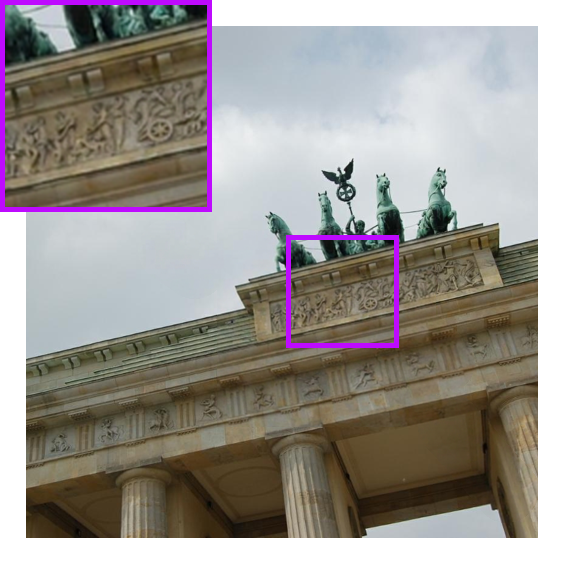}{23.64}
& \mdseout{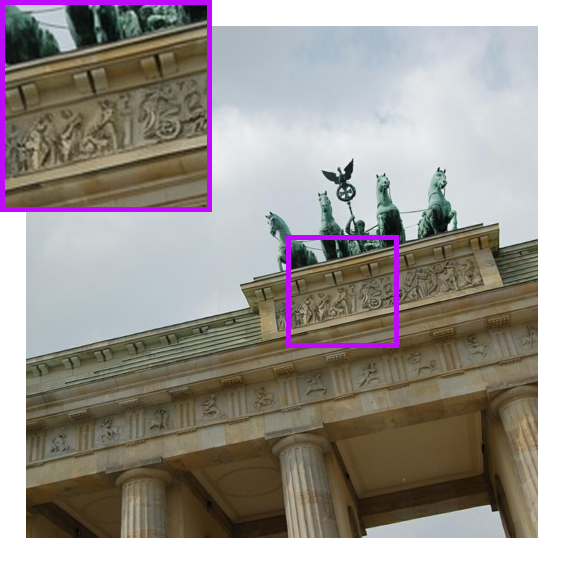}{25.39}
& \mdseimg{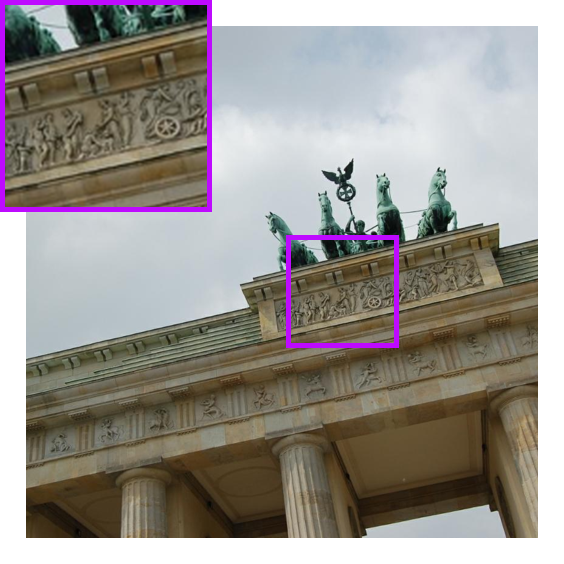} \\
\end{tabular}%
}
\vspace{-0.25cm}
\caption{\textbf{\modelname{} consistently produces strong completions under large viewpoint changes compared to strong multi-reference baselines.} The angle $\Delta R$ below each reference denotes its estimated rotation relative to the query. PSNR$_\mathrm{mask}$ is shown under corresponding model outputs.}
\label{fig:megadepth-view-separation-examples-2}
\vspace{-0.3cm}
\end{figure*}

%% file: figures/X_perturbation_examples.tex
\begin{figure*}[t]
\centering
\setlength{\tabcolsep}{1pt}\renewcommand{\arraystretch}{0.3}
\newcommand{\robexrefs}[1]{\shortstack{\includegraphics[width=0.14\linewidth]{#1}\\[-1pt]\phantom{\scriptsize PSNR$_{\mathrm{mask}}=00.00$\,dB}}}
\newcommand{\robexout}[2]{\shortstack{\includegraphics[width=0.14\linewidth]{#1}\\[-1pt]{\scriptsize PSNR$_{\mathrm{mask}}=#2$\,dB}}}
\newcommand{\robexother}[1]{\shortstack{\includegraphics[width=0.14\linewidth]{#1}\\[-1pt]\phantom{\scriptsize PSNR$_{\mathrm{mask}}=00.00$\,dB}}}
\resizebox{\linewidth}{!}{%
\begin{tabular}{ccccccccc}
{References}
& {Masked query}
& \shortstack{Q-Warp\\(clean)}
& \shortstack{Q-Warp\\(perturbed)}
& \shortstack{R-Warps\\(clean)}
& \shortstack{R-Warps\\(perturbed)}
& \shortstack{\textbf{\modelname{}}\\(clean)}
& \shortstack{\textbf{\modelname{}}\\(perturbed)}
& {Ground truth} \\[1pt]
\robexrefs{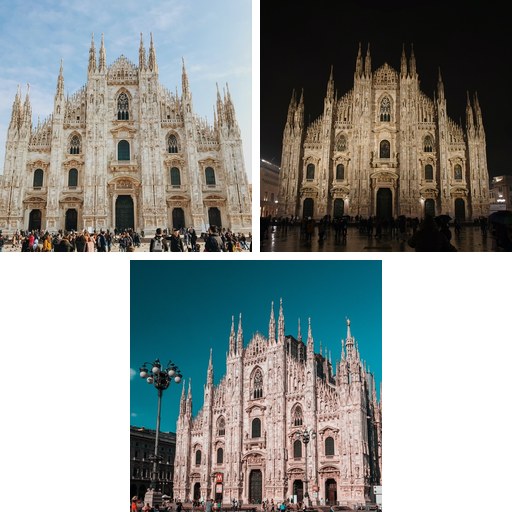}
& \robexother{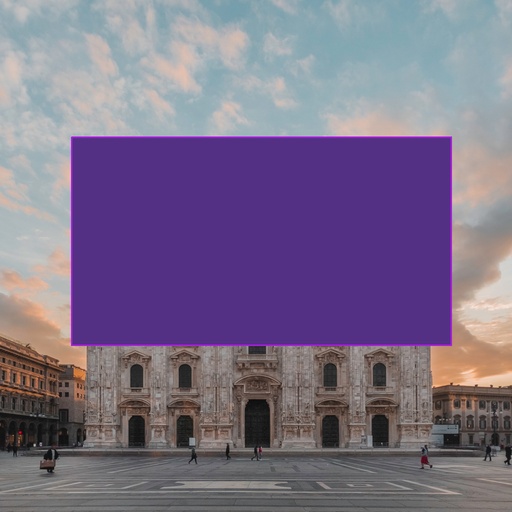}
& \robexother{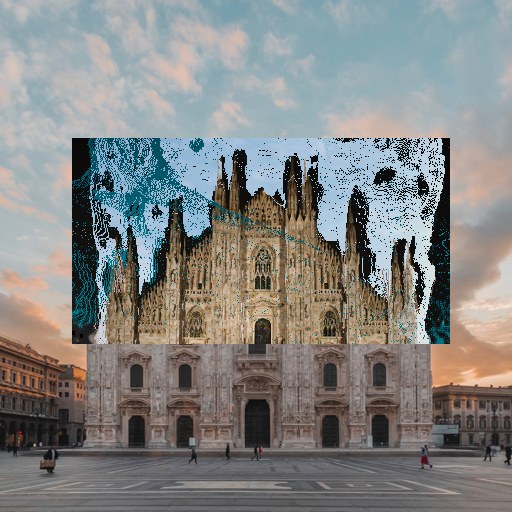}
& \robexother{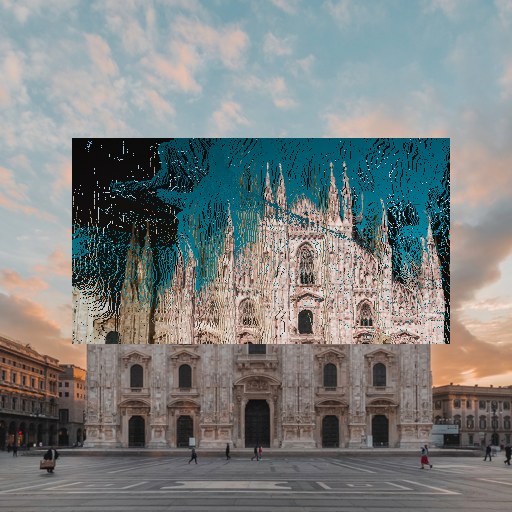}
& \robexother{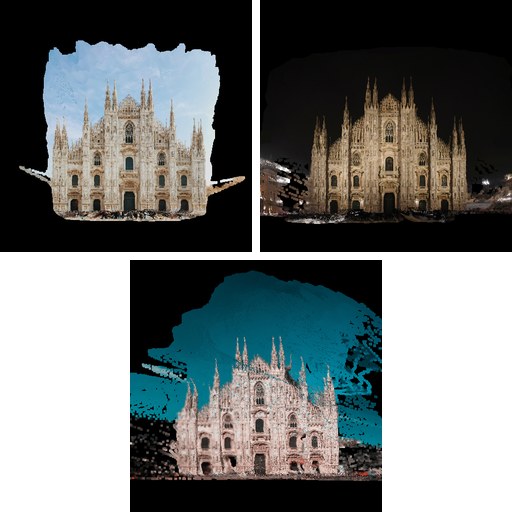}
& \robexother{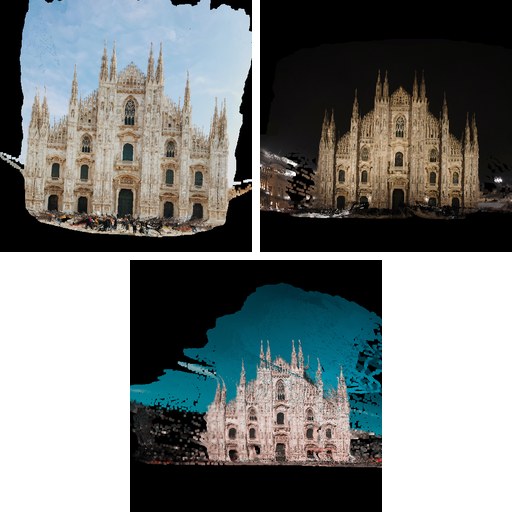}
& \robexout{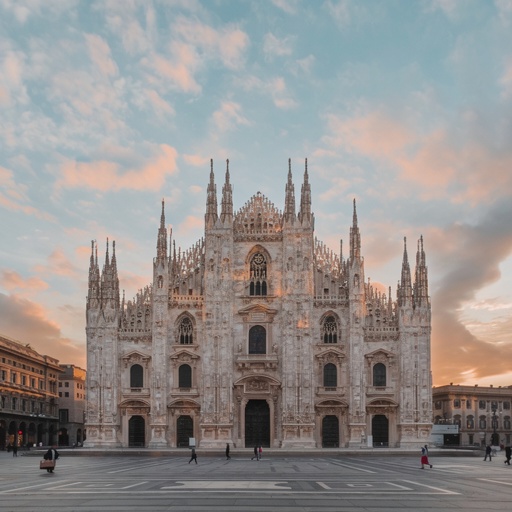}{20.15}
& \robexout{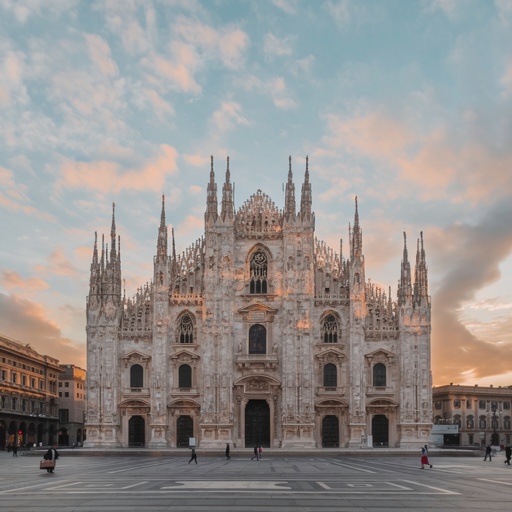}{19.53}
& \robexother{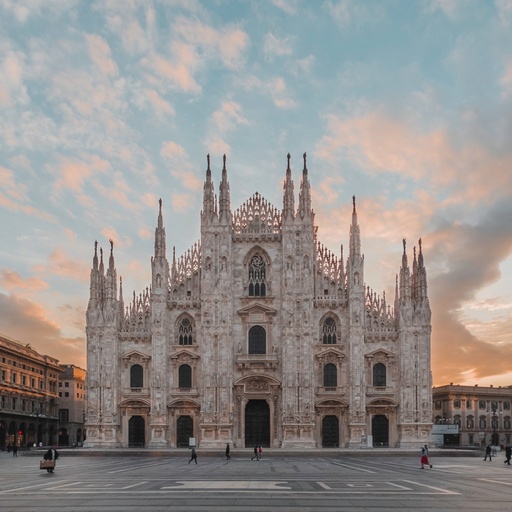} \\[0.5em]
\robexrefs{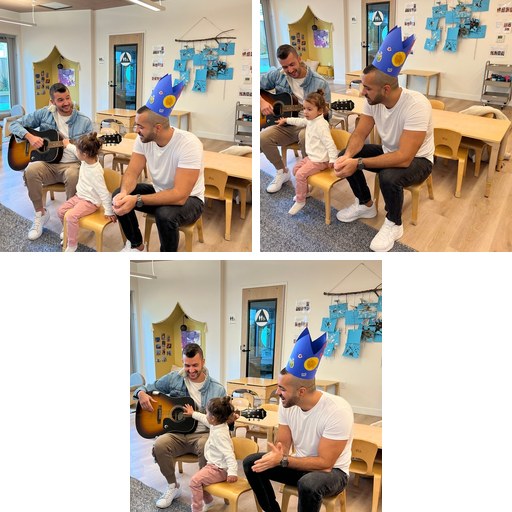}
& \robexother{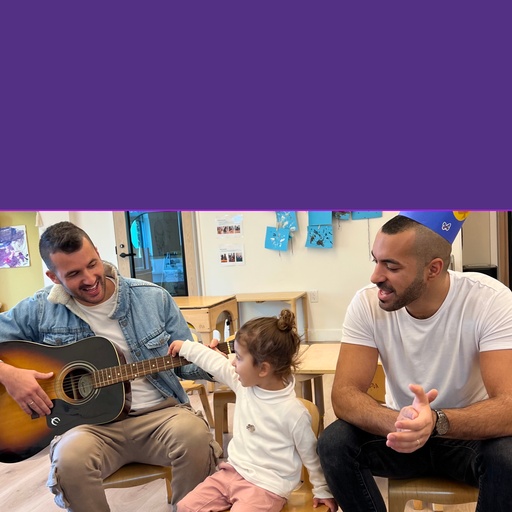}
& \robexother{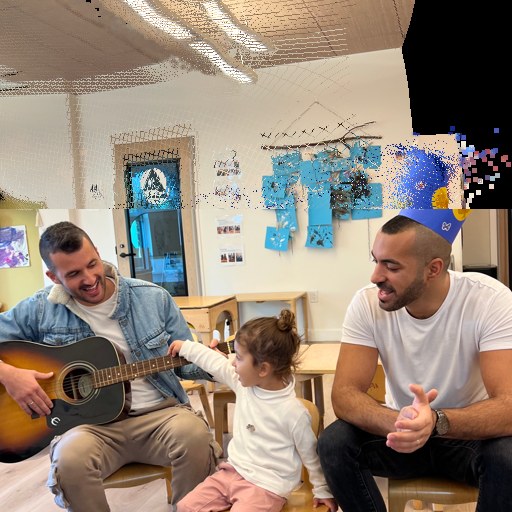}
& \robexother{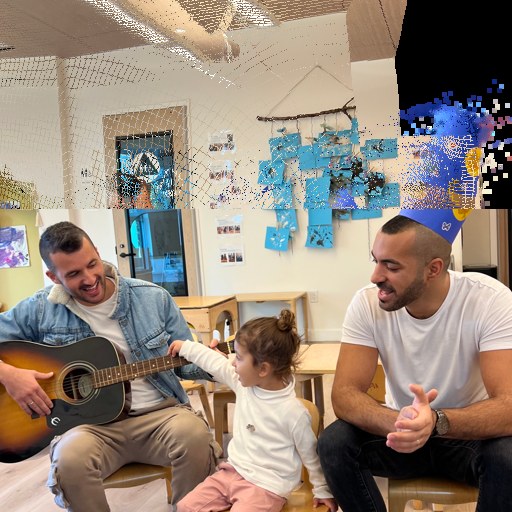}
& \robexother{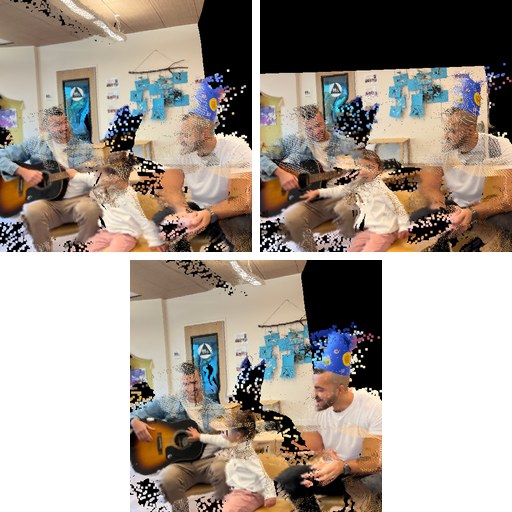}
& \robexother{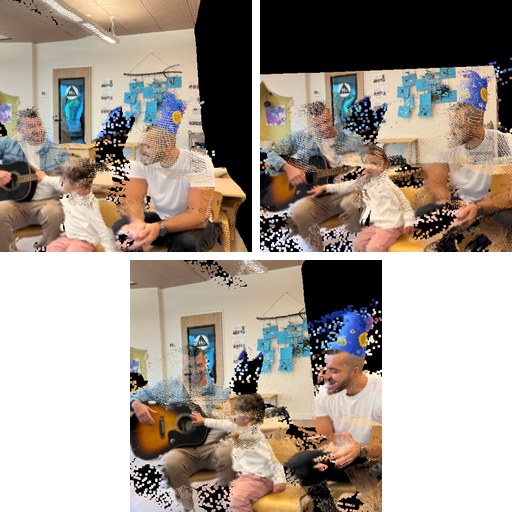}
& \robexout{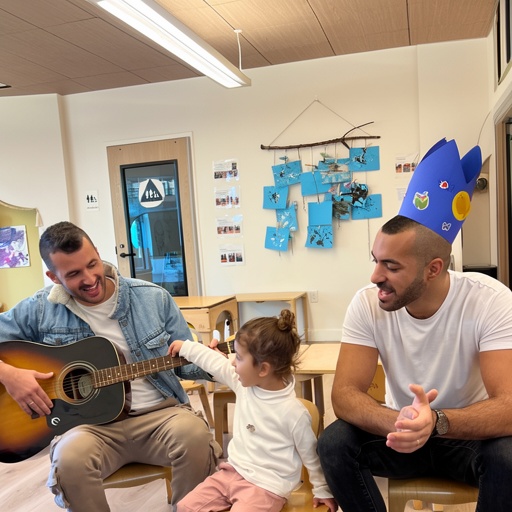}{17.33}
& \robexout{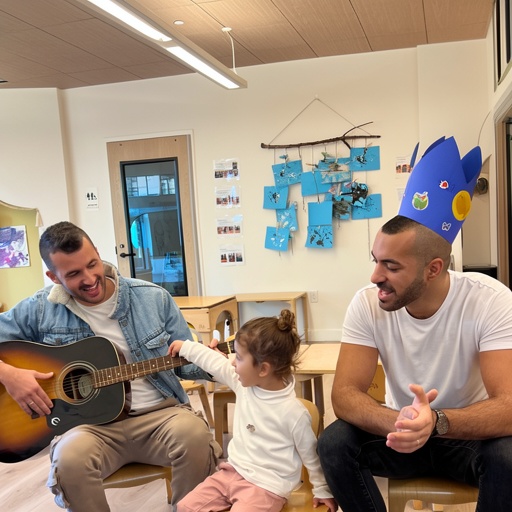}{17.17}
& \robexother{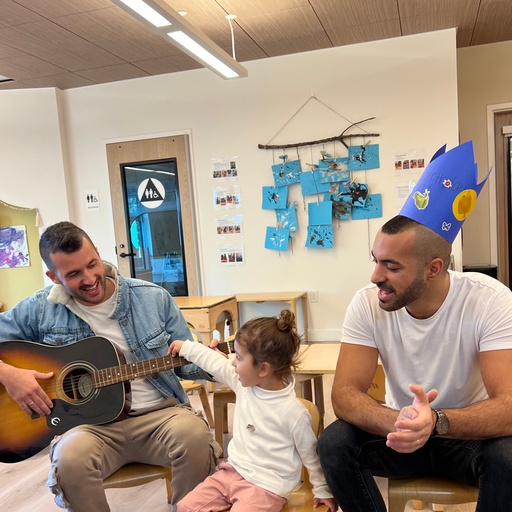} \\
\end{tabular}%
}
\vspace{-0.3cm}
\caption{\textbf{Controlled geometry error.} Even large perturbations to Q- and R-Warps pose and depth have only a modest effect on PSNR$_{\mathrm{mask}}$ and produce little visible change in the completed images.}
\label{fig:robustness-examples}
\vspace{-0.4cm}
\end{figure*}

%% file: figures/X_qwarp_corrections.tex
\begin{figure*}[t]
\centering
\setlength{\tabcolsep}{2pt}
\renewcommand{\arraystretch}{1.0}
\newcommand{\qfixcell}[1]{\parbox[c][.200\linewidth][c]{.200\linewidth}{\centering\includegraphics[width=\linewidth,height=\linewidth,keepaspectratio]{assets/qwarp_fixes/#1}}}
\newcommand{\qfixlabel}[1]{\parbox[c][.200\linewidth][c]{.02\linewidth}{\centering\rotatebox{90}{\scriptsize\shortstack{#1}}}}
\resizebox{\linewidth}{!}{%
\begin{tabular}{@{}c c c c c c c@{}}
& \scriptsize References & \scriptsize Masked query & \scriptsize Q-Warp & \scriptsize\shortstack{\textbf{\modelname{}}\\w/o R-Warps} & \scriptsize \textbf{\modelname{}} & \scriptsize Ground truth \\[2pt]
\qfixlabel{{Natural}} &
\qfixcell{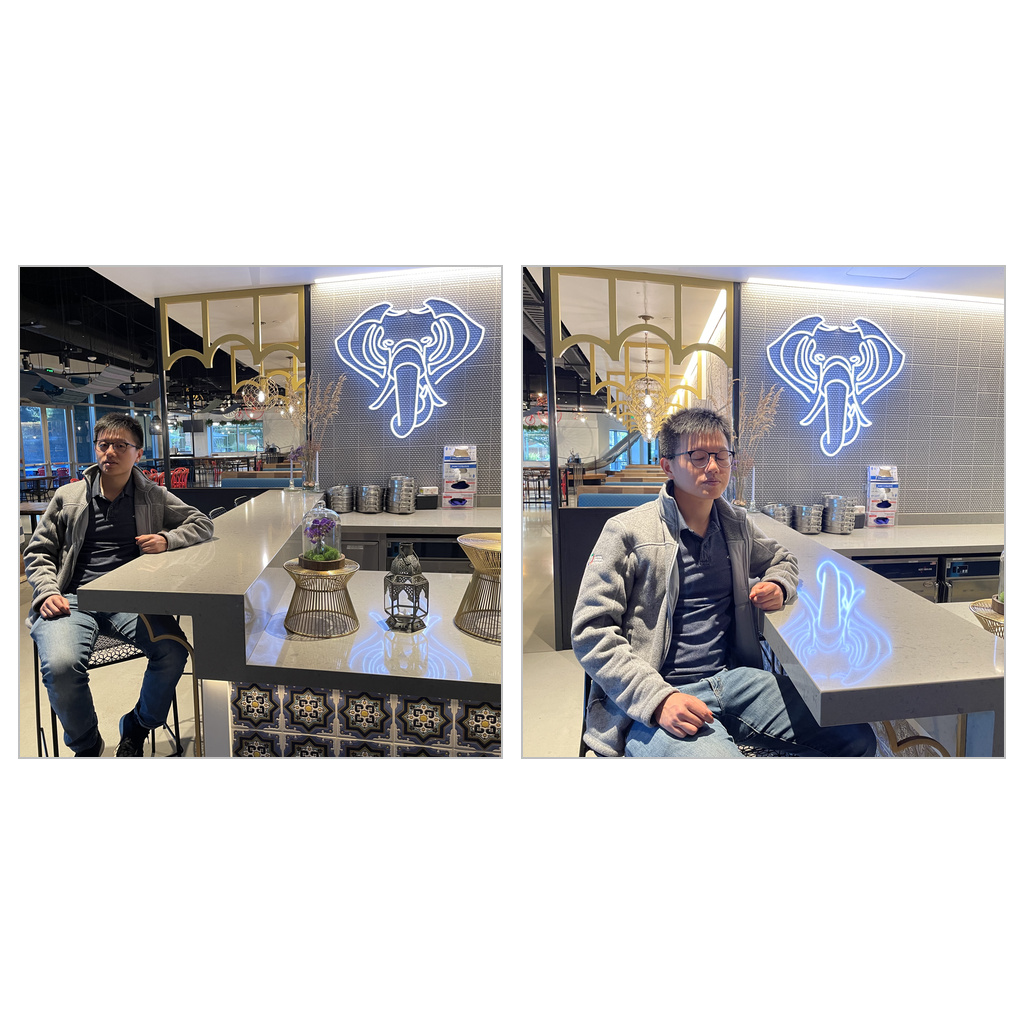} &
\qfixcell{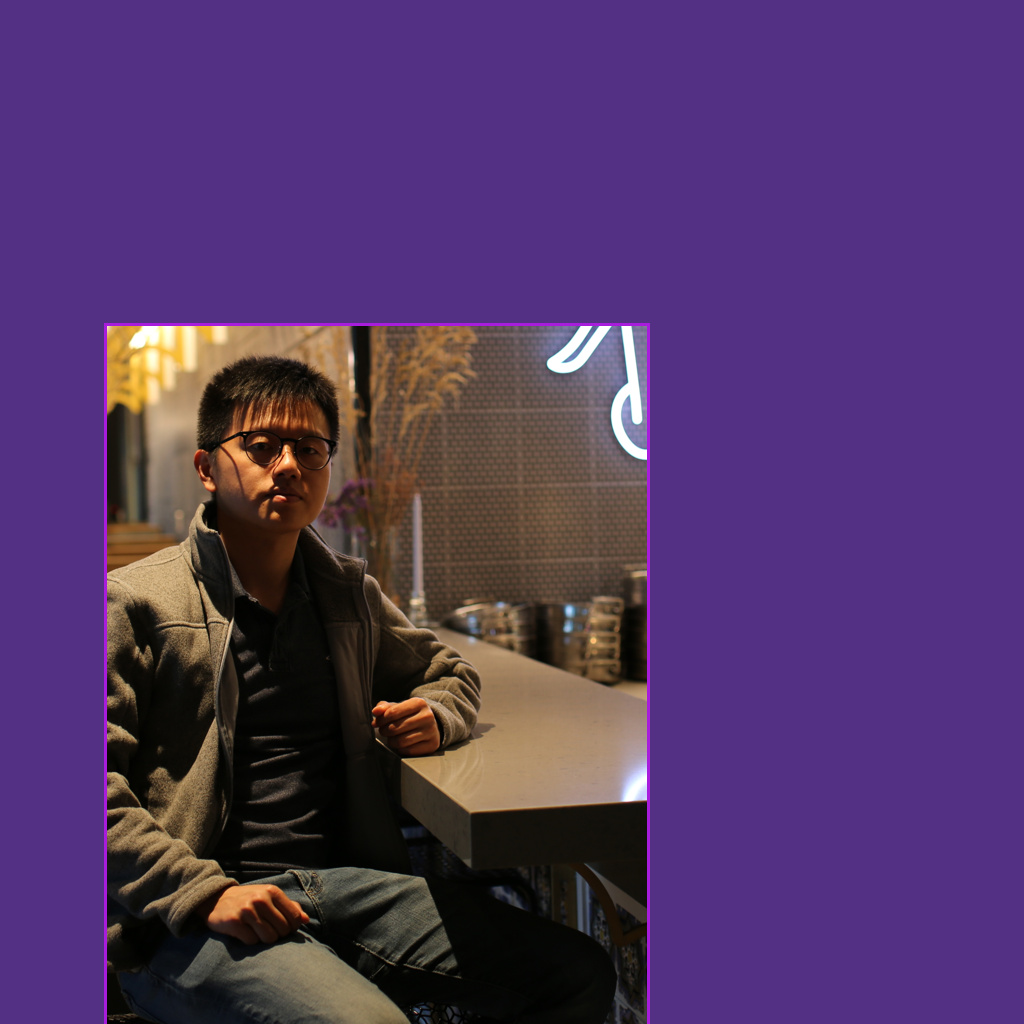} &
\qfixcell{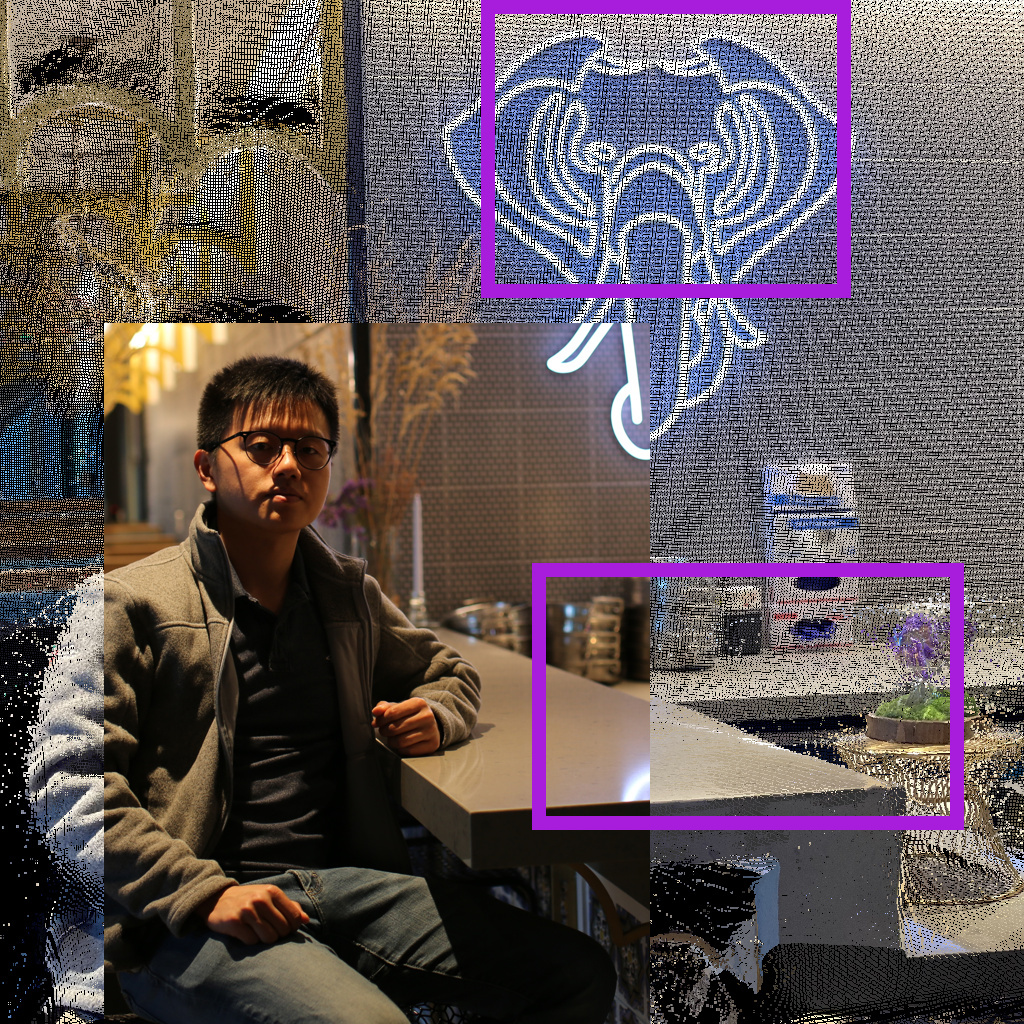} &
\qfixcell{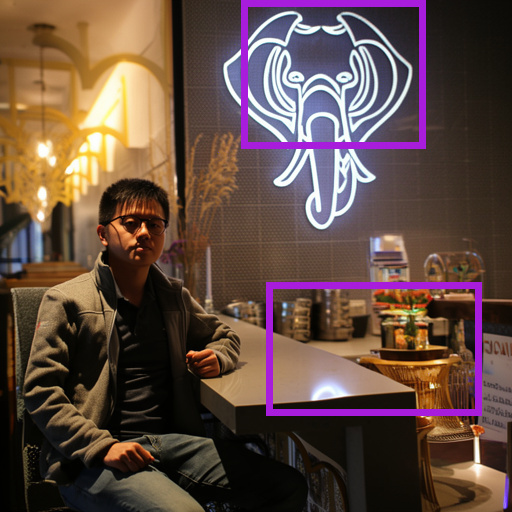} &
\qfixcell{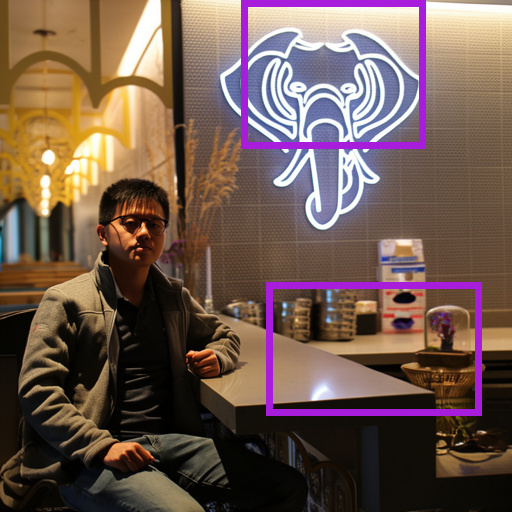} &
\qfixcell{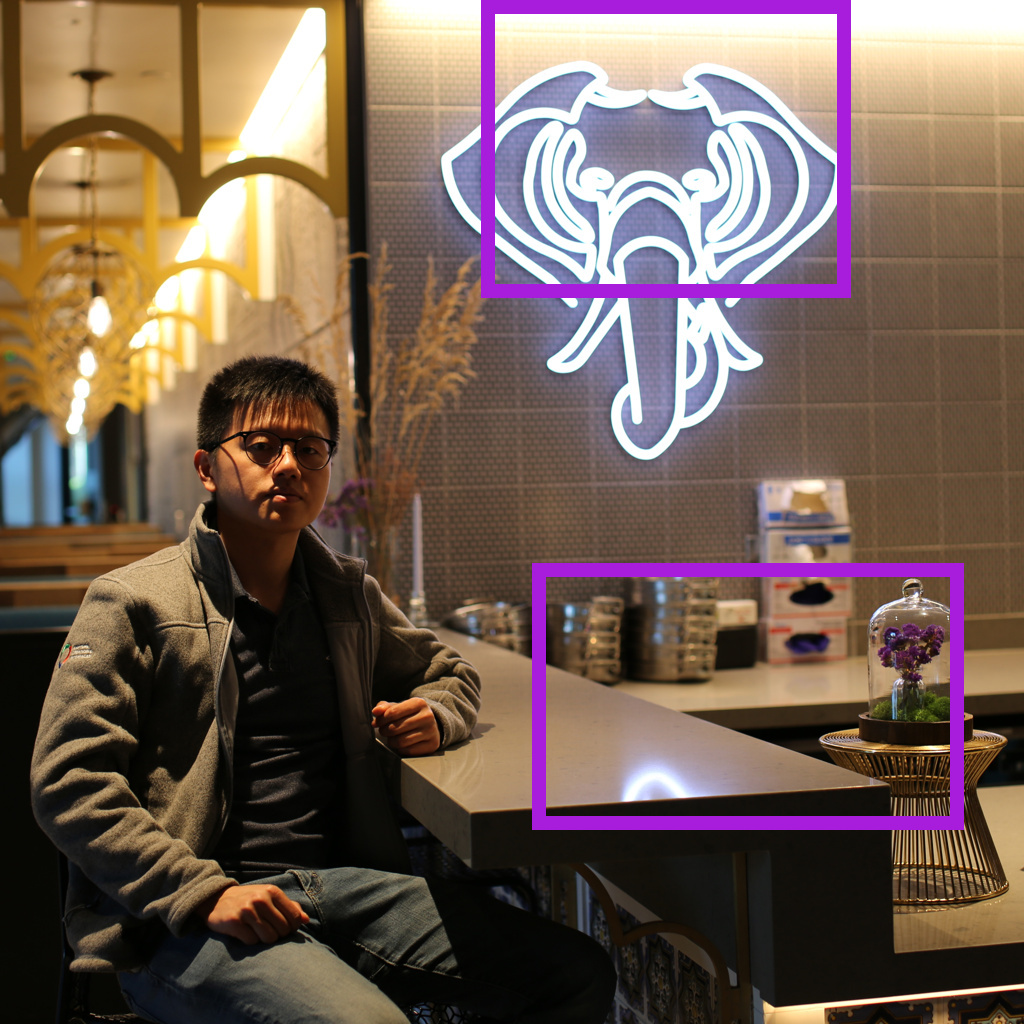} \\
\noalign{\vskip 5pt}
\qfixlabel{{Controlled}} &
\qfixcell{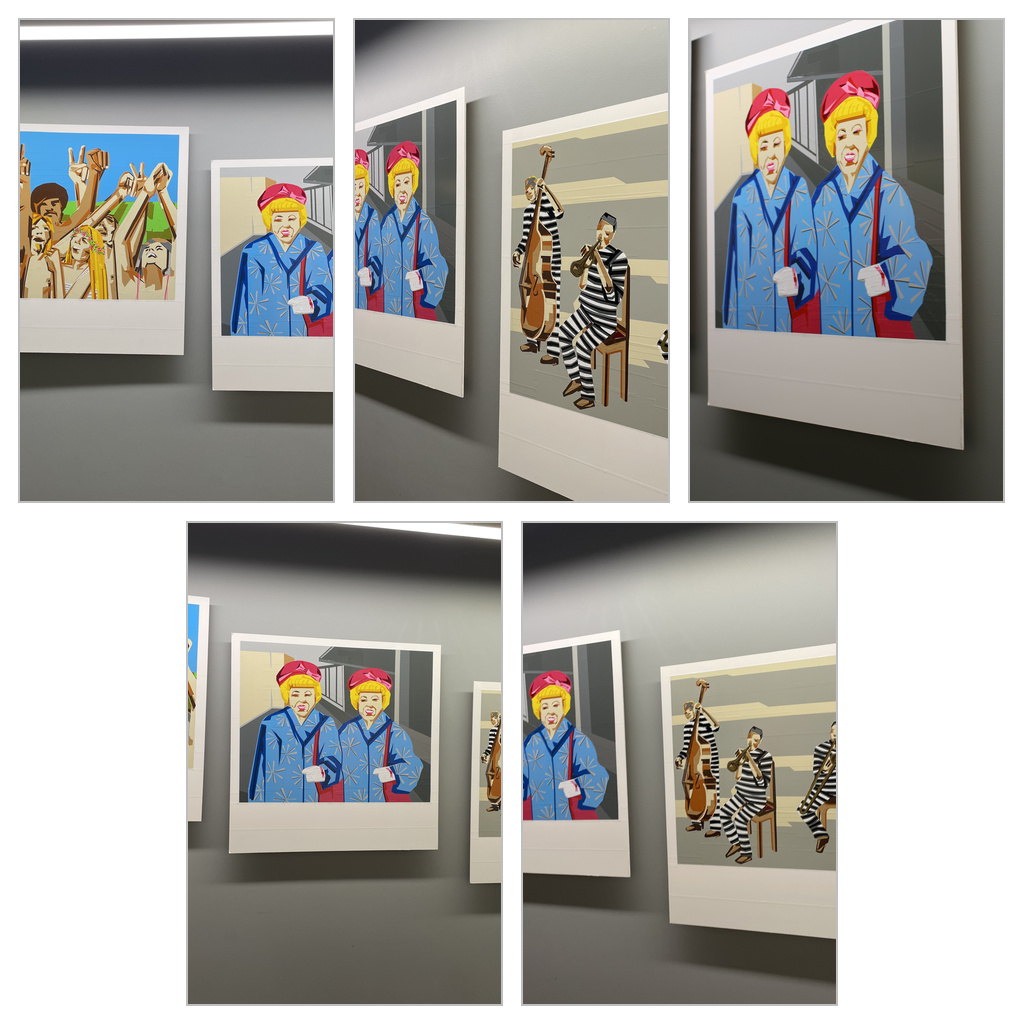} &
\qfixcell{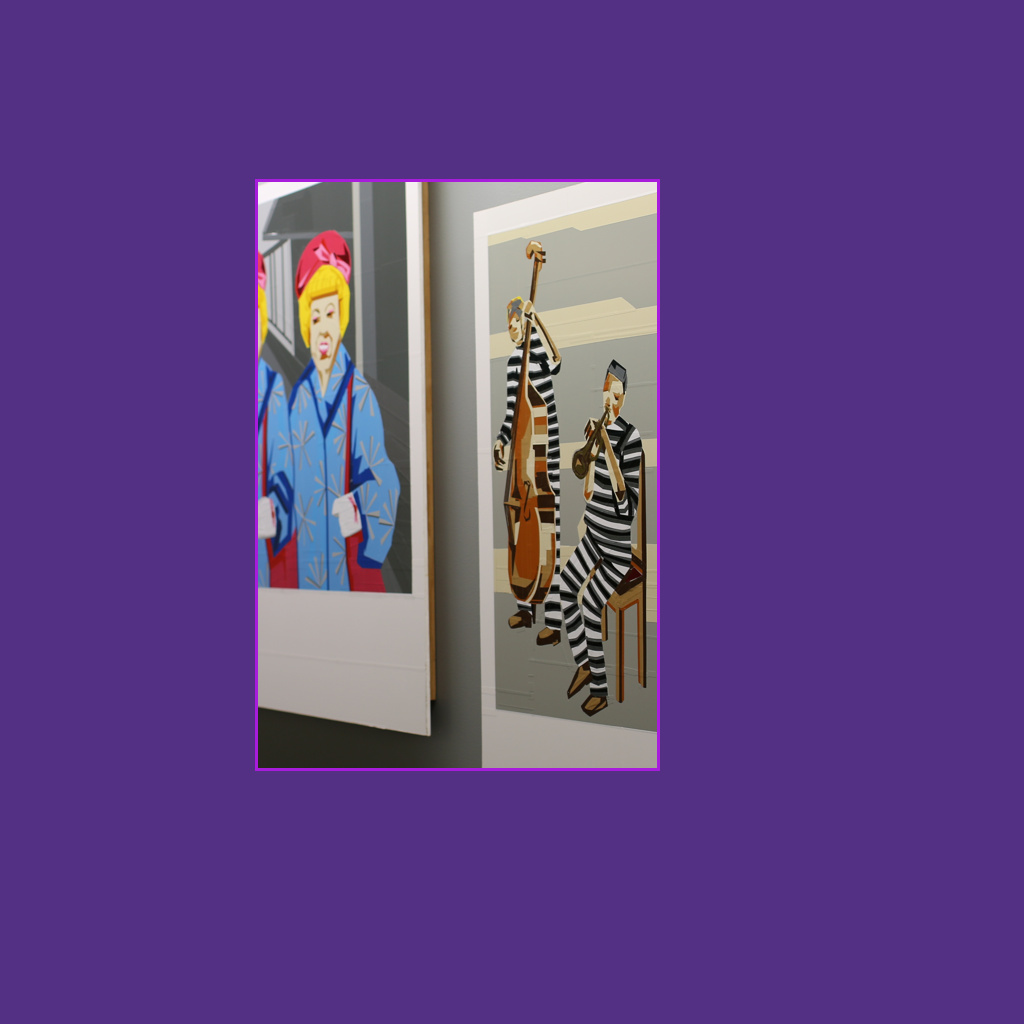} &
\qfixcell{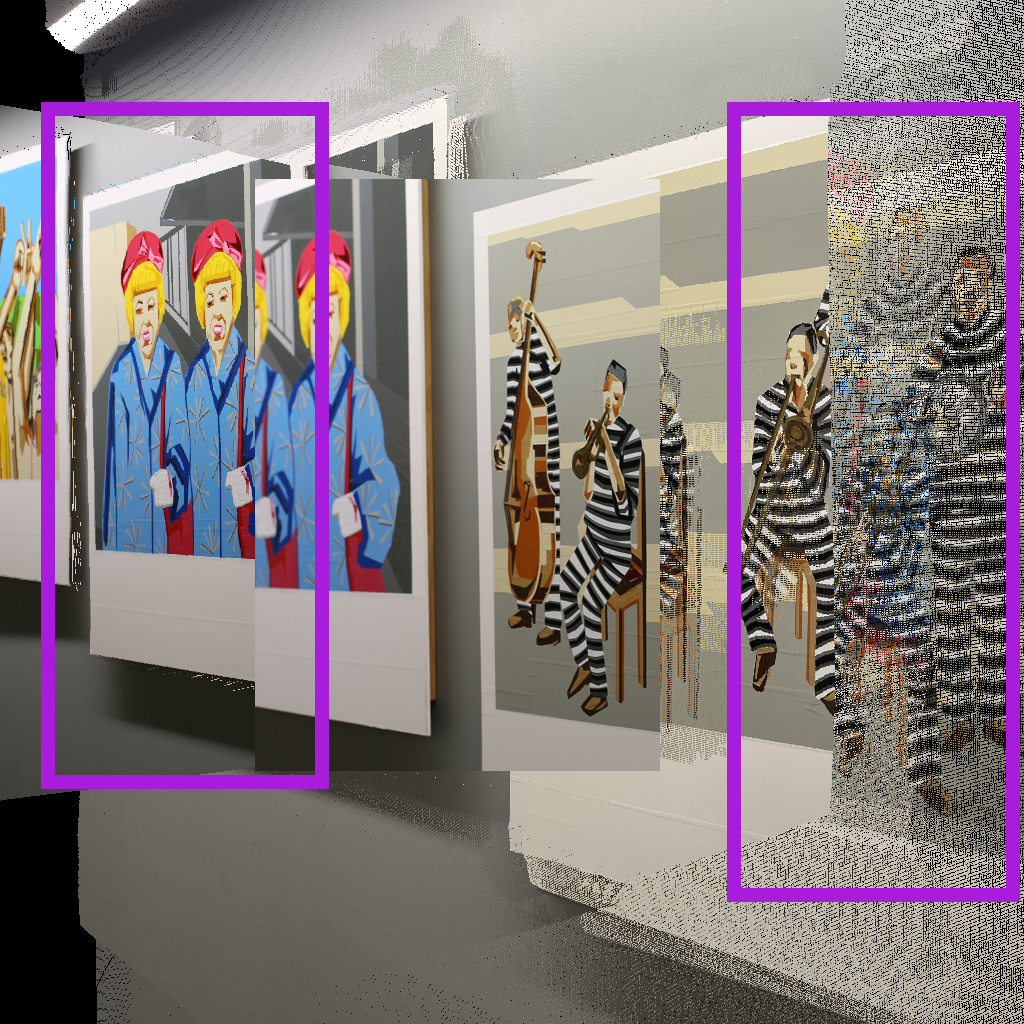} &
\qfixcell{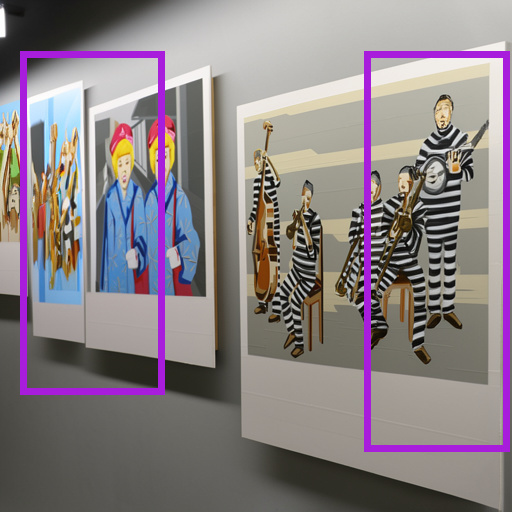} &
\qfixcell{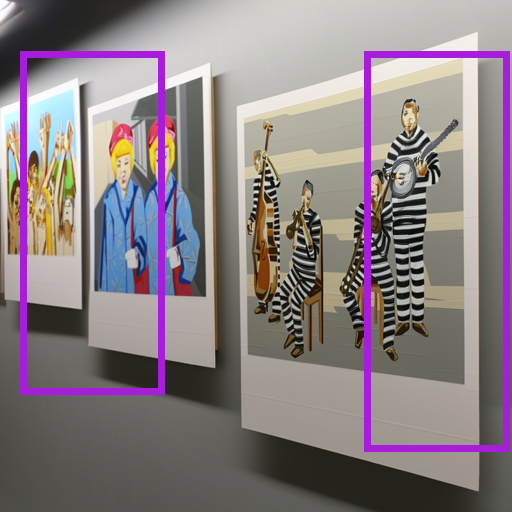} &
\qfixcell{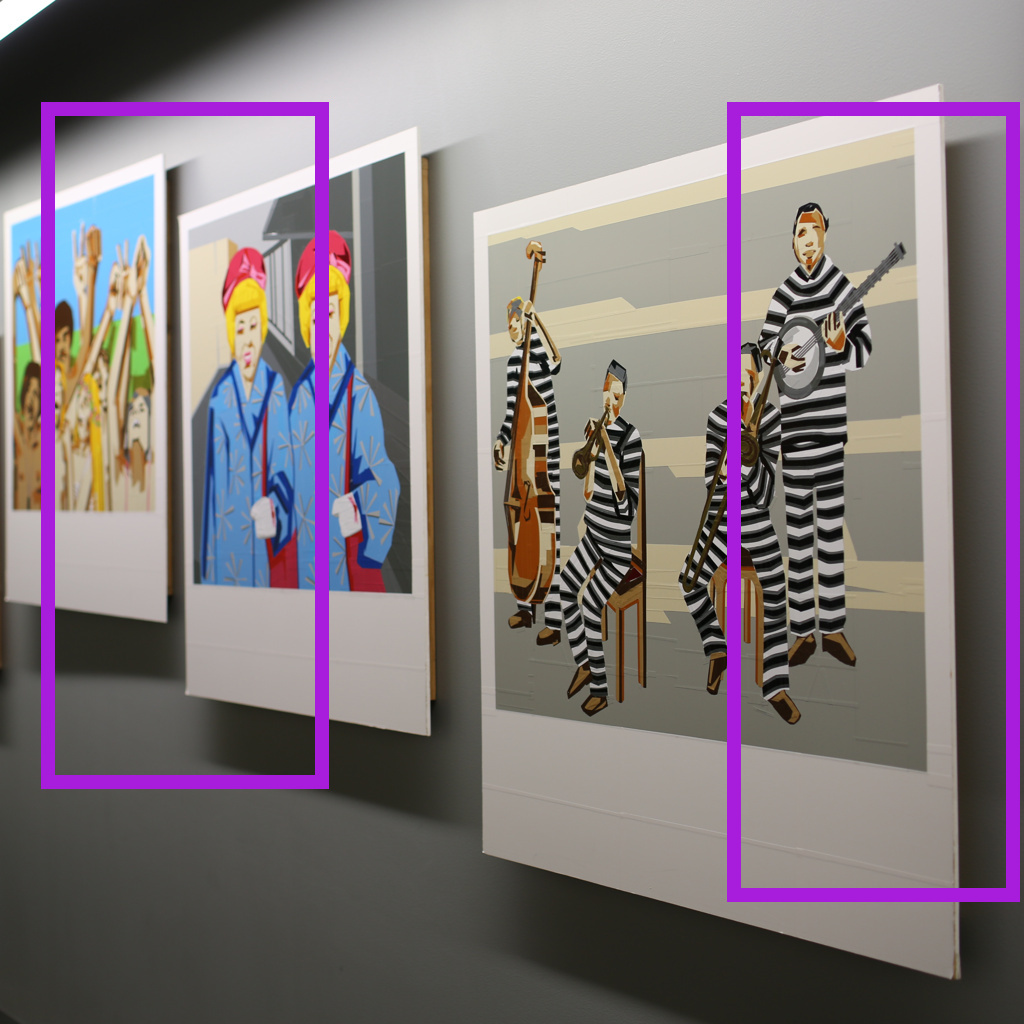} \\
\end{tabular}%
}
\vspace{-0.2cm}
\caption{\textbf{\modelname{} corrects imperfect Q-Warps.}
\textit{Top (Natural):} the clean frozen-VGGT-$\Omega$ Q-Warp misprojects the table and neon-sign region. \textit{Bottom (Controlled):} only the Q-Warp receives pose/depth jitter ($\sigma_{\rm pose}=0.020$, $\sigma_{\rm depth}=0.160$); raw references and R-Warps are intact. The ``w/o R-Warps'' column removes all R-Warps while retaining the same Q-Warp and raw references.}
\label{fig:qwarp-corrections}
\vspace{-0.3cm}
\end{figure*}

%% file: sections/X_attention.tex
\subsection{Attention Analysis}
\label{sec:app:attention}

We examine how \modelname{} attends to reference content and whether the spatial distribution
of this attention affects completion quality.

\paragraph{Attention as co-located lookup.}
To examine where the model reads within R-Warps, we capture all 25 MM-DiT blocks
over all 28 denoising steps on every RealBench scene. For each block, masked query
token, and R-Warp, we normalize attention over that warp's tokens, then measure its
cumulative mass inside a Euclidean-radius disk around the co-located token in the
scene's native $H_{\mathrm{tok}}\times W_{\mathrm{tok}}$ MM-DiT token grid. We
compute locality directly on this grid, without resampling attention maps. For RealBench, all scenes yield $32\times32$ token grids under the
standard preprocessing, corresponding to approximately $16\times16$ image pixels
per token. We average the resulting CDFs across blocks and scenes.\looseness-1

More precisely, for a given scene, block, and denoising step, let
$a_{ijk}$ denote attention from masked query token $i$ to token $k$
in R-Warp $\mathbf W_j$, whose token-index set is
$\mathcal T_j^{\mathrm{warp}}$. We suppress scene, block, and timestep
indices for clarity. We normalize attention within each R-Warp:
\[
p_{ijk}
=
\frac{a_{ijk}}
{\sum_{k'\in\mathcal T_j^{\mathrm{warp}}}a_{ijk'}},
\qquad
k\in\mathcal T_j^{\mathrm{warp}}.
\]
Let $g(\cdot)$ map query and R-Warp token indices to their
two-dimensional spatial coordinates on the scene's native
$H_{\mathrm{tok}}\times W_{\mathrm{tok}}$ target-view grid.
We compute the locality CDF:
\[
L(\rho)
=
\mathbb E_{i,j}\!\left[
\sum_{k\in\mathcal T_j^{\mathrm{warp}}}
p_{ijk}\,
\mathbbm{1}\!\left\{
\lVert g(k)-g(i)\rVert_2\leq\rho
\right\}
\right],
\]
where the expectation averages uniformly over masked query tokens
and reference views. We average these CDFs over denoising steps,
blocks, and scenes.
For comparison, the uniform baseline uses the same grids and
query-token sets, replacing $p_{ijk}$ with
$1/|\mathcal T_j^{\mathrm{warp}}|$.

\input{figures/X_attention_locality}

As shown in Fig.~\ref{fig:attn-locality}, hole queries place $19.5\%$ of their within-R-Warp attention on the exact co-located token,
$38.8\%$ within one token, and $49.9\%$ within two. This is not explained by the larger
neighborhood: uniform attention would place only $1.2\%$ of its mass within radius two. The
same pattern holds over all target queries ($41.6\%$ within two), but is stronger in the
masked region.
Thus, when synthesizing missing content, the model uses each R-Warp as a spatially grounded lookup table, concentrating its reference reads near the geometrically corresponding location rather than searching diffusely across the view.

\paragraph{Concentrated reference attention supports completion.}
We also test whether completion depends on where the model reads within its
reference inputs, rather than simply on how much attention those inputs receive.
For each hole token at inference, we apply a temperature transform to attention
over the combined reference-token set $\mathcal{R}$ (raw references and R-Warps), while
preserving the total attention mass assigned to that set. Let $a_{ij}$ denote the original attention weight from hole-query token $i$
to reference token $j\in\mathcal{R}$, and let
$m_i=\sum_{j\in\mathcal{R}} a_{ij}$ be the query's total reference-attention
mass. We replace only the within-reference distribution by
\[
\tilde a_{ij}^{(T)}
=
m_i\,
\frac{a_{ij}^{1/T}}
{\sum_{k\in\mathcal{R}} a_{ik}^{1/T}},
\qquad j\in\mathcal{R},
\]
leaving attention to all $j\notin\mathcal{R}$ unchanged. Thus, the
intervention changes concentration without changing how much total attention
the query assigns to references.
$T=1$ leaves the
learned distribution unchanged; $T<1$ sharpens it and $T>1$ diffuses it.

\input{figures/X_attention_reshaping}

As shown in Fig.~\ref{fig:attn-quant}, on all RealBench scenes, diffusing
reference attention with $T=2$ reduces hole PSNR by $4.94$\,dB relative to
the learned distribution. Applying the same $T=2$ transform to text tokens
costs only $0.26$\,dB. Thus, completion quality depends strongly on the learned concentration of
attention over reference tokens, rather than reflecting a generic sensitivity
to attention perturbation.

Together, these results support \modelname{}'s use of R-Warps: they place reference content in target coordinates, and the generator uses spatially concentrated attention to access this aligned evidence.

%% file: figures/X_attention_locality.tex
\begin{wrapfigure}{r}{0.45\textwidth}
  \centering
  \vspace{-5mm}
  \includegraphics[width=0.9\linewidth]{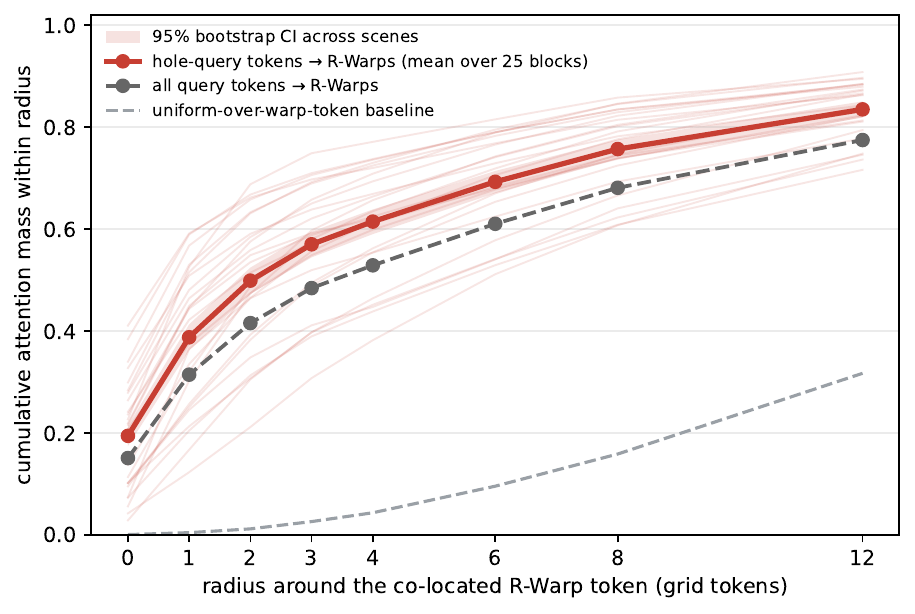}
  \vspace{-0.3cm}
  \caption{\textbf{R-Warp attention is spatially concentrated around the aligned token.}}
  \label{fig:attn-locality}
  \vspace{-0.5cm}
\end{wrapfigure}

%% file: figures/X_attention_reshaping.tex
\begin{figure}[t]
  \centering
  \includegraphics[width=0.7\linewidth]{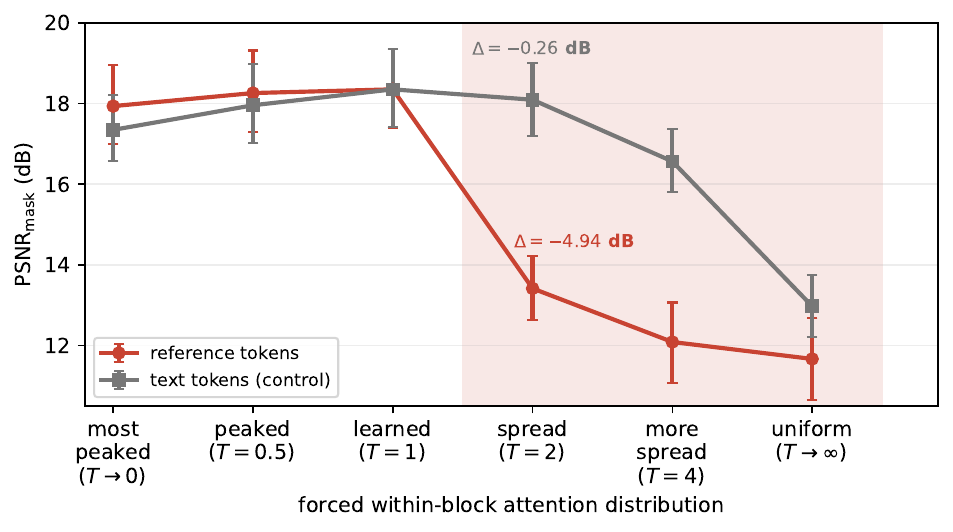}
  \vspace{-0.3cm}
  \caption{\textbf{Effect of reshaping within-block attention.}
  Relative to learned attention, $T=2$ softening reduces hole PSNR by $4.94$\,dB for
  reference tokens vs. $0.26$\,dB for the matched text-token control. Error bars are
  95\% paired bootstrap CIs over RealBench scenes.}
  \label{fig:attn-quant}
  \vspace{-0.3cm}
\end{figure}

%% file: sections/X_backbone_scaling.tex
\subsection{Backbone Scaling}
\label{sec:app:scale}

\input{tables/X_backbone_scaling}

We examine whether increasing generator capacity improves \modelname{}
by adapting it to the 9B FLUX.2 [klein] backbone, which has $2.25\times$
as many parameters as the primary 4B model. Both variants use the same
Q-Warp and R-Warps, MegaDepth training data, 24{,}000 training steps,
cosine schedule, effective batch size of 8, DeepSpeed ZeRO-2,
and training seed. For the 9B model, we reduce the learning rate from
$3\times10^{-5}$ to $2\times10^{-5}$ for training stability.
As shown in Table~\ref{tab:scale}, scaling to 9B improves MegaDepth PSNR
from $27.49$ to $27.94$\,dB, a paired gain of $0.45$\,dB
(95\% CI: $[+0.39,+0.51]$). On RealBench, however, the improvement is
only $0.18$\,dB, from $18.35$ to $18.53$\,dB, with a 95\% confidence
interval of $[-0.21,+0.52]$ that overlaps zero. Thus, increasing backbone
capacity yields a consistent in-domain gain but no clear improvement in
out-of-distribution RealBench performance. We therefore use the 4B backbone
as our primary model, as it achieves comparable RealBench reconstruction
quality with less than half the generator parameters.

%% file: tables/X_backbone_scaling.tex
\begin{table}[t]
\centering
\small
\caption{\textbf{Backbone scaling from 4B to 9B.} The
$\Delta$ row reports the paired 9B$-$4B difference. Green indicates an
interval excluding zero and red indicates an interval overlapping zero.}
\label{tab:scale}
\vspace{-0.2cm}
\begin{tabular}{@{}lc cc@{}}
\toprule
Model & Parameters &
MegaDepth PSNR$\uparrow$ &
RealBench PSNR$_{\mathrm{mask}}\uparrow$ \\
\midrule
\multirow{2}{*}{\modelname{}} & 4B &
27.49 \([27.18,\,27.80]\) &
18.35 \([17.42,\,19.37]\) \\
 & 9B &
\textbf{27.94} \([27.63,\,28.25]\) &
\textbf{18.53} \([17.51,\,19.61]\) \\
\midrule
\multicolumn{2}{l}{\(\Delta\) (9B--4B; 95\% CI)} &
\cellcolor{green!15}\(+0.45\,[+0.39,\,+0.51]\) &
\cellcolor{red!15}\(+0.18\,[-0.21,\,+0.52]\) \\
\bottomrule
\end{tabular}%
\vspace{-0.2cm}
\end{table}

%% file: sections/X_injection.tex
\section{Alternative Geometry Conditioning}
\label{app:injection}

We compare several ways of incorporating VGGT-$\Omega$ geometry into the
FLUX.2 [klein] backbone. All configurations follow the same training
protocol as \modelname{}: fine-tuning for 24{,}000 steps at a learning
rate of $3\times10^{-5}$, with identical evaluation settings. These
experiments examine whether geometry features or attention constraints
can provide the same benefits as reference warping.\looseness-1

\paragraph{Conditioning mechanisms.}
We evaluate three alternatives to warping:
\emph{epipolar bias}, which adds a geometry-derived bias to target--reference
attention logits;
\emph{feature injection}, which projects VGGT-$\Omega$'s 2048-dimensional patch
features and adds them to the backbone's image tokens; and
\emph{cross-attention}, which introduces a dedicated block using these
features as keys and values.
The added branches use zero-initialized gates or output projections to
preserve the base model's initial predictions.
We also compare two ways of supplying warped-image latents: concatenating
them along the input channels, using either a pointwise projection or a
$7\times7$ depthwise-separable convolution, and retaining them as separate
token blocks as in \modelname{}.

\input{tables/X_conditioning}

Algorithm~\ref{alg:injection-implementations} elucidates these mechanisms. Let
$\mathbf{H}_{\rm img}=\left[
\operatorname{Tok}(\mathbf{z}_\tau)
\;\middle|\;
\mathbf{s}^{\mathrm{m}}
\;\middle|\;
\mathbf{s}^{\mathrm{ref}}_1,\ldots,\mathbf{s}^{\mathrm{ref}}_N
\right]$
denote the MM-DiT's image-token rows (noisy target,
blacked target, and raw references) where we assign $\mathbf{s}^m=\operatorname{Tok}\left(\mathcal{E}(\mathbf{I}^m_0)\right)$, and let $\mathbf{F}$ be VGGT-$\Omega$'s frozen 2048-D
patch features, bilinearly resampled to the MM-DiT token grids. Thus,
the variants that ingest VGGT features never receive warped pixels: they inject only $\mathbf{F}$.
Conversely, channel variants receive warped image \emph{latents}, but collapse
the references into a fixed channel stack before the MM-DiT. Our implementation
keeps each warped reference as its own sequence block, which permits subsequent joint
attention to choose content from a local neighborhood when the warp is imperfect.

\input{algorithms/X_conditioning}

\paragraph{Comparison.}
Table~\ref{tab:app-injection} shows that direct VGGT feature conditioning
changes RealBench PSNR$_\mathrm{mask}$ by $<0.1$\,dB relative to the raw-reference
base, while epipolar bias improves it by $0.81$\,dB.
Warped-image tokens (\modelname{}) provide the largest gains of $2.36$\,dB on RealBench
and $0.75$\,dB on MegaDepth.
For settings that ingest warps, channel concatenation
improves RealBench PSNR$_\mathrm{mask}$ by $1.05$\,dB vs. $2.36$\,dB for \modelname{}; adding a convolution does not close this gap.

\paragraph{Inference-time component diagnostics.}
To test whether the trained models use the auxiliary conditioning components at
inference, we ablate each component while holding all learned backbone weights
fixed. For additive components, we additionally measure the relative residual
magnitude
$\rho=\|\Delta h\|_2/\|h\|_2$, where $\Delta h$ is the component output added
to hidden state $h$. We average this quantity over the 33 RealBench scenes and
28 denoising steps.

\input{tables/X_conditioning_diagnostics}

As shown in Table~\ref{tab:app-knockout}, disabling either VGGT feature
injection or VGGT cross-attention at inference changes RealBench
PSNR$_\mathrm{mask}$ by at most $0.006$\,dB, indicating limited reliance
on these components under this training setup. Their mean relative residual magnitudes
are likewise small: $2.0\%$ and $0.2\%$, respectively. Although training with
epipolar bias improves PSNR by $0.81$\,dB relative to the base model, disabling
that bias at inference decreases PSNR by only $0.037$\,dB. Coupled with the fact that this setting underperforms warped tokens (\modelname), we omit it from the final pipeline without materially affecting
performance.\looseness-1

Together, these results motivate \modelname{}'s use of warped reference images as
separate token blocks: warping provides spatial guidance through the
generator's native image representation, while attention combines evidence
across views. Under the same training protocol, our design outperforms
the tested feature-injection, attention-bias, and channel-concatenation
alternatives.

%% file: tables/X_conditioning.tex
\begin{wraptable}{r}{0.53\textwidth}
\centering
\small
\setlength{\tabcolsep}{4pt}
\vspace{-4mm}
\caption{\textbf{Alternative geometry conditioning.}}
\label{tab:app-injection}
\vspace{-0.3cm}
\resizebox{\linewidth}{!}{
\begin{tabular}{lcc}
\toprule
Conditioning & MegaDepth PSNR $\uparrow$ & RealBench PSNR$_\mathrm{mask}$ $\uparrow$ \\
\midrule
Raw references only & 26.74 & 15.99 \\
VGGT feature injection & 26.77 & 16.00 \\
VGGT cross-attention & 26.75 & 16.08 \\
Epipolar attention bias & 26.89 & 16.80 \\
\midrule
Warps: channel concatenation & 26.96 & 17.04 \\
Warps: channel concatenation + conv. & 26.92 & 16.63 \\
Warps: separate tokens (\modelname{}) &
\textbf{27.49} & \textbf{18.35} \\
\bottomrule
\end{tabular}
}
\vspace{-0.3cm}
\end{wraptable}

%% file: algorithms/X_conditioning.tex
\begin{algorithm}[t]
\small
\caption{Alternative geometry-conditioning implementations. 
\\
$d_{\rm epi}$ is the
pose/intrinsics-derived distance from a target token to a reference token's epipolar
line. \\
$g_{\rm epi}$ and $g_b$ are learnable scalar gates initialized to $0$; $\operatorname{ZeroProj}$ is a zero-initialized output projection.}
\label{alg:injection-implementations}
\begin{algorithmic}[1]
\Require $\mathbf{H}_{\rm img}$, VGGT features $\mathbf{F}$, and, where applicable, warps $\{\mathbf W_j,\mathbf C_j\}_{j=1}^N$
\State \textbf{Epipolar bias}
\Statex \hspace{\algorithmicindent}For each target--reference token pair $(i,k)$, compute
$B_{ik}\gets g_{\rm epi}
\max\{-d_{\rm epi}(i,k)^2/(2\sigma^2),b_{\min}\}$.
\Statex \hspace{\algorithmicindent}Add $\mathbf{B}$ to the joint-attention logits:
$\mathbf{A}\gets\operatorname{softmax}(\mathbf{Q}\mathbf{K}^\top/\sqrt d+\mathbf{B})$.
\State \textbf{Feature injection}
\Statex \hspace{\algorithmicindent}$\mathbf{\widetilde F}\gets\operatorname{ResizeToFLUXGrids}(\mathbf{F})$;
set query-hole rows of $\mathbf{\widetilde F}$ to zero to avoid target leakage.
\Statex \hspace{\algorithmicindent}$\mathbf{H}_{\rm img}\gets \mathbf{H}_{\rm img}+\operatorname{ZeroProj}(\mathbf{\widetilde F})$.
\State \textbf{Dedicated cross-attention}
\Statex \hspace{\algorithmicindent}$\Delta\gets\operatorname{MHA}(\mathbf{W}_Q\mathbf{H}_{\rm img},
\mathbf{W}_K\mathbf{\widetilde F},\mathbf{W}_V\mathbf{\widetilde F};g_b\mathbf{B}')$, where $g_b\mathbf{B}'$ is an optional logit bias.
\Statex \hspace{\algorithmicindent}$\mathbf{H}_{\rm img}\gets \mathbf{H}_{\rm img}+\operatorname{ZeroProj}(\Delta)$.
\State \textbf{Warp channel concatenation}
\Statex \hspace{\algorithmicindent}VAE-encode every warp and concatenate channels via the VAE $\mathcal{E}$, with zero-padding for $N<5$:
\Statex \hspace{\algorithmicindent}\hspace{\algorithmicindent} $\mathbf{U}\gets[\mathcal{E}(\bar{\mathbf{W}});\mathcal{E}(\mathbf{W}_1);\ldots;\mathcal{E}(\mathbf{W}_N)]$.
\Statex \hspace{\algorithmicindent}\textit{Pointwise:}\quad
$\operatorname{Tok}(\mathbf{z}_\tau)\gets\operatorname{Tok}(\mathbf{z}_\tau)+\operatorname{ZeroProj}(\mathbf{U})$.
\Statex \hspace{\algorithmicindent}\textit{Spatial conv:}\quad
$\operatorname{Tok}(\mathbf{z}_\tau)\gets\operatorname{Tok}(\mathbf{z}_\tau)+
\operatorname{Zero}_{1\times1}(\operatorname{SiLU}(\operatorname{PW}_{1\times1}
(\operatorname{DW}_{7\times7}(\mathbf{U}))))$.
\State \textbf{Separate warp token slots (\modelname)}
\Statex \hspace{\algorithmicindent}$\mathbf{H}\gets\left[
\operatorname{Tok}(\mathbf{z}_\tau)
\;\middle|\;
\mathbf{s}^{\mathrm{q}}
\;\middle|\;
\mathbf{s}^{\mathrm{ref}}_1,\ldots,\mathbf{s}^{\mathrm{ref}}_N
\;\middle|\;
\mathbf{s}^{\mathrm{warp}}_1,\ldots,\mathbf{s}^{\mathrm{warp}}_N
\right]$;
apply MM-DiT joint attention to $\mathbf{H}$.
\end{algorithmic}
\end{algorithm}

%% file: tables/X_conditioning_diagnostics.tex
\begin{wraptable}{r}{0.55\textwidth}
\vspace{-1em}
\centering
\small
\setlength{\tabcolsep}{4pt}
\caption{\textbf{Inference-time reliance on alternative conditioning.}
RealBench PSNR$_\mathrm{mask}$ with each learned mechanism enabled or
disabled after training, together with its mean relative residual norm
$\rho$. Epipolar bias modifies attention
logits directly and therefore has no residual norm.}
\label{tab:app-knockout}
\vspace{-0.3cm}
\resizebox{\linewidth}{!}{
\begin{tabular}{lcccc}
\toprule
Mechanism & Enabled & Disabled & $\Delta \mathrm{(Disabled}-\mathrm{Enabled)}$ & Mean $\rho$ \\
\midrule
Feature injection & 15.998 & 15.995 & $-0.004$ & $2.00\%$ \\
Cross-attention   & 16.083 & 16.077 & $-0.006$ & $0.20\%$ \\
Epipolar bias     & 16.804 & 16.766 & $-0.037$ & --- \\
\bottomrule
\end{tabular}}
\vspace{-0.3cm}
\end{wraptable}

%% file: sections/X_realestate10k.tex
\subsection{RealEstate10K Small Set}
\label{sec:app:re10k}

We evaluate on the RealEstate10K Small Set~\citep{zhou2021transfill},
a single-reference benchmark of 300 test pairs at $256\times256$
resolution, with masks covering $11.5\%$ of the target image.
Reference and target frames are sampled only ten video frames apart, yielding much smaller viewpoint changes than those in
MegaDepth and RealBench. This near-aligned setting favors earlier
pixel-transfer methods, which can recover missing content by warping
observed pixels from a nearby reference.

\input{tables/X_realestate10k}

As shown in Table~\ref{tab:re10k}, \modelname{} achieves the highest
PSNR ($38.94$\,dB) and SSIM ($0.989$), outperforming TransFill
($38.83$\,dB and $0.988$). It also achieves the lowest reported
perceptual distances, reducing LPIPS from TransFill's $0.013$ to
$0.007$ and DreamSim from $0.004$ to $0.003$.
Among the general-purpose models, GPT Image 2 obtains the highest
PSNR at $33.79$\,dB, compared with \modelname{}'s $38.94$\,dB.
These results demonstrate that \modelname{} performs well in
narrow-baseline completion, including against specialized
reference-alignment methods.

Fig.~\ref{fig:qual_re10k} illustrates these differences qualitatively.
FLUX.2 [klein] 4B and Nano Banana Pro often introduce incorrect content,
including altered furniture and window details (rows~5 and~7).
TransFill generally preserves the scene layout, but misaligns the
house facade in the first example and blurs fine details in several
others. \modelname{} more closely matches the ground truth, preserving
structural alignment while recovering sharper foliage, siding, and
bedding textures.

%% file: tables/X_realestate10k.tex
\begin{table}[t]\centering\small
\caption{\textbf{Zero-shot performance on the RealEstate10K Small Set} 
\citep{zhou2021transfill}.}
\label{tab:re10k}
\vspace{-0.2cm}
\resizebox{\linewidth}{!}{
\begin{tabular}{lcccccc}
\toprule
Method & PSNR$\uparrow$ & SSIM$\uparrow$ & LPIPS$\downarrow$ & DreamSim$\downarrow$ & CLIP$\uparrow$ & DINO$\uparrow$ \\
\midrule
Qwen Image Edit 2511 \cite{wu2025qwenimagetechnicalreport} & 22.08 & 0.913 & 0.134 & 0.234 & 0.845 & 0.880 \\
FLUX.2 [klein] 9B \citep{labs2025flux2} & 27.92 & 0.943 & 0.051 & 0.042 & 0.960 & 0.973 \\
FLUX.2 [klein] 4B \citep{labs2025flux2} & 28.73 & 0.947 & 0.041 & 0.034 & 0.968 & 0.976 \\
FLUX.1 Fill [dev] 12B \citep{labs2024flux} & 29.48 & 0.956 & 0.042 & 0.022 & 0.967 & 0.982 \\
FLUX.2 [dev] 32B \citep{labs2025flux2} & 30.45 & 0.956 & 0.042 & 0.055 & 0.963 & 0.964  \\
Nano Banana Pro \citep{google2026nanobananapro} & 32.18 & 0.959 & 0.040 & 0.033 & 0.972 & 0.979 \\
GPT Image 2 \citep{openai2026gptimage2} & 33.79 & 0.971 & 0.026 & 0.021 & 0.972 & 0.990 \\
\midrule
ProFill \citep{zeng2020high} & 30.95 & 0.969 & 0.042 & \tbd & \tbd & \tbd \\
APAP \citep{zaragoza2013projective}    & 31.94 & 0.974 & 0.025 & \tbd & \tbd & \tbd \\
OPN \citep{oh2019onion}    & 33.40 & 0.977 & 0.021 & \tbd & \tbd & \tbd \\
DFG \citep{xu2019deep}     & 36.17 & 0.987 & 0.016 & \tbd & \tbd & \tbd \\
TransFill \citep{zhou2021transfill} & 38.83 & 0.988 & 0.013 & 0.004 & \textbf{0.994} & \textbf{0.997} \\
\midrule
\rowcolor{Plum!15} \textbf{\modelname} & \textbf{38.94} & \textbf{0.989} & \textbf{0.007} & \textbf{0.003} & \underline{0.993} & \textbf{0.997} \\
\bottomrule
\end{tabular}
}
\vspace{-0.3cm}
\end{table}

%% file: sections/X_completeme.tex
\subsection{Human Completion under Non-Rigid Motion}

We evaluate on CompleteMe~\citep{tsai2025completeme},
a single-reference human-completion benchmark with
substantial pose changes between target and reference
images, over all 417 public test pairs at
$512\times512$ resolution. Unlike the static scenes
considered above, articulated body motion makes
camera-and-depth reprojection less reliable. This
setting therefore tests whether \modelname{} can
recover missing content when rigid geometric alignment
is insufficient.

We evaluate \modelname{} fully zero-shot, using only the
target mask and a raw full-body reference image,
without human-specific training, human parsing, articulated pose
estimation, or non-rigid correspondence. In contrast,
CompleteMe is trained specifically for human completion
and uses reference human masks. Since CompleteMe's evaluation code is not publicly available and we cannot reproduce its reported scores, we reevaluate all released baseline predictions\footnote{\url{https://github.com/adobe-research/CompleteMe}.} alongside our outputs using a common protocol identical to the rest of our paper. Following CompleteMe,
we compute PSNR$_\mathrm{mask}$, SSIM$_\mathrm{mask}$, and LPIPS$_\mathrm{mask}$ within the target mask. For DINO, DreamSim, CLIP-I, and CLIP-T, we restore
the known region from the ground truth before
evaluation, restricting differences only to the masked-region completed
content.\looseness-1

\input{tables/X_completeme}

As shown in Table~\ref{tab:completeme}, \modelname{}
achieves the best results on four of seven metrics, ties CompleteMe on DreamSim,
and ranks second on the remaining two. It obtains
the highest PSNR$_\mathrm{mask}$ ($13.21$\,dB) and SSIM$_\mathrm{mask}$
($0.349$), compared with $12.73$\,dB and $0.337$
for the strongest competing results. CompleteMe
achieves slightly lower LPIPS$_\mathrm{mask}$ ($0.470$ versus
$0.479$), while \modelname{} obtains the highest
DINO similarity ($0.960$) and CLIP-T score ($0.339$).
The two methods tie on DreamSim ($0.040$), and
\modelname{} ranks second on CLIP-I ($0.970$ versus
$0.972$). These results show that \modelname{}
remains competitive with a specialized human-completion
method despite being evaluated without human-specific
adaptation.

Fig.~\ref{fig:qual_completeme} displays \modelname{}'s qualitative examples against released baseline predictions. The baselines sometimes duplicate people,
produce implausible limbs, or generate clothing
inconsistent with the reference. \modelname{} more
closely matches the ground-truth pose and appearance
while preserving the known target context. These
examples suggest that conditioning on the raw reference
can help when rigid alignment is unreliable, although
severe non-rigid motion is not explicitly addressed by our formulation. We leave learned
non-rigid correspondence integration for future work.

%% file: tables/X_completeme.tex
\begin{table*}[t]
  \centering
  \caption{\textbf{Human completion results on CompleteMe}~\citep{tsai2025completeme}. \modelname{} is evaluated fully zero-shot, while CompleteMe is trained specifically for human completion.}
  \label{tab:completeme}
  \vspace{-0.2cm}
  \resizebox{\textwidth}{!}{%
  \begin{tabular}{lccccccc}
    \toprule
    Method
      & PSNR$_{\mathrm{mask}}$ $\uparrow$
      & SSIM$_{\mathrm{mask}}$ $\uparrow$
      & LPIPS$_{\mathrm{mask}}$ $\downarrow$
      & DINO $\uparrow$
      & DreamSim $\downarrow$
      & CLIP-I $\uparrow$
      & CLIP-T $\uparrow$ \\
    \midrule
    AnyDoor~\citep{chen2024anydoor}          &  9.72 & 0.173 & 0.629 & 0.915 & 0.101 & 0.905 & 0.318 \\
    Paint-by-Example~\citep{yang2023paint} & 12.48 & 0.286 & 0.485 & 0.954 & 0.047 & 0.959 & 0.332 \\
    MimicBrush~\citep{chen2024zero}       & 10.96 & 0.228 & 0.557 & 0.934 & 0.066 & 0.951 & 0.333 \\
    LeftRefill~\citep{cao2024leftrefill}       & 12.73 & 0.337 & 0.490 & 0.948 & 0.055 & 0.953 & 0.335 \\
    CompleteMe~\citep{tsai2025completeme}       & 12.57 & 0.300 & \textbf{0.470} & 0.958 & \textbf{0.040} & \textbf{0.972} & 0.338 \\
    \midrule
    \rowcolor{Plum!15} \textbf{\modelname{}}     & \textbf{13.21} & \textbf{0.349} & \underline{0.479} & \textbf{0.960} & \textbf{0.040} & \underline{0.970} & \textbf{0.339} \\
    \bottomrule
  \end{tabular}%
  }
\end{table*}

%% file: figures/X_realestate10k_qual.tex
\begin{figure*}[t]
\centering
\setlength{\tabcolsep}{1.5pt}\renewcommand{\arraystretch}{1}
\resizebox{\linewidth}{!}{%
\begin{tabular}{ccccccc}
Reference & Masked query & FLUX.2 [klein] 4B & Nano Banana Pro & TransFill & \textbf{\modelname} & Ground truth \\
\includegraphics[width=0.2\linewidth]{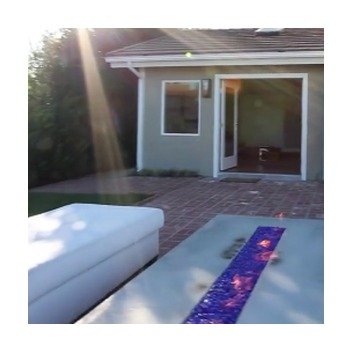} & \includegraphics[width=0.2\linewidth]{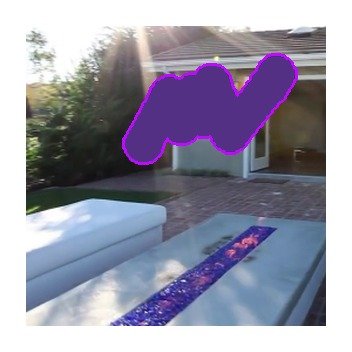} & \includegraphics[width=0.2\linewidth]{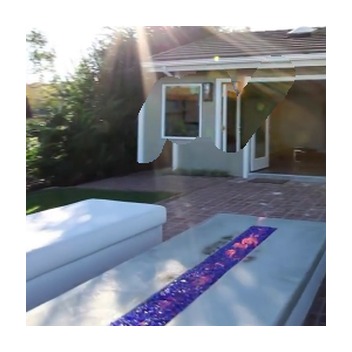} & \includegraphics[width=0.2\linewidth]{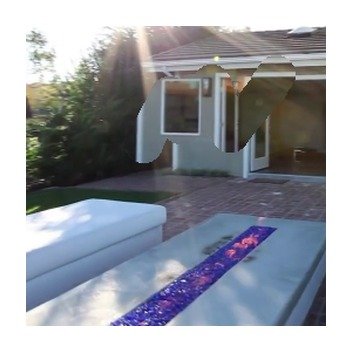} & \includegraphics[width=0.2\linewidth]{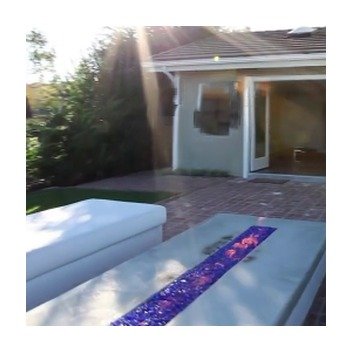} & \includegraphics[width=0.2\linewidth]{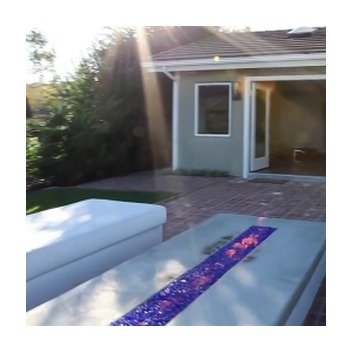} & \includegraphics[width=0.2\linewidth]{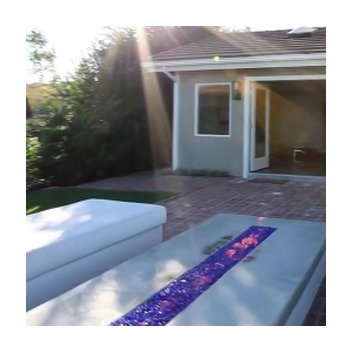} \\
\includegraphics[width=0.2\linewidth]{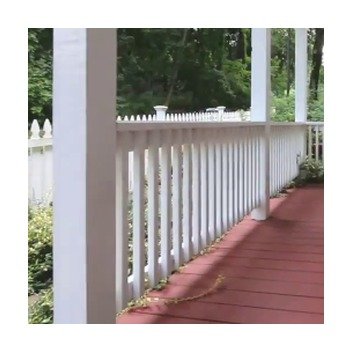} & \includegraphics[width=0.2\linewidth]{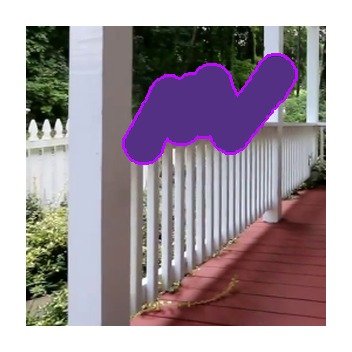} & \includegraphics[width=0.2\linewidth]{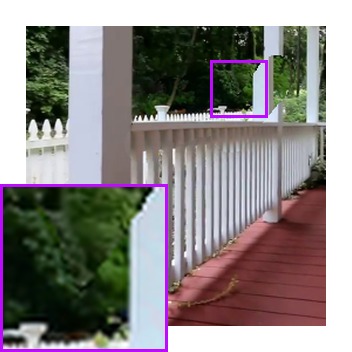} & \includegraphics[width=0.2\linewidth]{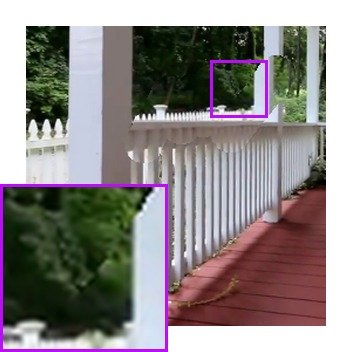} & \includegraphics[width=0.2\linewidth]{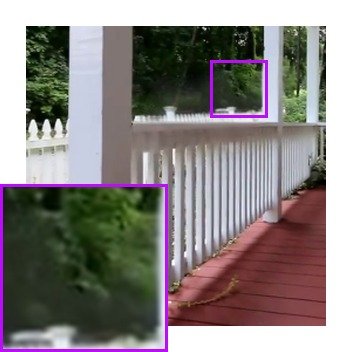} & \includegraphics[width=0.2\linewidth]{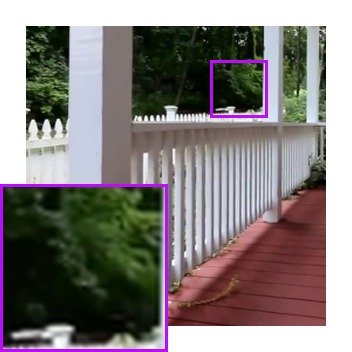} & \includegraphics[width=0.2\linewidth]{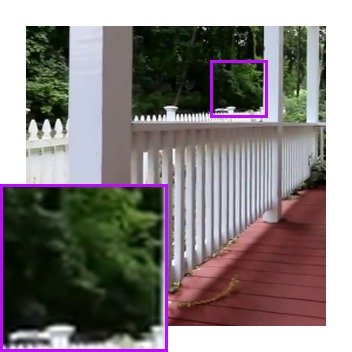} \\
\includegraphics[width=0.2\linewidth]{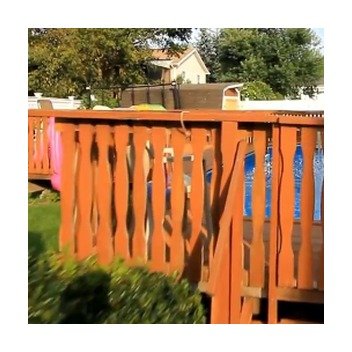} & \includegraphics[width=0.2\linewidth]{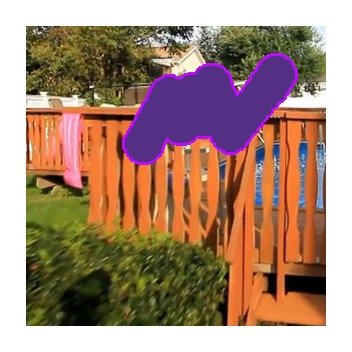} & \includegraphics[width=0.2\linewidth]{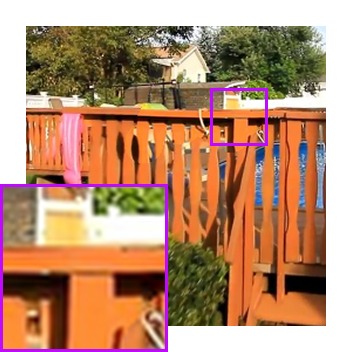} & \includegraphics[width=0.2\linewidth]{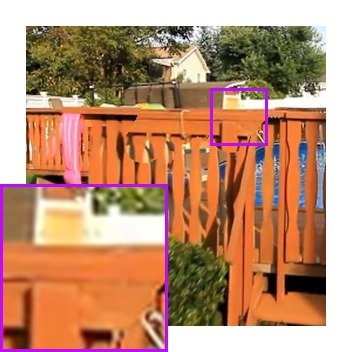} & \includegraphics[width=0.2\linewidth]{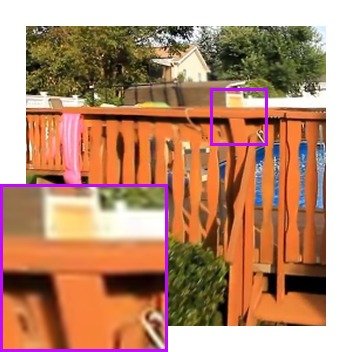} & \includegraphics[width=0.2\linewidth]{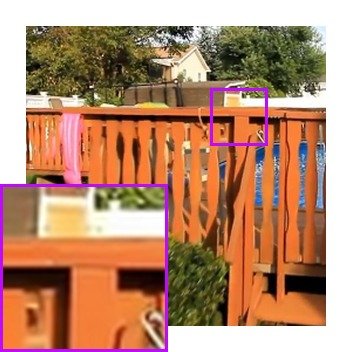} & \includegraphics[width=0.2\linewidth]{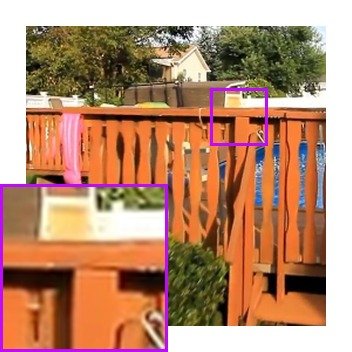} \\
\includegraphics[width=0.2\linewidth]{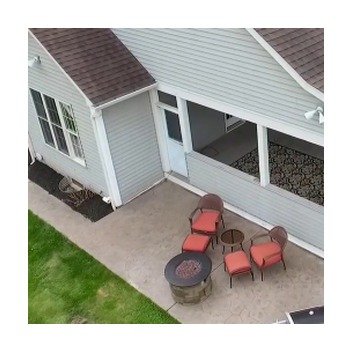} & \includegraphics[width=0.2\linewidth]{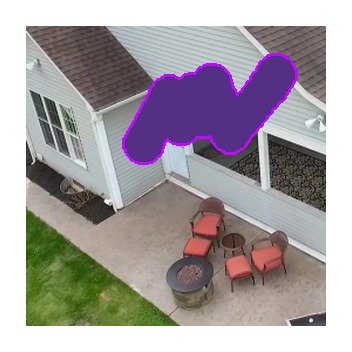} & \includegraphics[width=0.2\linewidth]{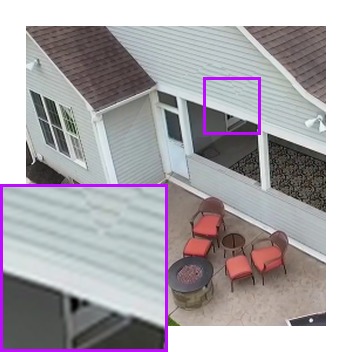} & \includegraphics[width=0.2\linewidth]{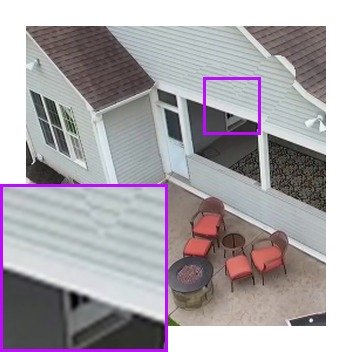} & \includegraphics[width=0.2\linewidth]{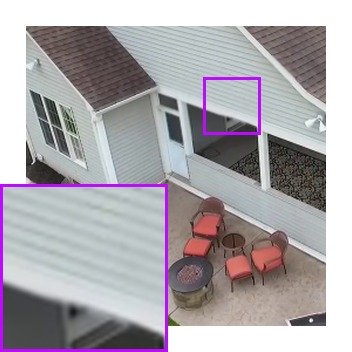} & \includegraphics[width=0.2\linewidth]{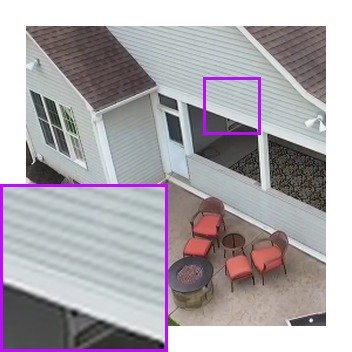} & \includegraphics[width=0.2\linewidth]{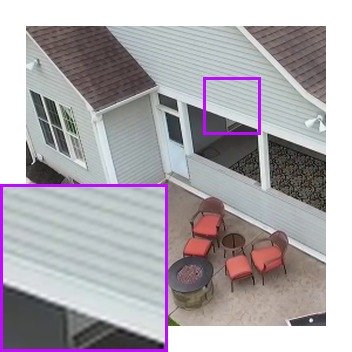} \\
\includegraphics[width=0.2\linewidth]{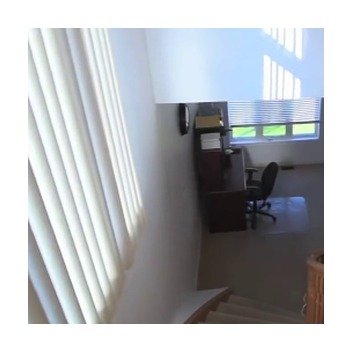} & \includegraphics[width=0.2\linewidth]{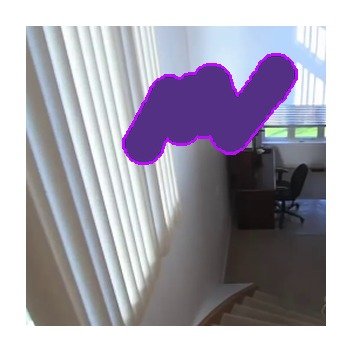} & \includegraphics[width=0.2\linewidth]{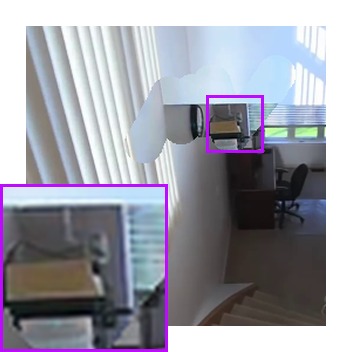} & \includegraphics[width=0.2\linewidth]{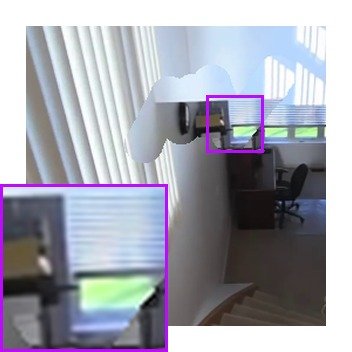} & \includegraphics[width=0.2\linewidth]{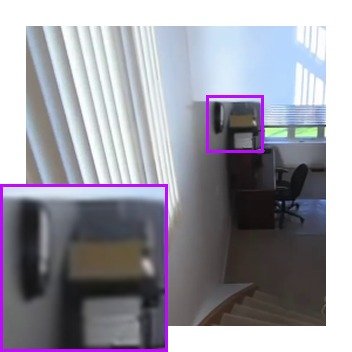} & \includegraphics[width=0.2\linewidth]{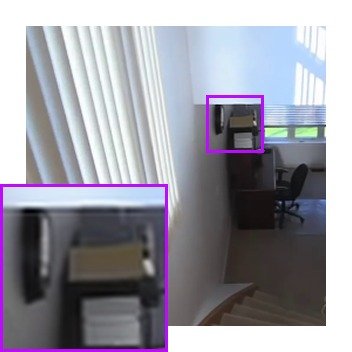} & \includegraphics[width=0.2\linewidth]{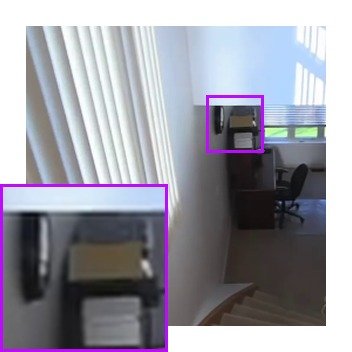} \\
\includegraphics[width=0.2\linewidth]{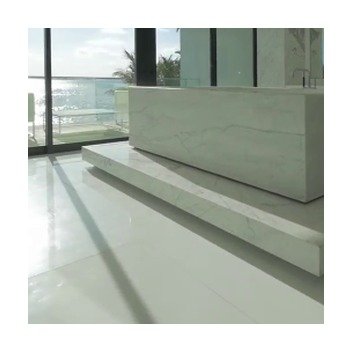} & \includegraphics[width=0.2\linewidth]{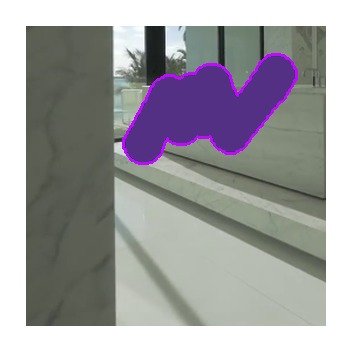} & \includegraphics[width=0.2\linewidth]{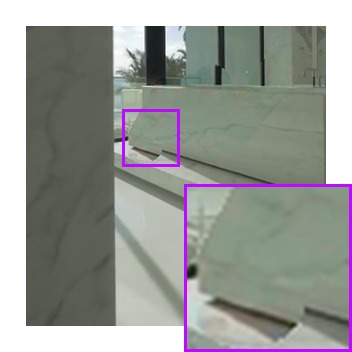} & \includegraphics[width=0.2\linewidth]{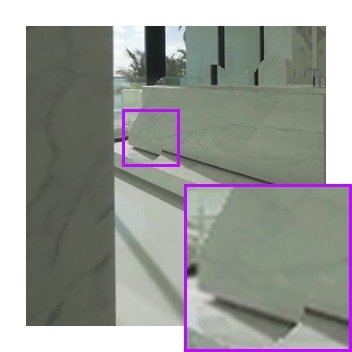} & \includegraphics[width=0.2\linewidth]{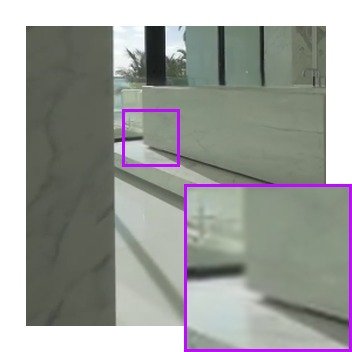} & \includegraphics[width=0.2\linewidth]{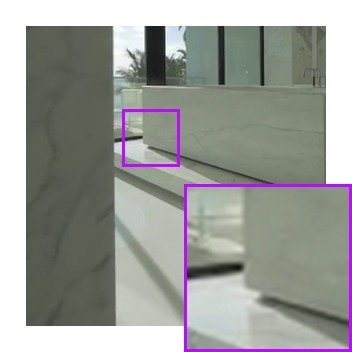} & \includegraphics[width=0.2\linewidth]{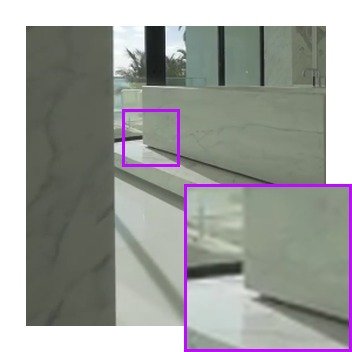} \\
\includegraphics[width=0.2\linewidth]{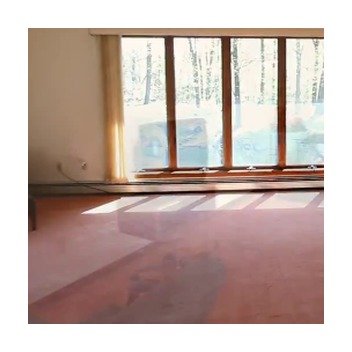} & \includegraphics[width=0.2\linewidth]{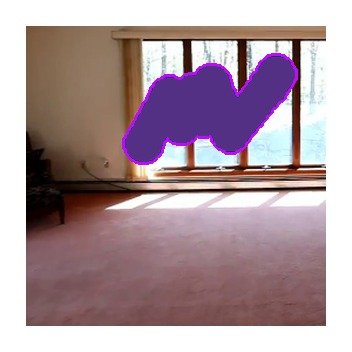} & \includegraphics[width=0.2\linewidth]{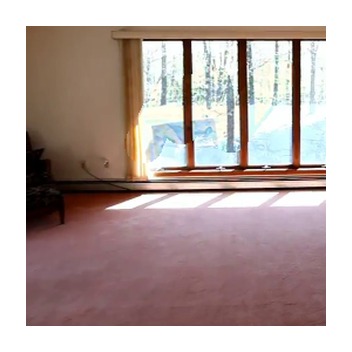} & \includegraphics[width=0.2\linewidth]{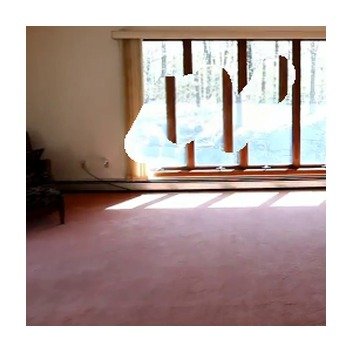} & \includegraphics[width=0.2\linewidth]{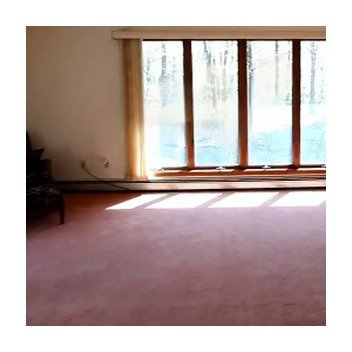} & \includegraphics[width=0.2\linewidth]{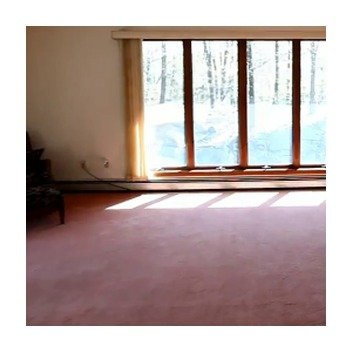} & \includegraphics[width=0.2\linewidth]{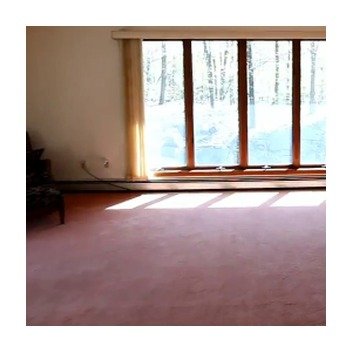} \\
\includegraphics[width=0.2\linewidth]{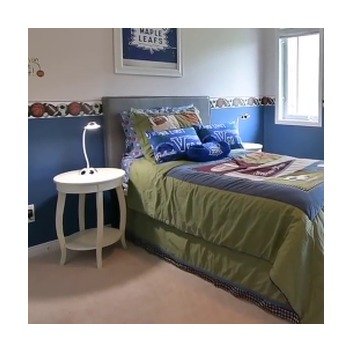} & \includegraphics[width=0.2\linewidth]{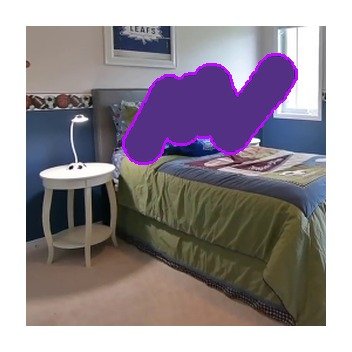} & \includegraphics[width=0.2\linewidth]{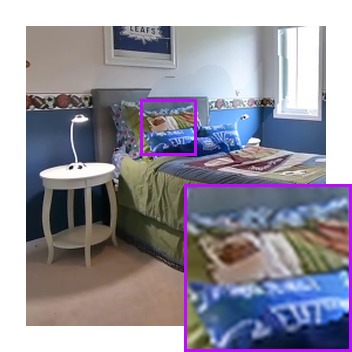} & \includegraphics[width=0.2\linewidth]{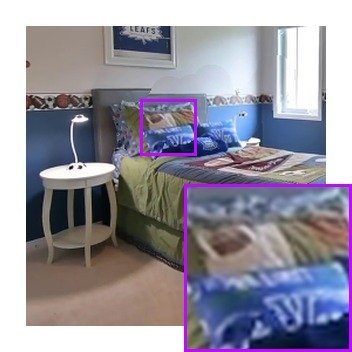} & \includegraphics[width=0.2\linewidth]{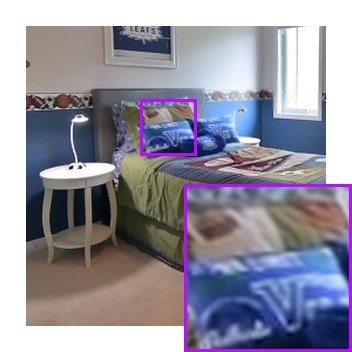} & \includegraphics[width=0.2\linewidth]{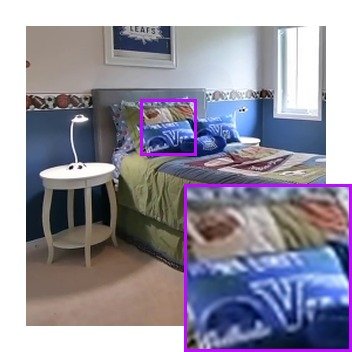} & \includegraphics[width=0.2\linewidth]{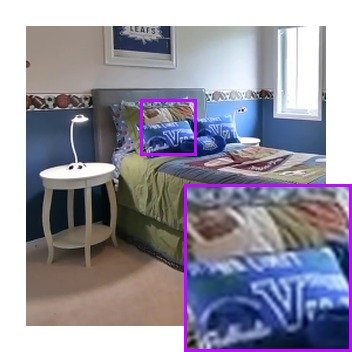} \\
\end{tabular}%
}
\vspace{-0.2cm}
\caption{\textbf{Qualitative single-reference image completion on the RealEstate10K Small Set \citep{zhou2021transfill}.} Given the reference and masked query, our method reconstructs the masked region faithfully; TransFill blurs structured surfaces and Nano Banana Pro hallucinates.}
\label{fig:qual_re10k}
\end{figure*}

%% file: figures/X_completeme_qual.tex
\begin{figure*}[t]
\centering
\setlength{\tabcolsep}{1.5pt}\renewcommand{\arraystretch}{1}
\resizebox{\linewidth}{!}{%
\begin{tabular}{ccccccc}
Reference & Masked query & AnyDoor & LeftRefill & CompleteMe & \textbf{\modelname} & Ground truth \\
\includegraphics[width=0.2\linewidth]{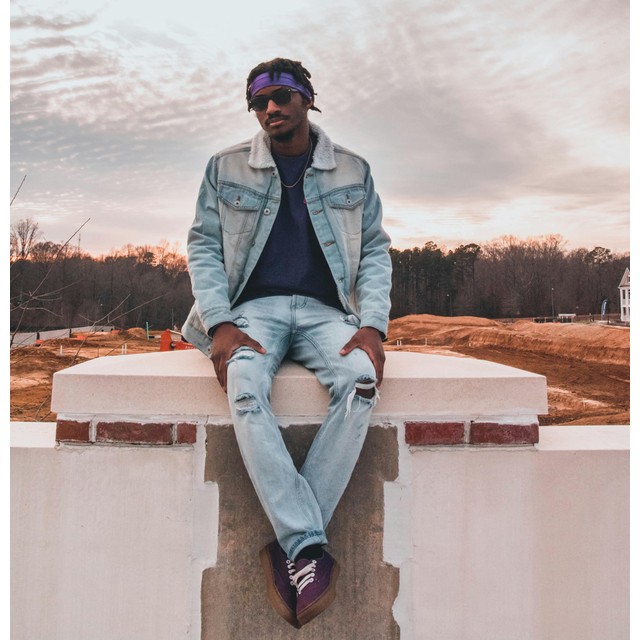} & \includegraphics[width=0.2\linewidth]{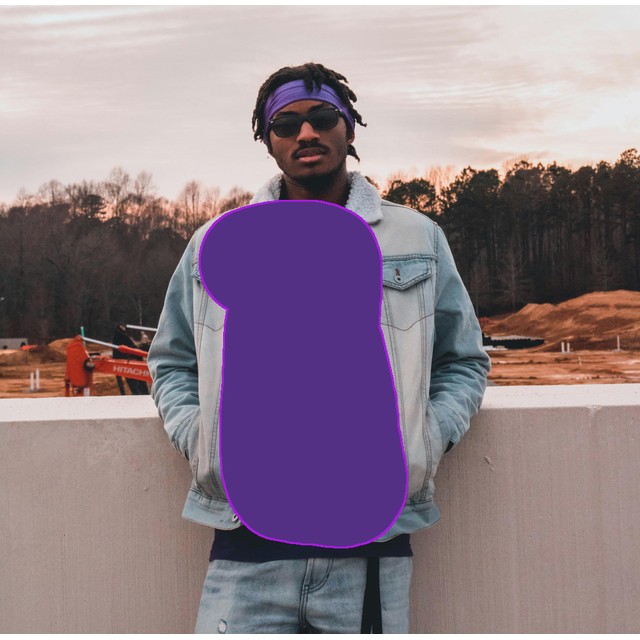} & \includegraphics[width=0.2\linewidth]{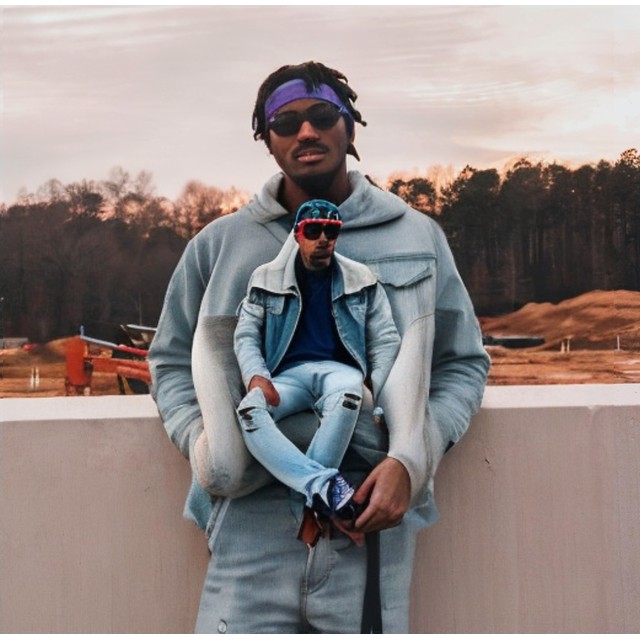} & \includegraphics[width=0.2\linewidth]{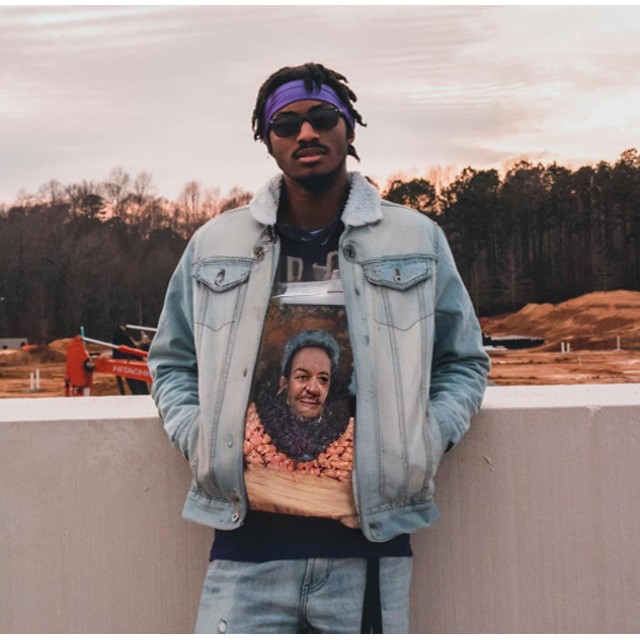} & \includegraphics[width=0.2\linewidth]{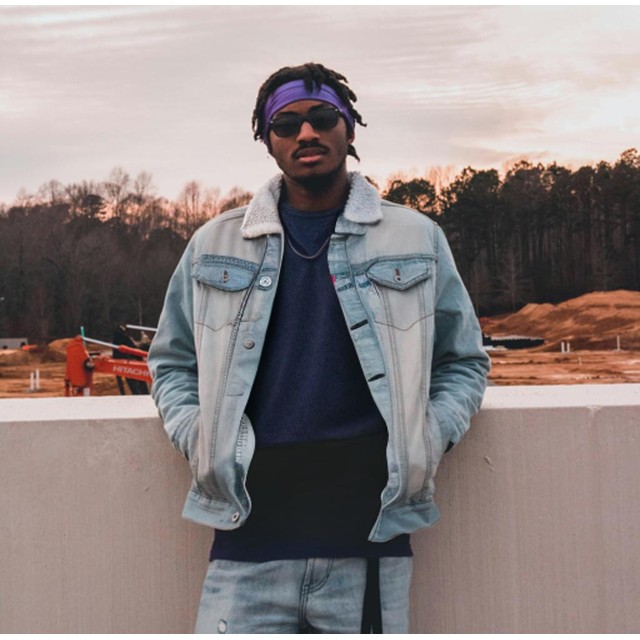} & \includegraphics[width=0.2\linewidth]{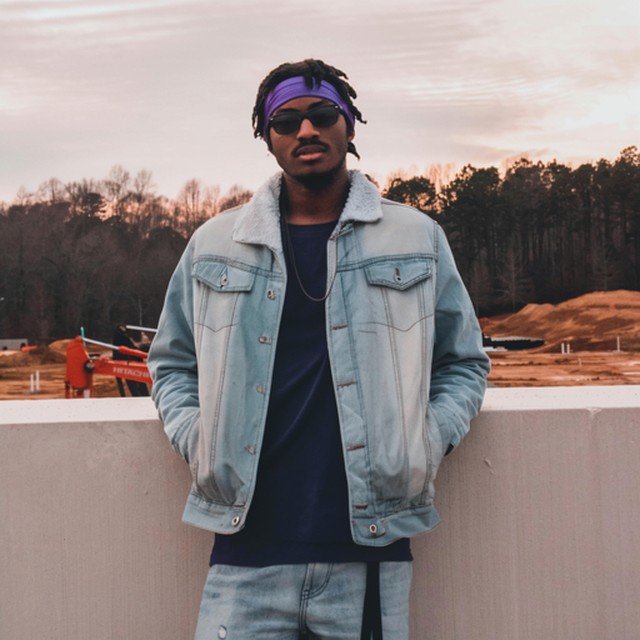} & \includegraphics[width=0.2\linewidth]{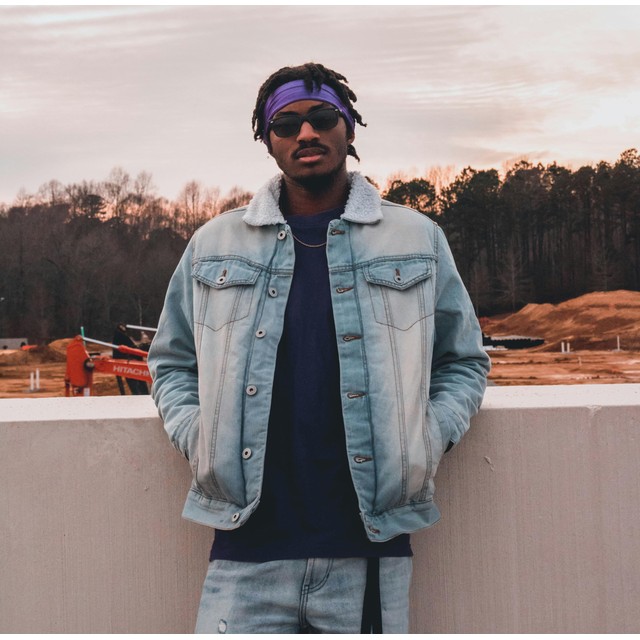} \\
\includegraphics[width=0.2\linewidth]{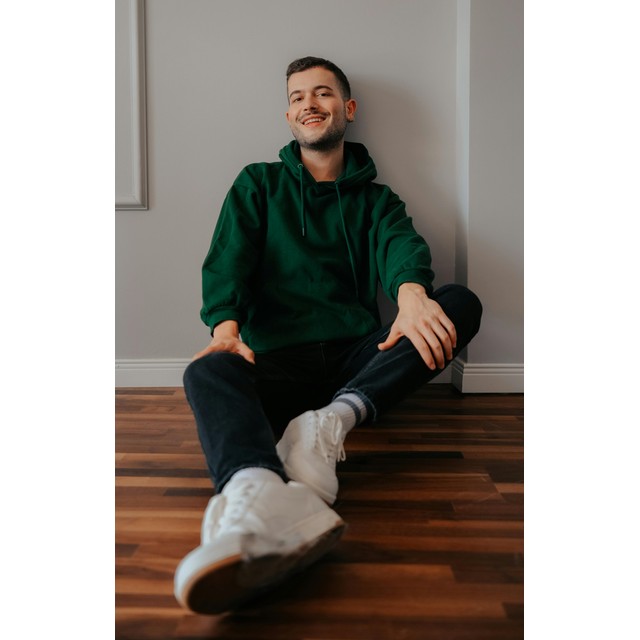} & \includegraphics[width=0.2\linewidth]{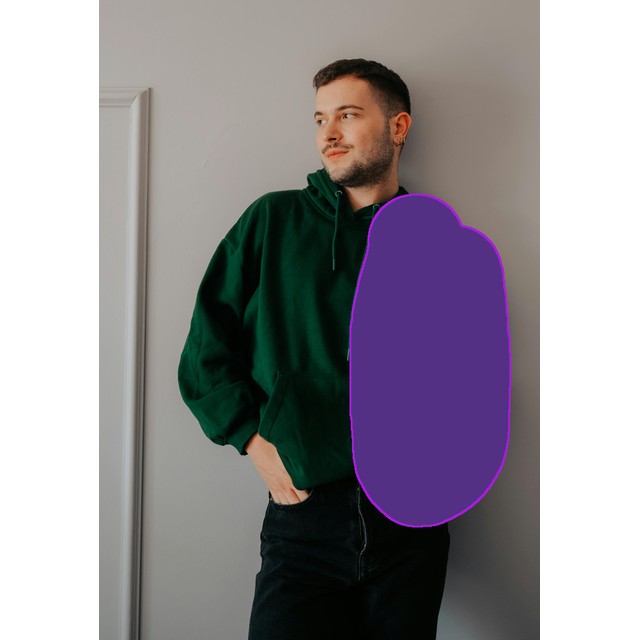} & \includegraphics[width=0.2\linewidth]{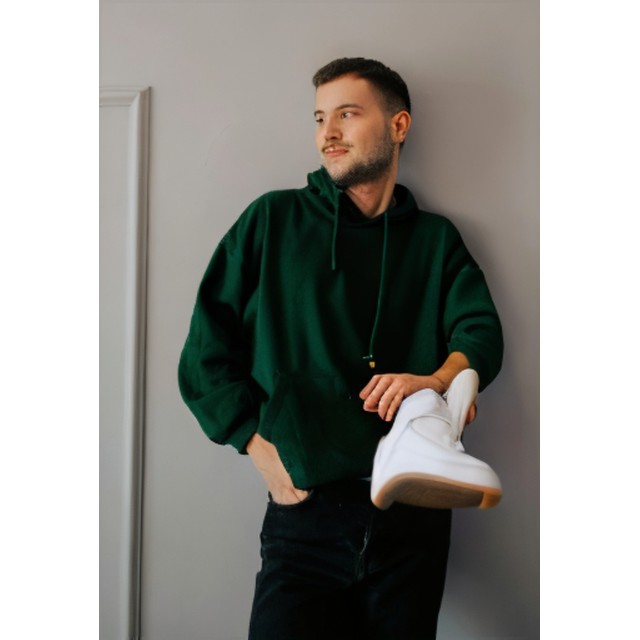} & \includegraphics[width=0.2\linewidth]{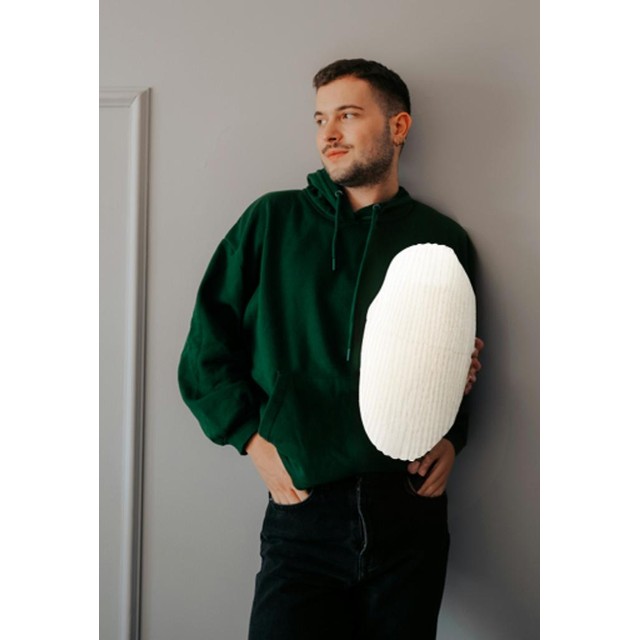} & \includegraphics[width=0.2\linewidth]{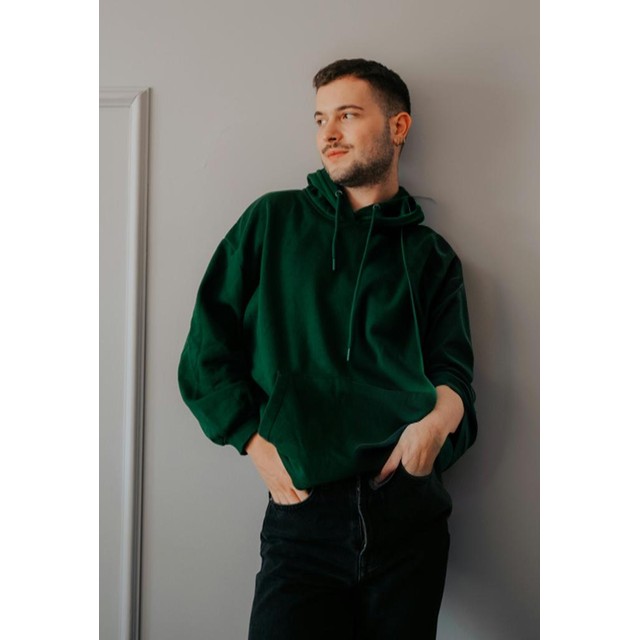} & \includegraphics[width=0.2\linewidth]{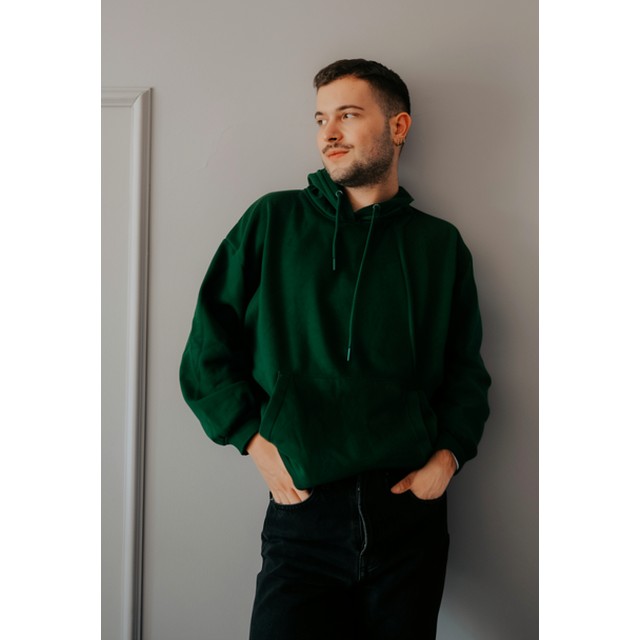} & \includegraphics[width=0.2\linewidth]{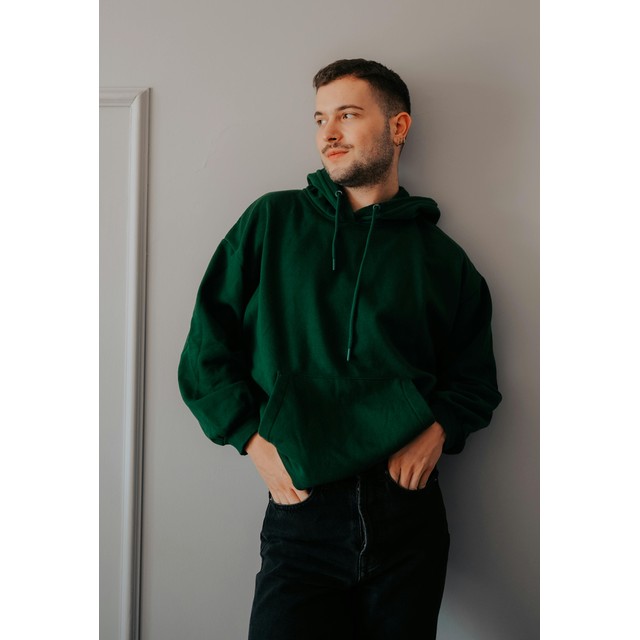} \\
\includegraphics[width=0.2\linewidth]{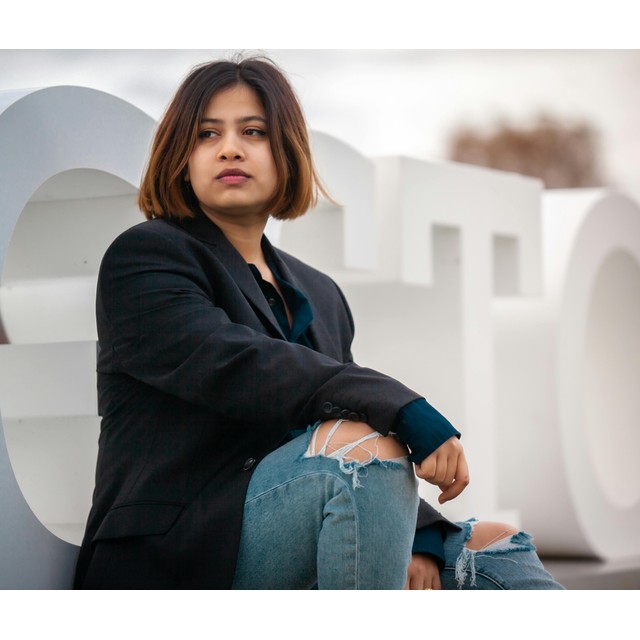} & \includegraphics[width=0.2\linewidth]{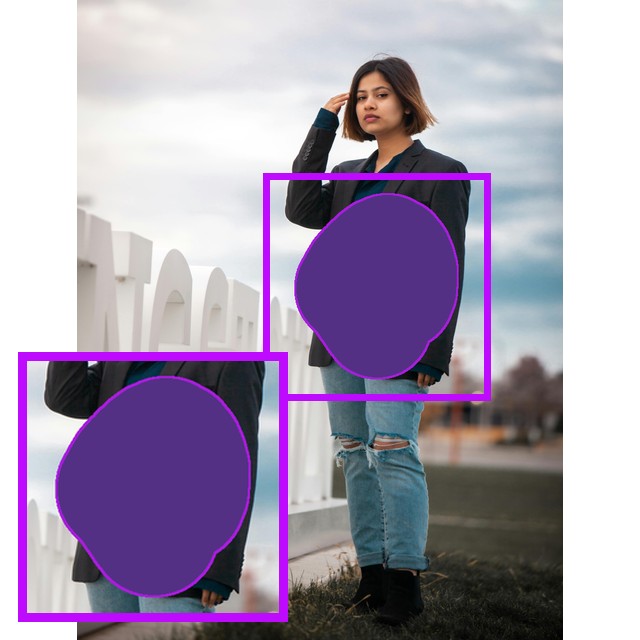} & \includegraphics[width=0.2\linewidth]{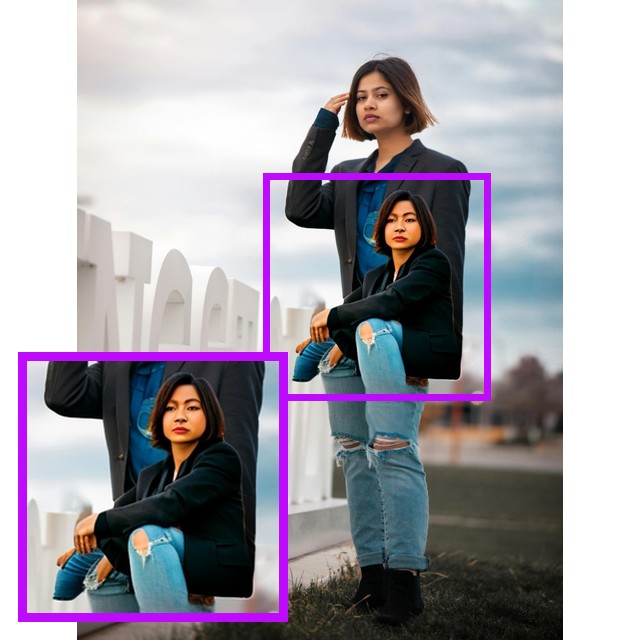} & \includegraphics[width=0.2\linewidth]{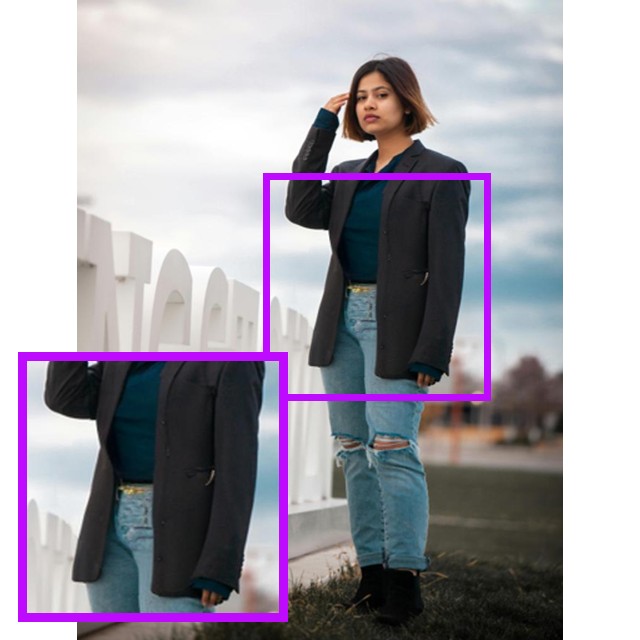} & \includegraphics[width=0.2\linewidth]{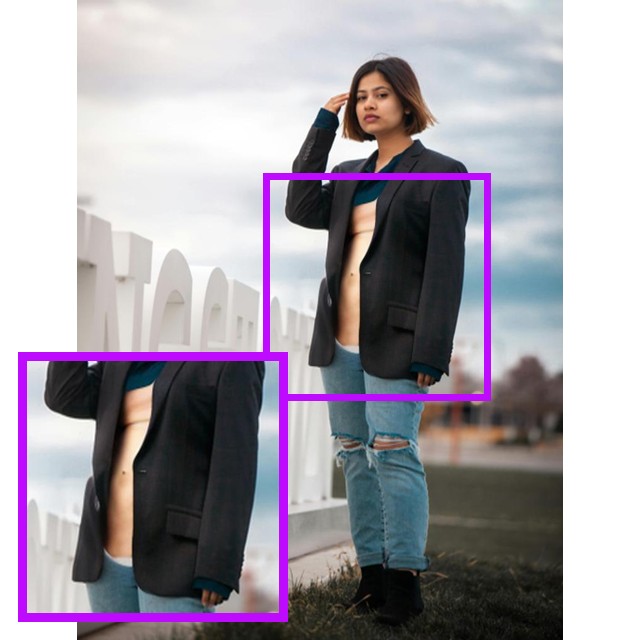} & \includegraphics[width=0.2\linewidth]{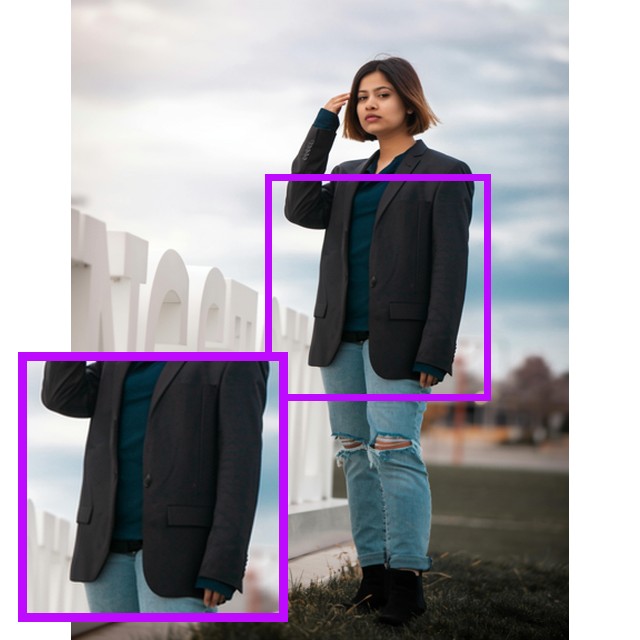} & \includegraphics[width=0.2\linewidth]{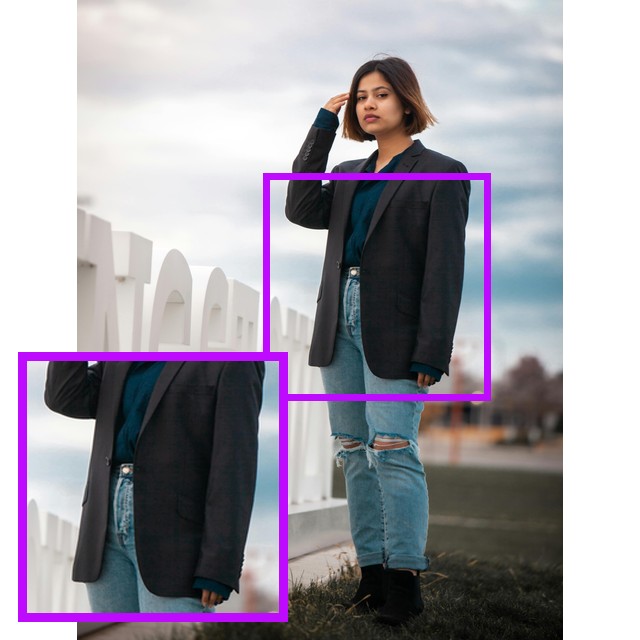} \\
\includegraphics[width=0.2\linewidth]{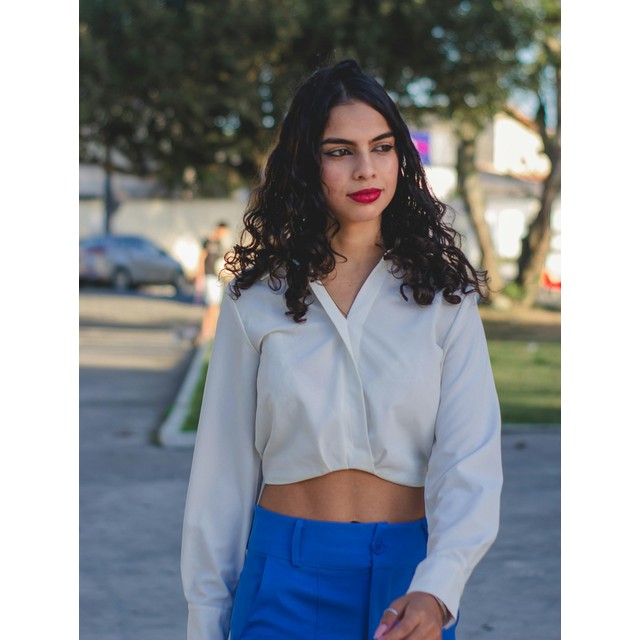} & \includegraphics[width=0.2\linewidth]{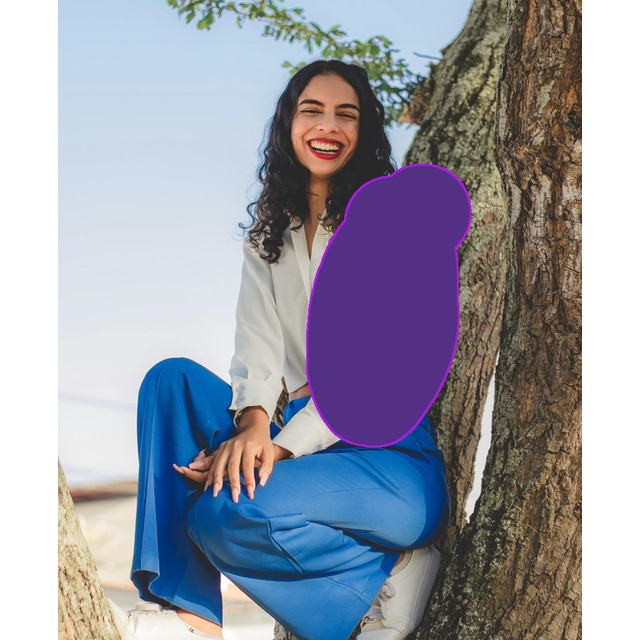} & \includegraphics[width=0.2\linewidth]{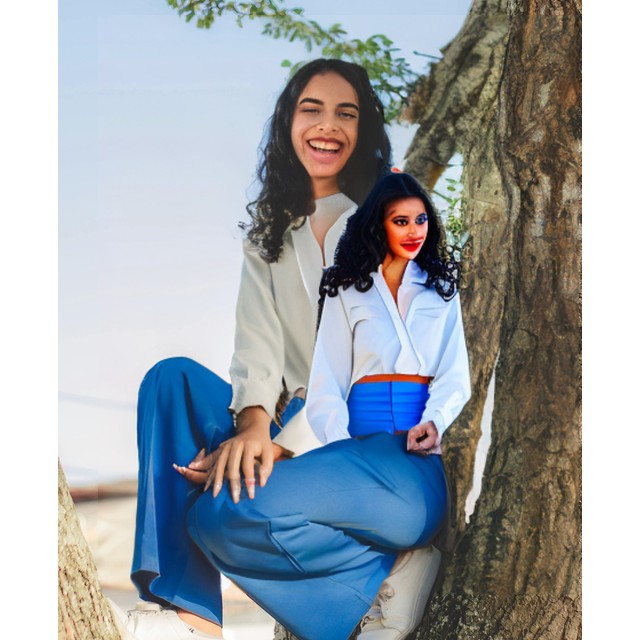} & \includegraphics[width=0.2\linewidth]{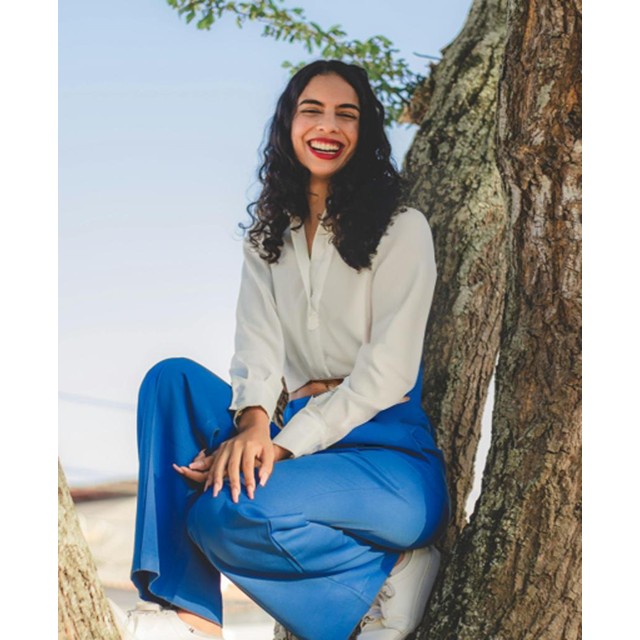} & \includegraphics[width=0.2\linewidth]{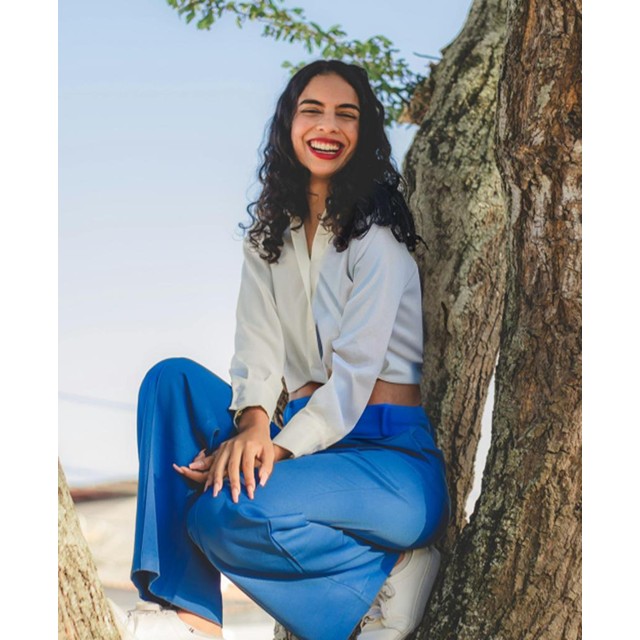} & \includegraphics[width=0.2\linewidth]{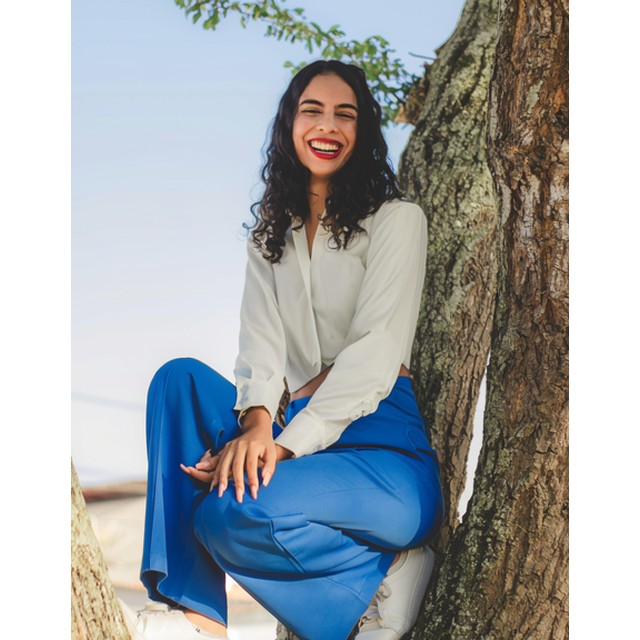} & \includegraphics[width=0.2\linewidth]{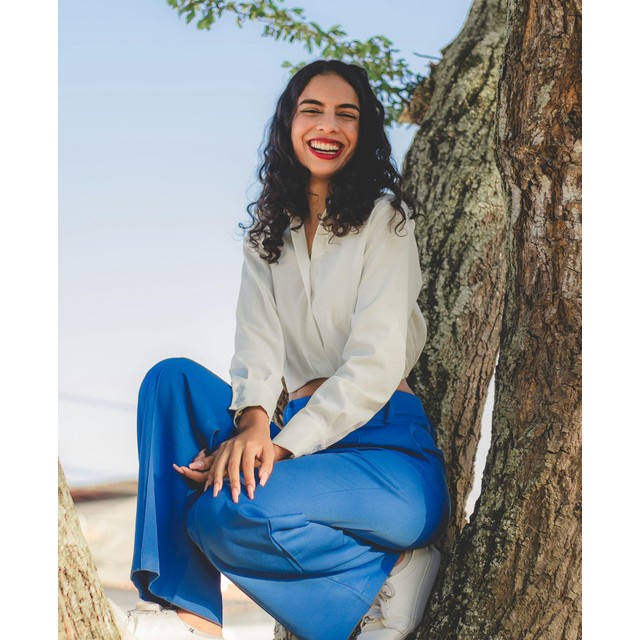} \\
\includegraphics[width=0.2\linewidth]{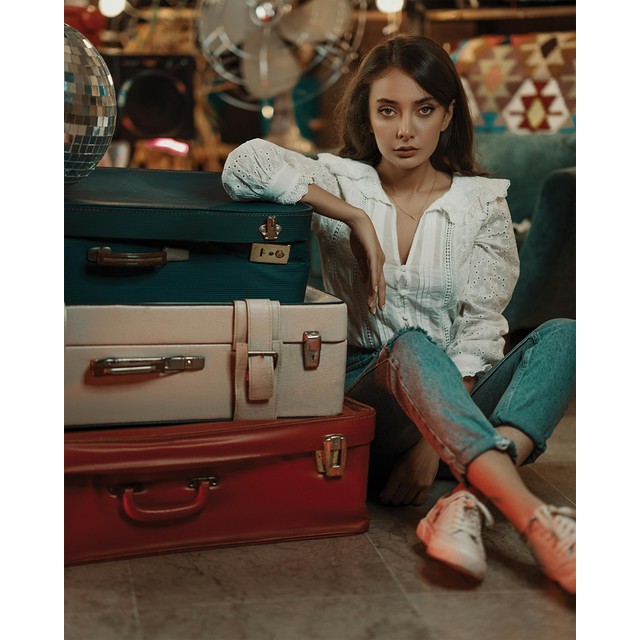} & \includegraphics[width=0.2\linewidth]{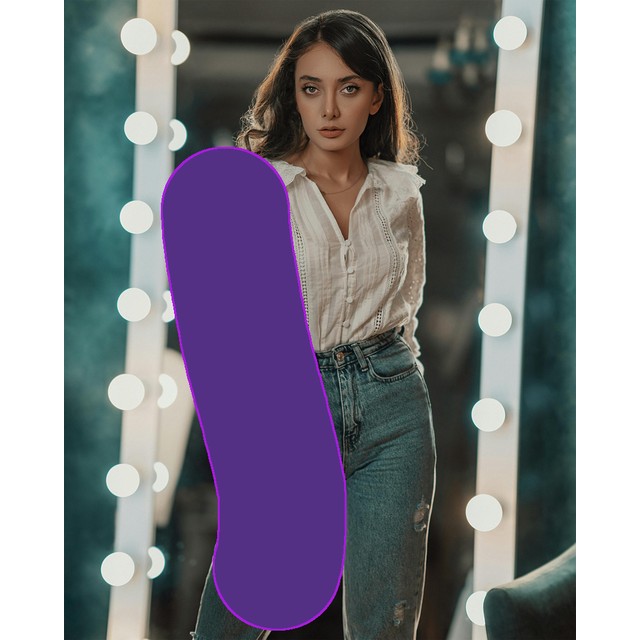} & \includegraphics[width=0.2\linewidth]{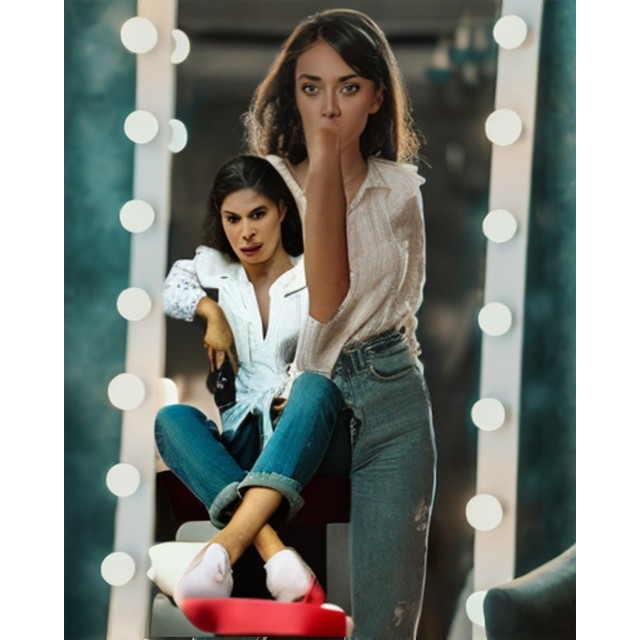} & \includegraphics[width=0.2\linewidth]{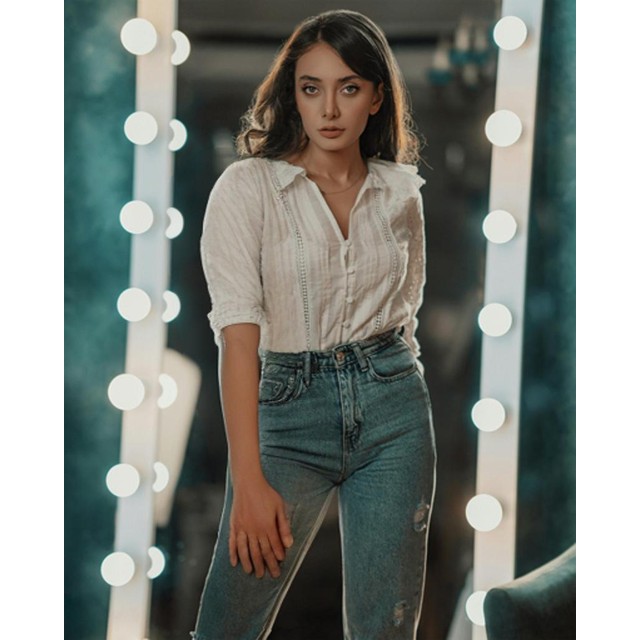} & \includegraphics[width=0.2\linewidth]{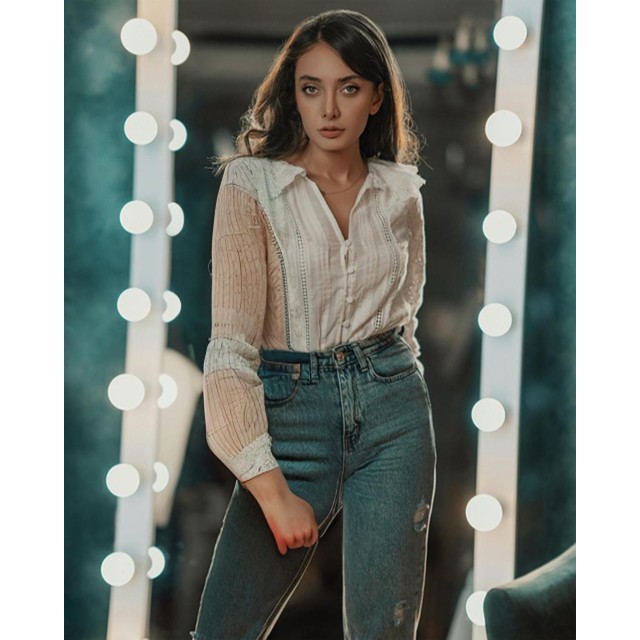} & \includegraphics[width=0.2\linewidth]{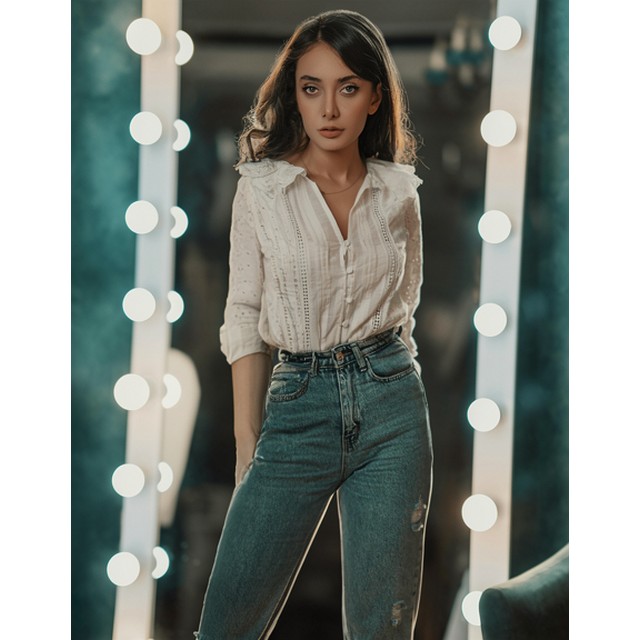} & \includegraphics[width=0.2\linewidth]{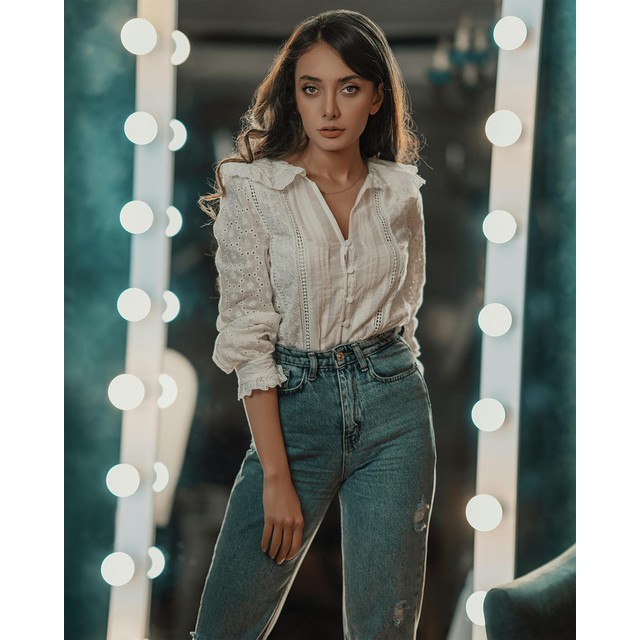} \\
\includegraphics[width=0.2\linewidth]{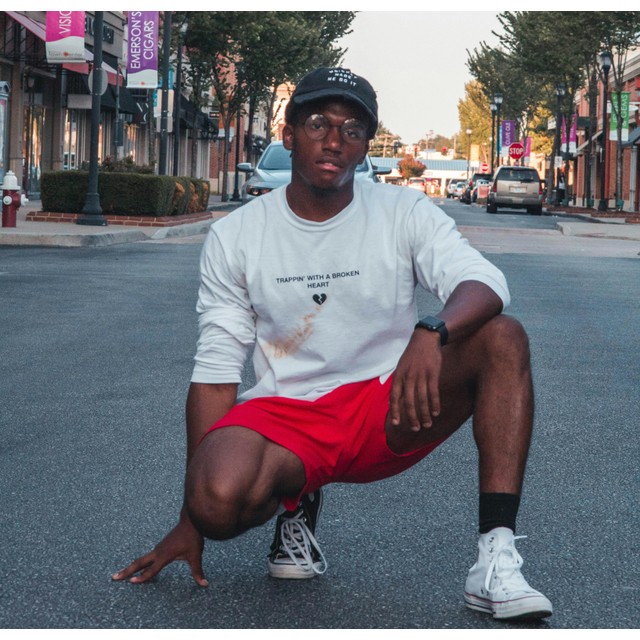} & \includegraphics[width=0.2\linewidth]{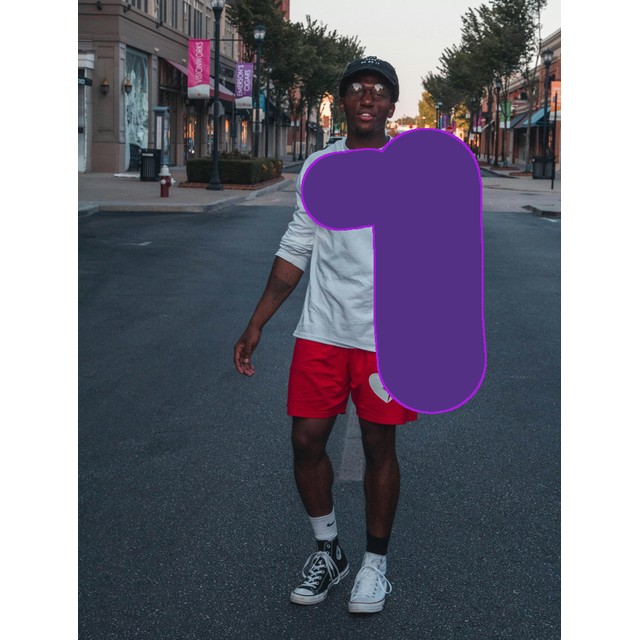} & \includegraphics[width=0.2\linewidth]{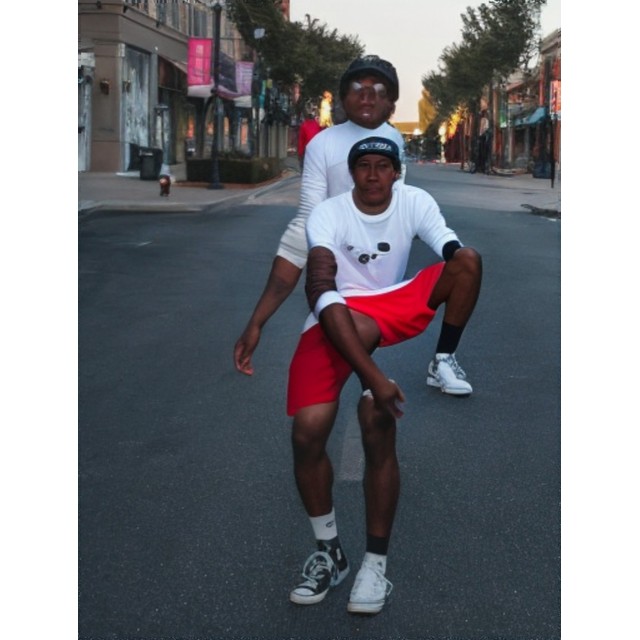} & \includegraphics[width=0.2\linewidth]{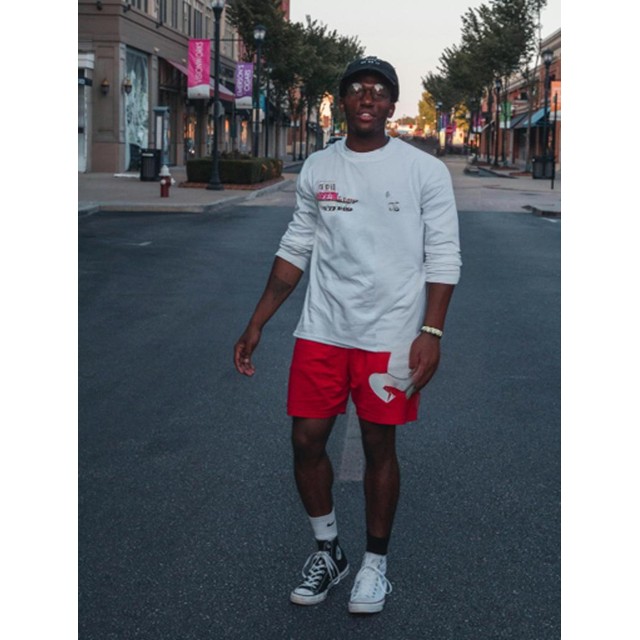} & \includegraphics[width=0.2\linewidth]{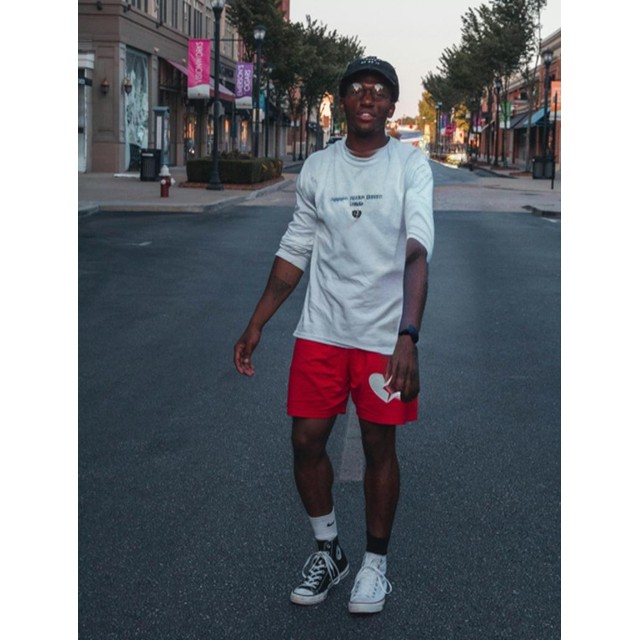} & \includegraphics[width=0.2\linewidth]{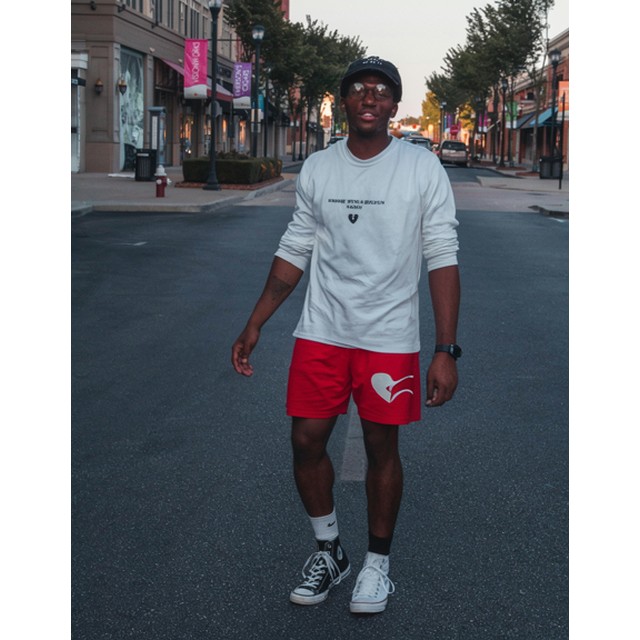} & \includegraphics[width=0.2\linewidth]{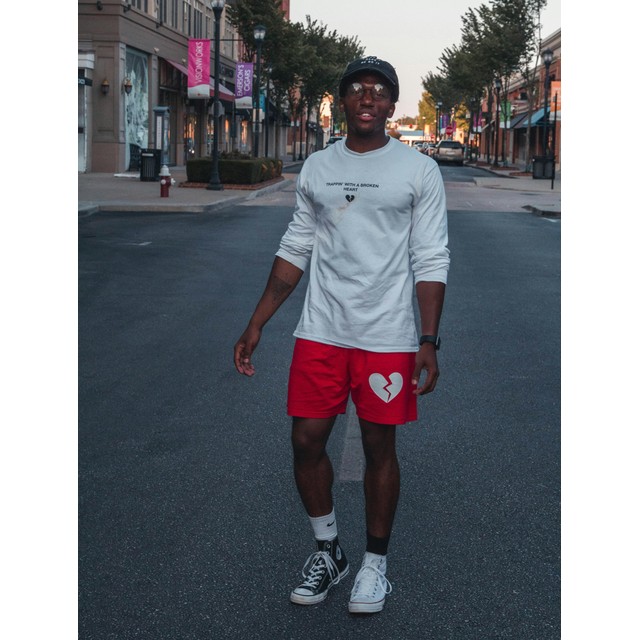} \\
\noalign{\vskip 2pt}
\includegraphics[width=0.2\linewidth]{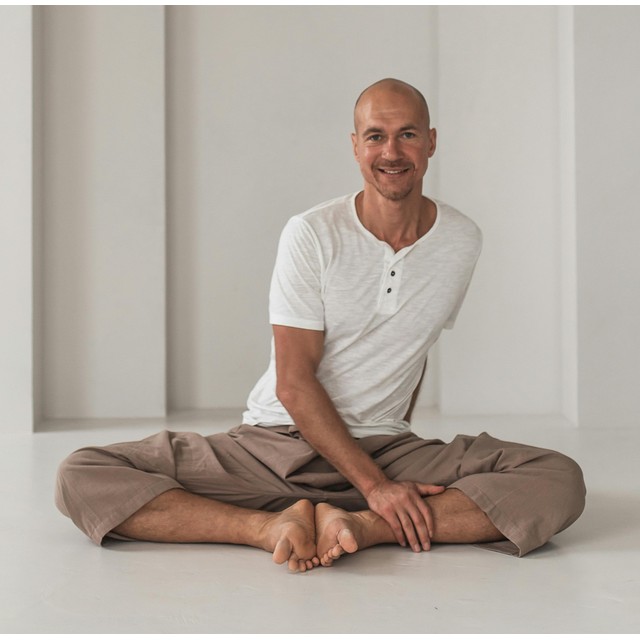} & \includegraphics[width=0.2\linewidth]{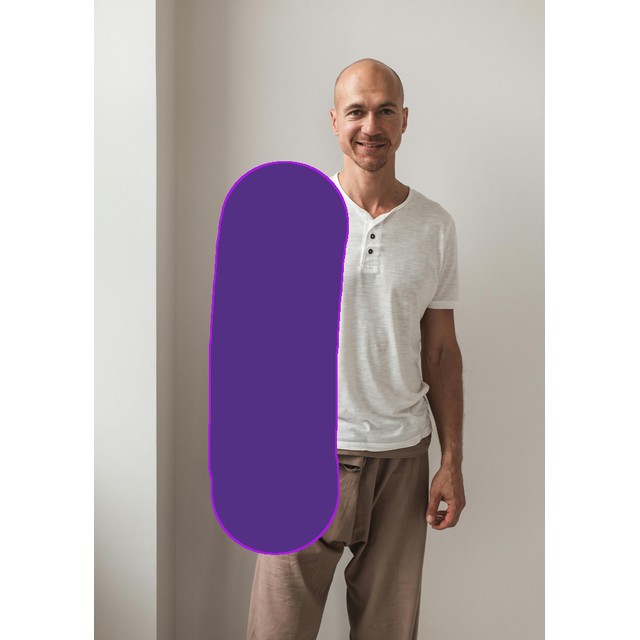} & \includegraphics[width=0.2\linewidth]{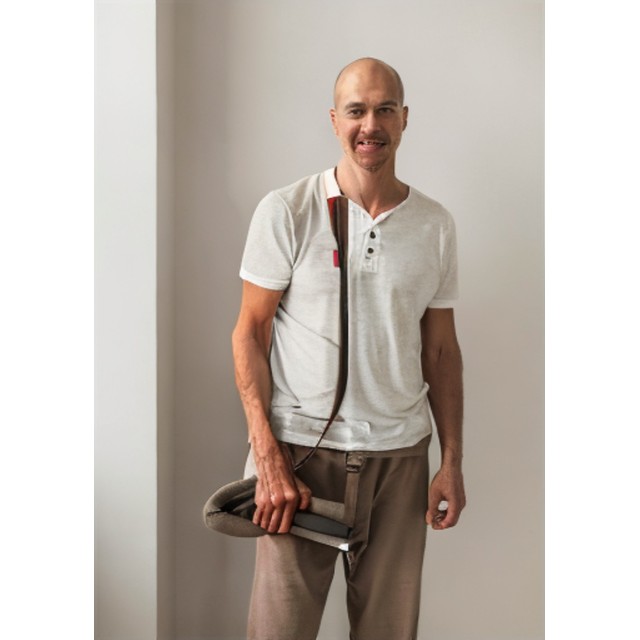} & \includegraphics[width=0.2\linewidth]{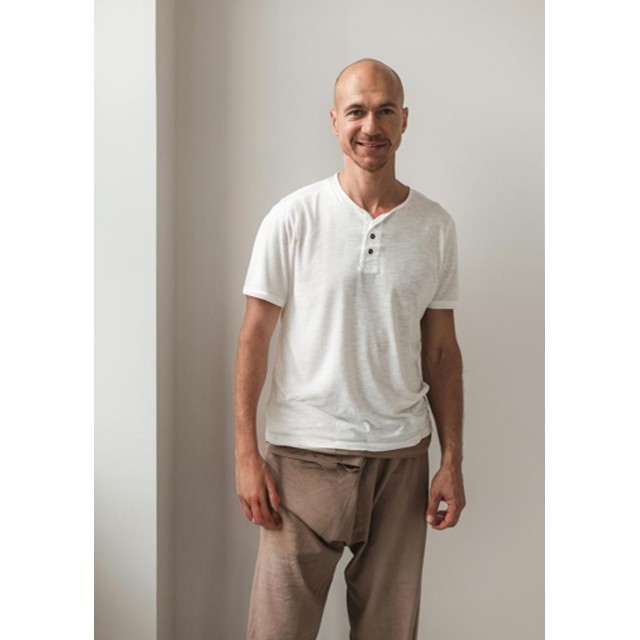} & \includegraphics[width=0.2\linewidth]{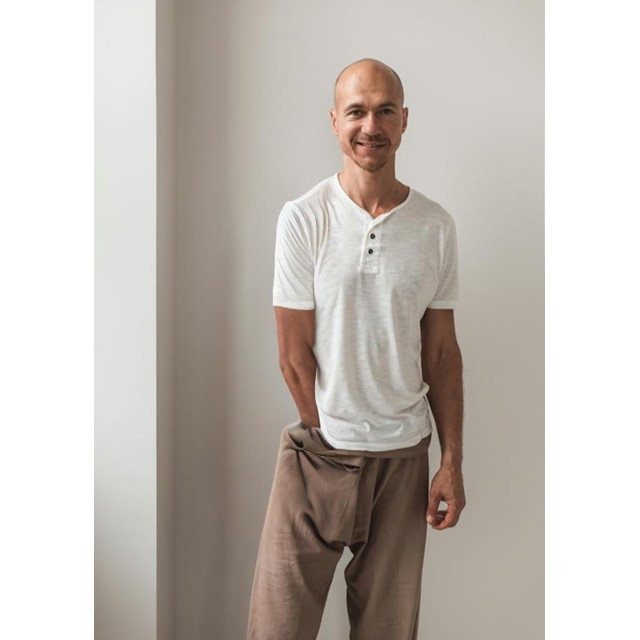} & \includegraphics[width=0.2\linewidth]{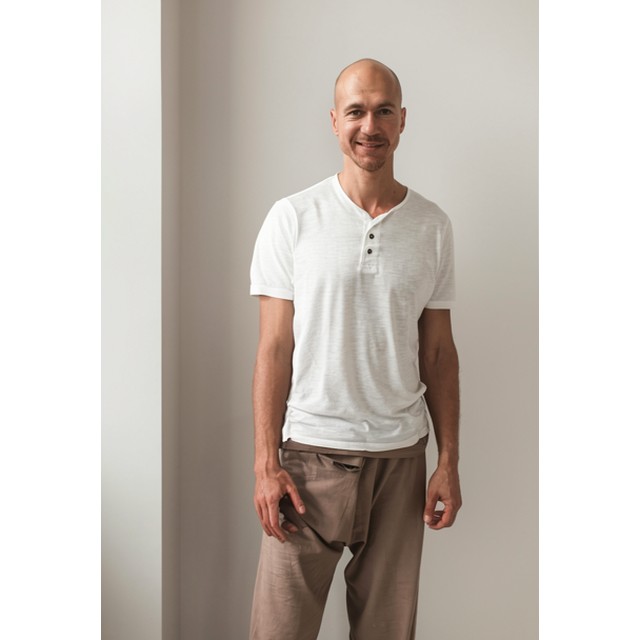} & \includegraphics[width=0.2\linewidth]{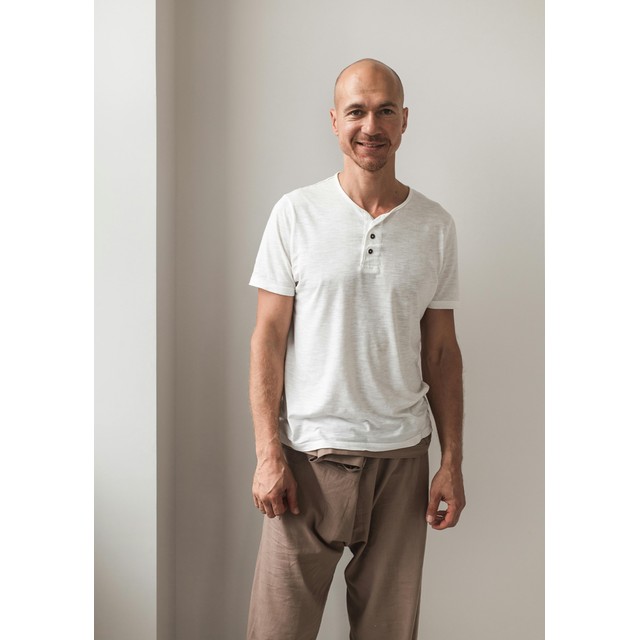} \\
\includegraphics[width=0.2\linewidth]{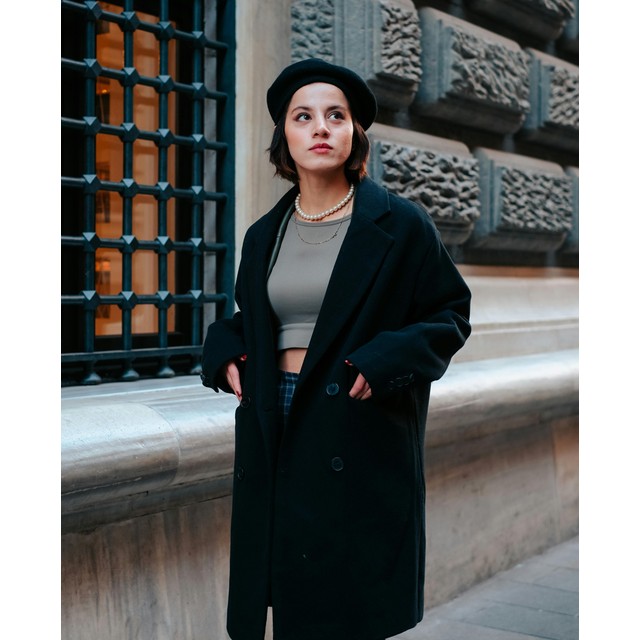} & \includegraphics[width=0.2\linewidth]{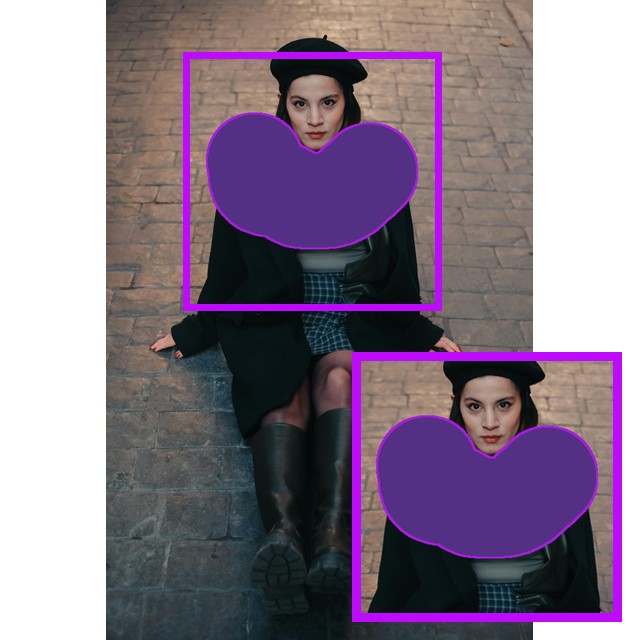} & \includegraphics[width=0.2\linewidth]{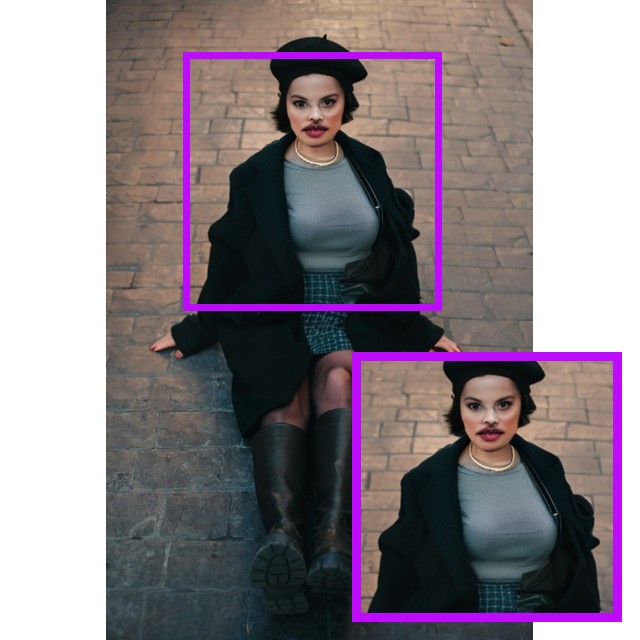} & \includegraphics[width=0.2\linewidth]{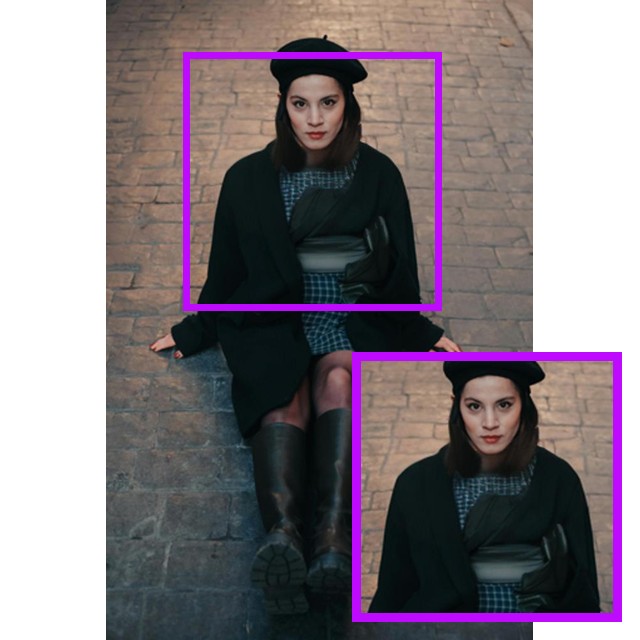} & \includegraphics[width=0.2\linewidth]{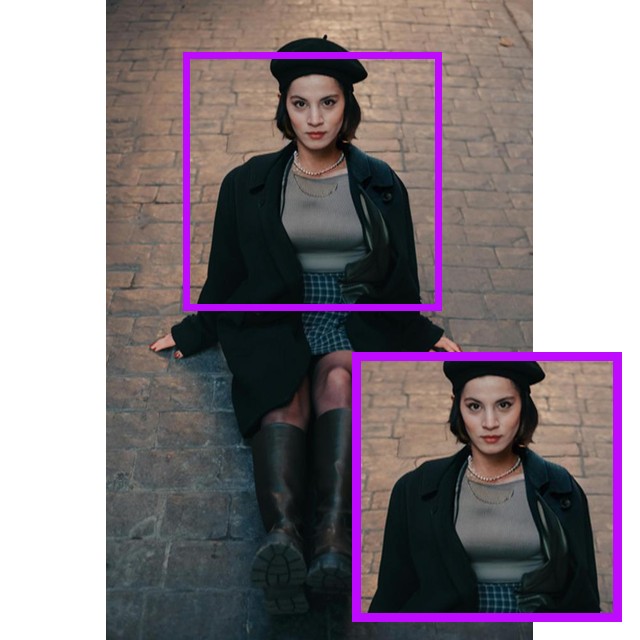} & \includegraphics[width=0.2\linewidth]{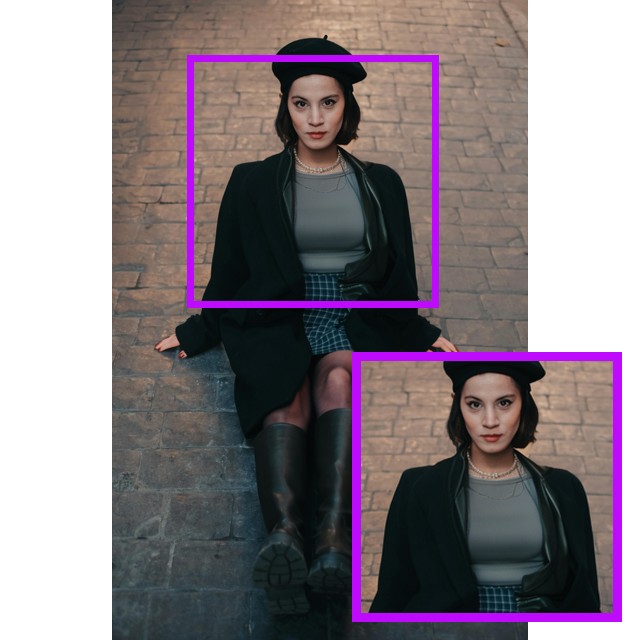} & \includegraphics[width=0.2\linewidth]{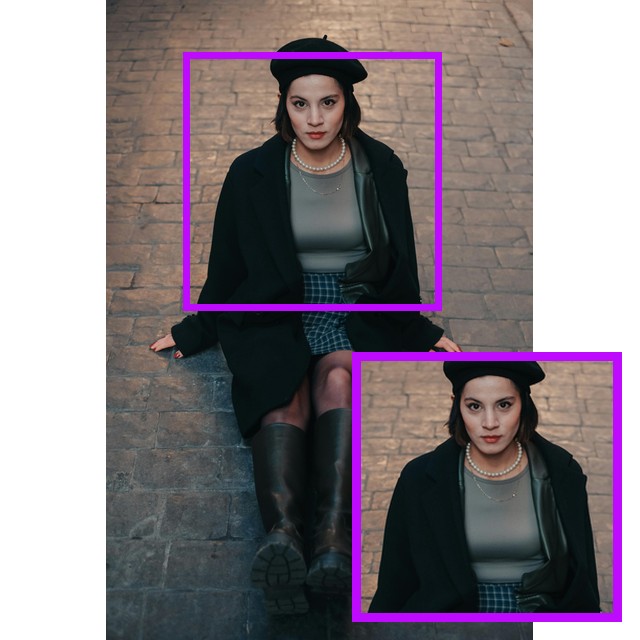} \\
\end{tabular}%
}
\vspace{-0.2cm}
\caption{\textbf{Qualitative single-reference human completion on CompleteMe~\citep{tsai2025completeme}.} Despite having no human-specific training, \modelname{} generates plausible human poses and appearances, whereas the baselines exhibit inconsistencies in clothing, limb structure, or person count.}
\label{fig:qual_completeme}
\end{figure*}

%% file: sections/X_additional_quals.tex
\section{Additional Qualitative Examples}
\label{sec:app:additional-quals}

Figs.~\ref{fig:qual_megadepth_multiref},
\ref{fig:qual_megadepth_diverse_1}, and
\ref{fig:qual_megadepth_diverse_2} compare Nano Banana Pro, \modelnamesd{}, and
\modelname{} on additional examples. Each row contains four references,
a masked query, and enlarged crops (purple boxes) of the synthesized region. 
Nano Banana Pro frequently appears to copy visually similar content from a
reference view without fully transforming it into the query view. Consequently,
its completions often have incorrect perspective, scale, or placement and can
be visibly inconsistent with the surrounding target image. In contrast,
\modelnamesd{} uses the multi-view evidence to produce target-frame-consistent
structure: it recovers the appropriate architectural layout, including arches,
columns, fa\c{c}ade reliefs, and repeated elements, across the diverse landmark
scenes. \modelname{} retains these geometric benefits while producing the
sharpest and most detailed completions, particularly for fine repeated texture
and thin architectural boundaries. Thus, \modelnamesd{} demonstrates that warp
conditioning improves multi-view completion even with the SD2-Inpainting backbone, while
the stronger \modelname{} backbone further improves the fidelity of the
reconstructed detail.

%% file: figures/X_megadepth_multiref_qual.tex
\begin{figure*}[t]
\centering
\setlength{\tabcolsep}{1.5pt}\renewcommand{\arraystretch}{1}
\resizebox{\linewidth}{!}{%
\begin{tabular}{cccccc}
References & Masked query & Nano Banana Pro & \textbf{\modelnamesd} & \textbf{\modelname} & Ground truth \\
\includegraphics[width=0.2\linewidth]{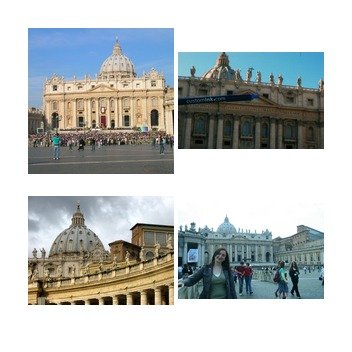} & \includegraphics[width=0.2\linewidth]{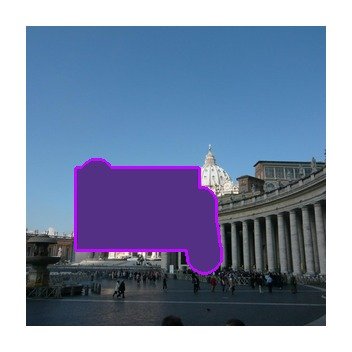} & \includegraphics[width=0.2\linewidth]{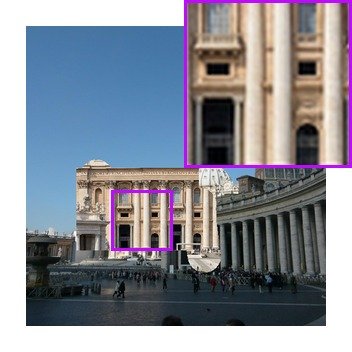} & \includegraphics[width=0.2\linewidth]{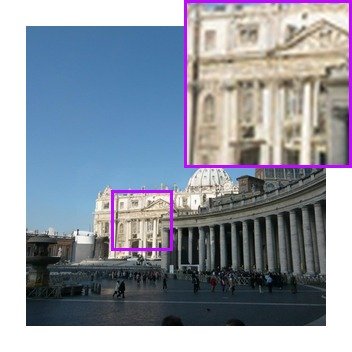} & \includegraphics[width=0.2\linewidth]{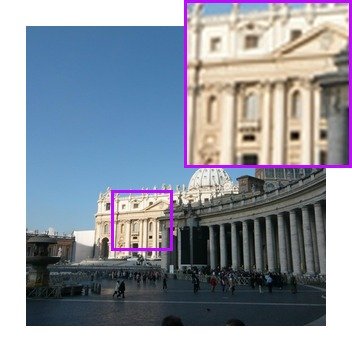} & \includegraphics[width=0.2\linewidth]{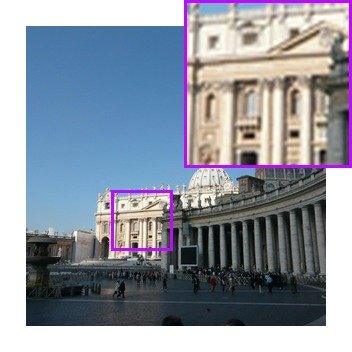} \\
\includegraphics[width=0.2\linewidth]{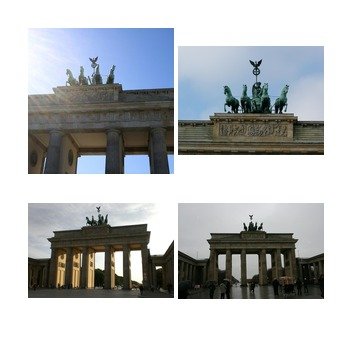} & \includegraphics[width=0.2\linewidth]{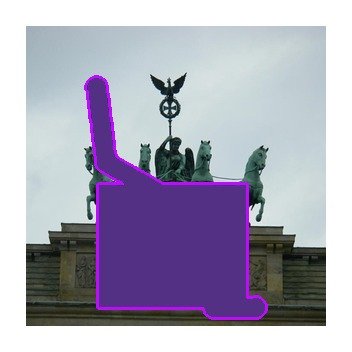} & \includegraphics[width=0.2\linewidth]{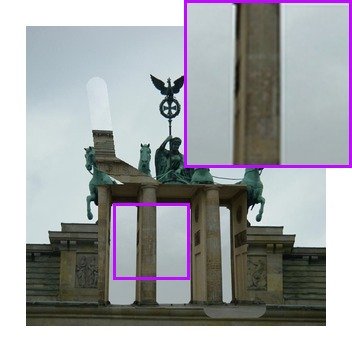} & \includegraphics[width=0.2\linewidth]{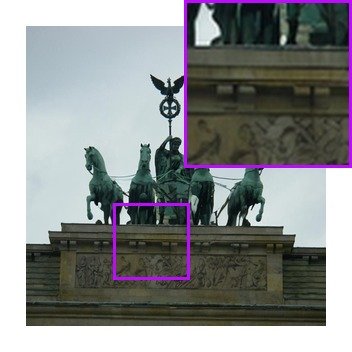} & \includegraphics[width=0.2\linewidth]{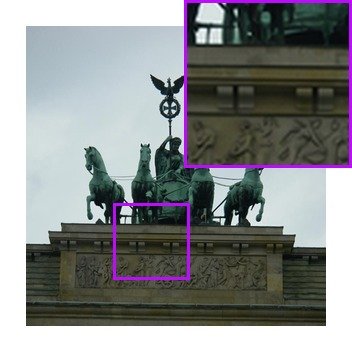} & \includegraphics[width=0.2\linewidth]{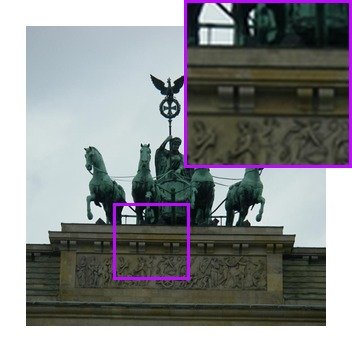} \\
\includegraphics[width=0.2\linewidth]{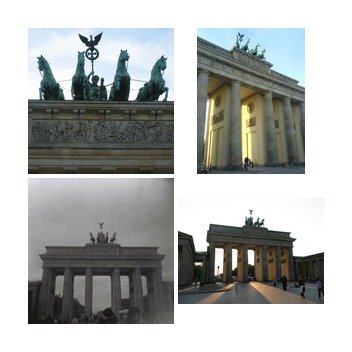} & \includegraphics[width=0.2\linewidth]{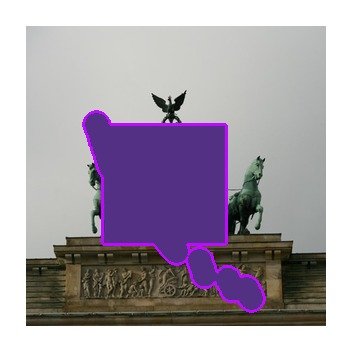} & \includegraphics[width=0.2\linewidth]{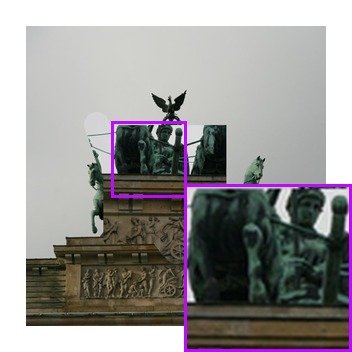} & \includegraphics[width=0.2\linewidth]{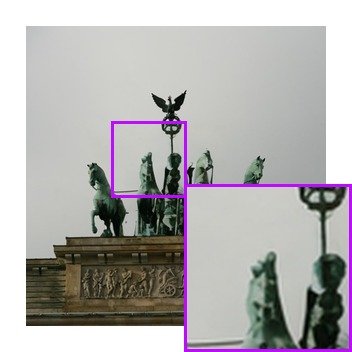} & \includegraphics[width=0.2\linewidth]{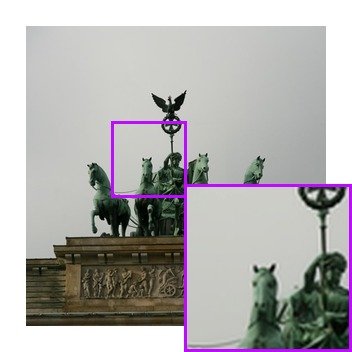} & \includegraphics[width=0.2\linewidth]{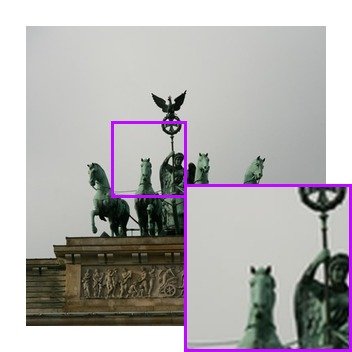} \\
\includegraphics[width=0.2\linewidth]{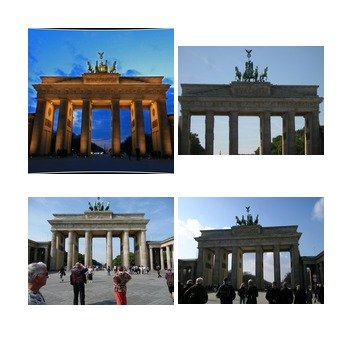} & \includegraphics[width=0.2\linewidth]{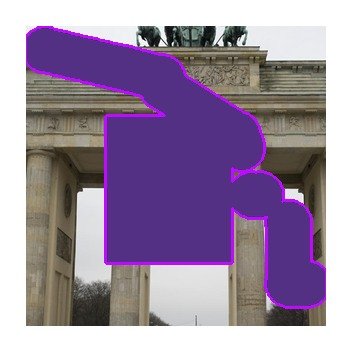} & \includegraphics[width=0.2\linewidth]{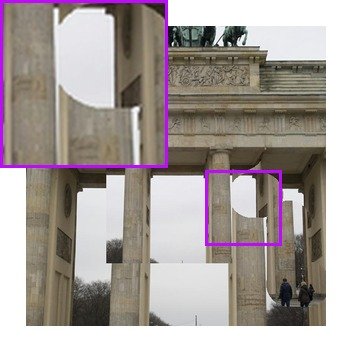} & \includegraphics[width=0.2\linewidth]{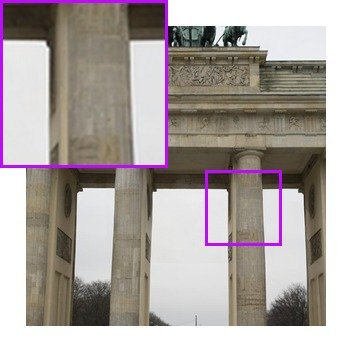} & \includegraphics[width=0.2\linewidth]{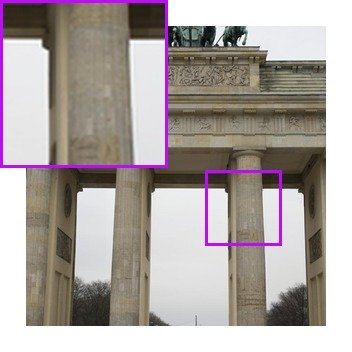} & \includegraphics[width=0.2\linewidth]{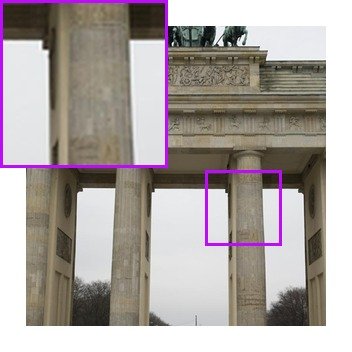} \\
\end{tabular}%
}
\vspace{-0.3cm}
\caption{\textbf{Qualitative multi-reference completion on MegaDepth (4 references).}}
\label{fig:qual_megadepth_multiref}
\end{figure*}

%% file: figures/X_megadepth_diverse_qual.tex
\begin{figure*}[t]
\centering
\setlength{\tabcolsep}{1.5pt}\renewcommand{\arraystretch}{1}
\resizebox{\linewidth}{!}{%
\begin{tabular}{cccccc}
References & Masked query & Nano Banana Pro & \textbf{\modelnamesd} & \textbf{\modelname} & Ground truth \\
\includegraphics[width=0.2\linewidth]{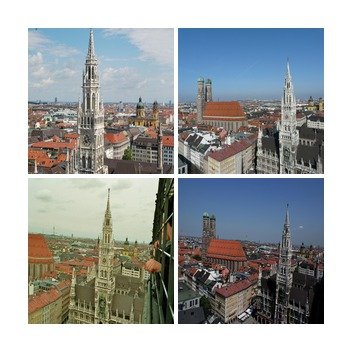} & \includegraphics[width=0.2\linewidth]{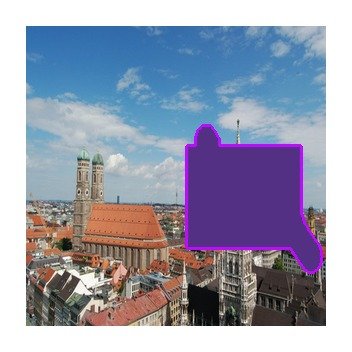} & \includegraphics[width=0.2\linewidth]{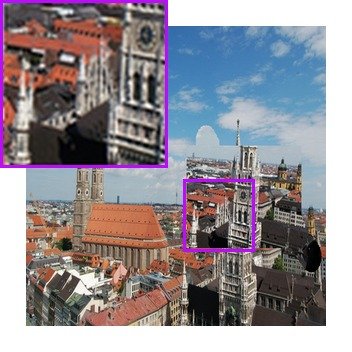} & \includegraphics[width=0.2\linewidth]{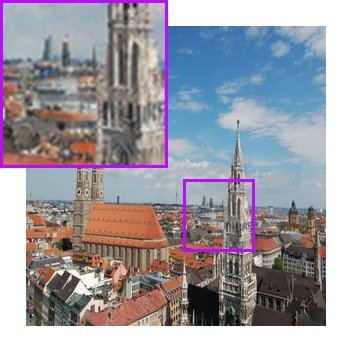} & \includegraphics[width=0.2\linewidth]{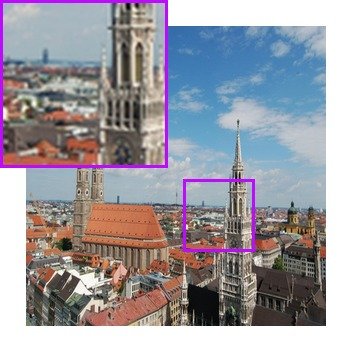} & \includegraphics[width=0.2\linewidth]{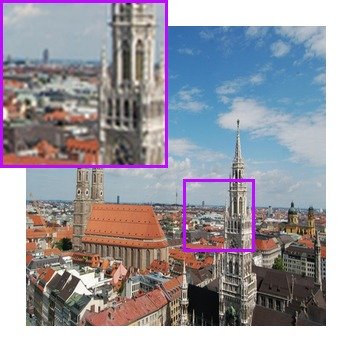} \\
\includegraphics[width=0.2\linewidth]{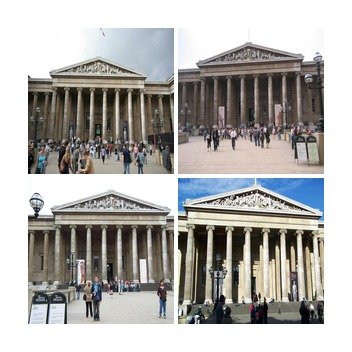} & \includegraphics[width=0.2\linewidth]{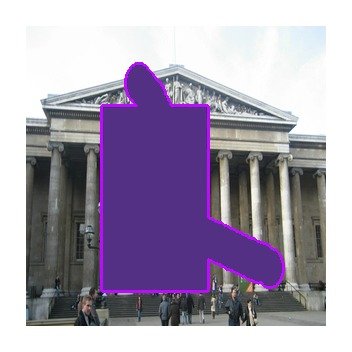} & \includegraphics[width=0.2\linewidth]{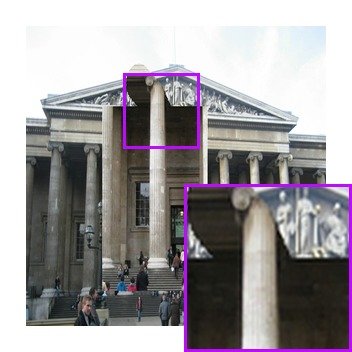} & \includegraphics[width=0.2\linewidth]{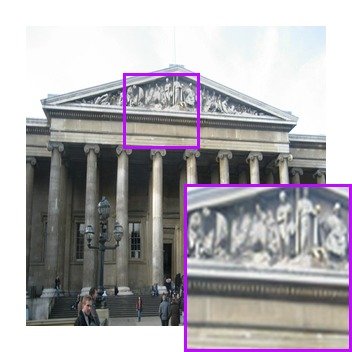} & \includegraphics[width=0.2\linewidth]{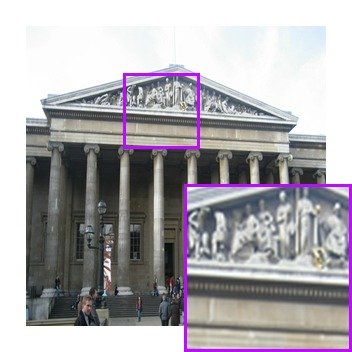} & \includegraphics[width=0.2\linewidth]{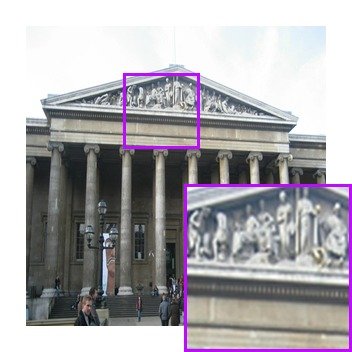} \\
\includegraphics[width=0.2\linewidth]{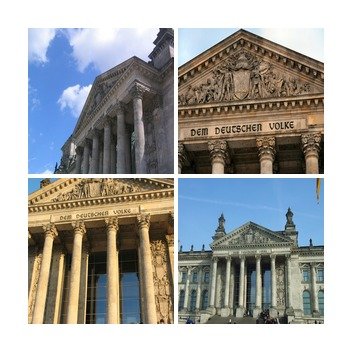} & \includegraphics[width=0.2\linewidth]{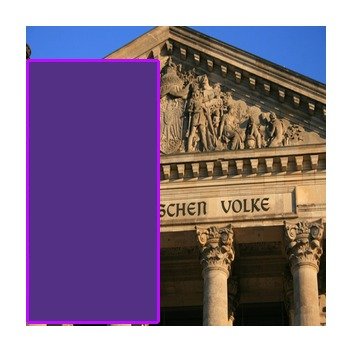} & \includegraphics[width=0.2\linewidth]{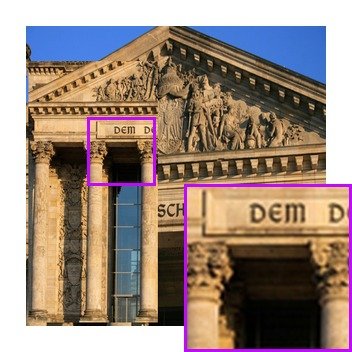} & \includegraphics[width=0.2\linewidth]{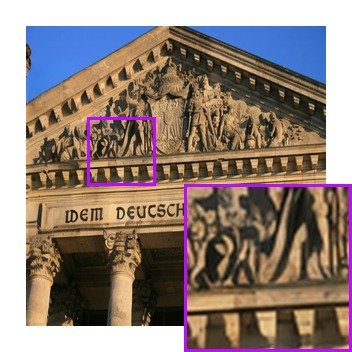} & \includegraphics[width=0.2\linewidth]{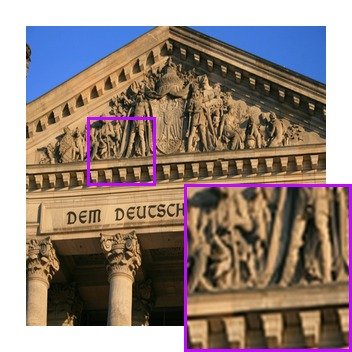} & \includegraphics[width=0.2\linewidth]{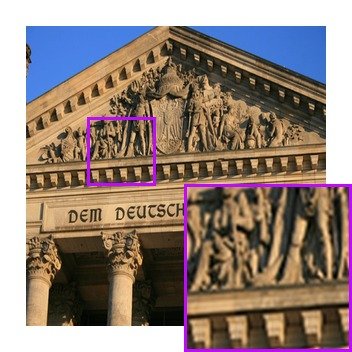} \\
\includegraphics[width=0.2\linewidth]{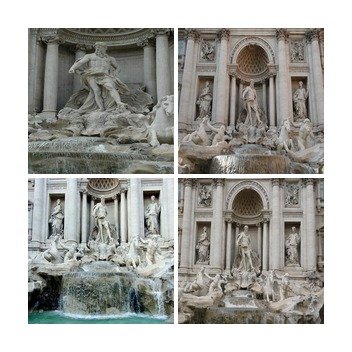} & \includegraphics[width=0.2\linewidth]{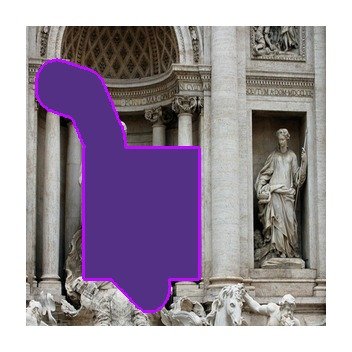} & \includegraphics[width=0.2\linewidth]{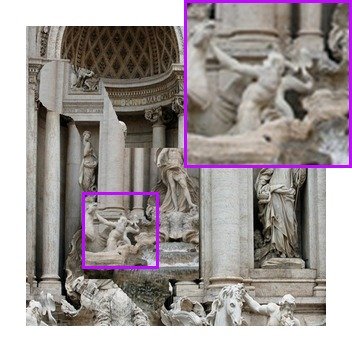} & \includegraphics[width=0.2\linewidth]{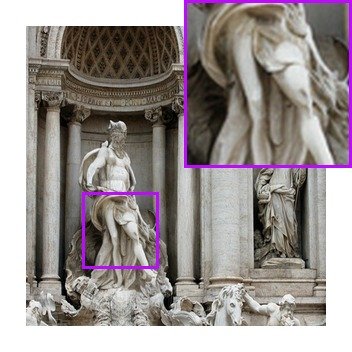} & \includegraphics[width=0.2\linewidth]{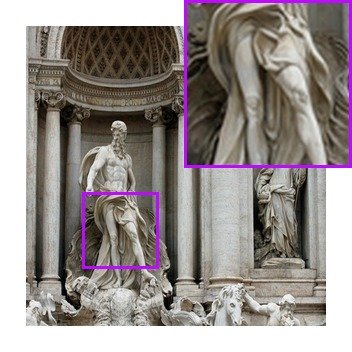} & \includegraphics[width=0.2\linewidth]{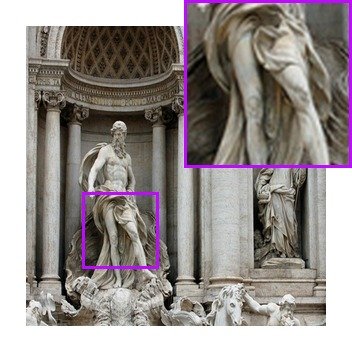} \\
\includegraphics[width=0.2\linewidth]{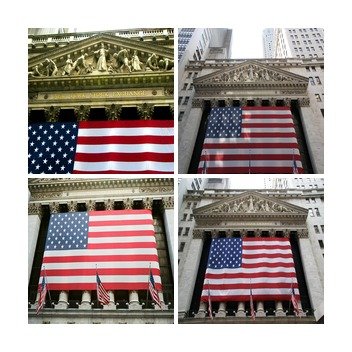} & \includegraphics[width=0.2\linewidth]{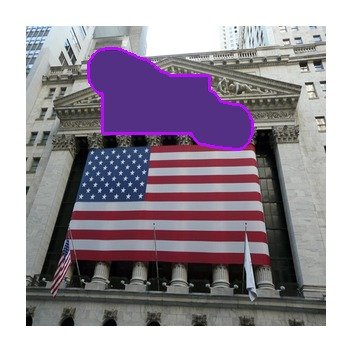} & \includegraphics[width=0.2\linewidth]{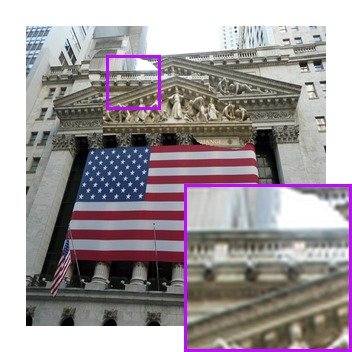} & \includegraphics[width=0.2\linewidth]{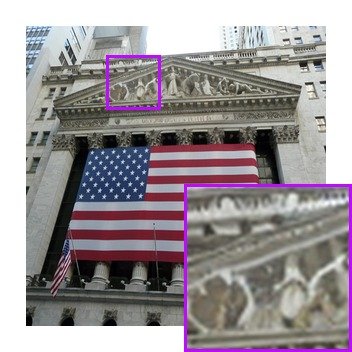} & \includegraphics[width=0.2\linewidth]{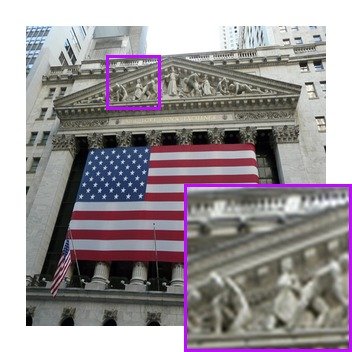} & \includegraphics[width=0.2\linewidth]{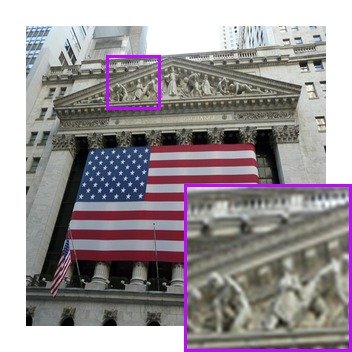} \\
\includegraphics[width=0.2\linewidth]{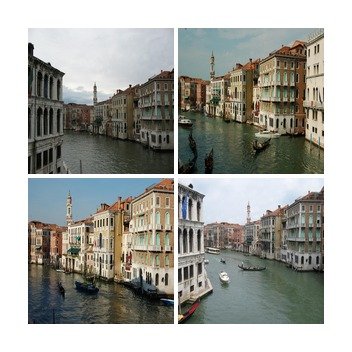} & \includegraphics[width=0.2\linewidth]{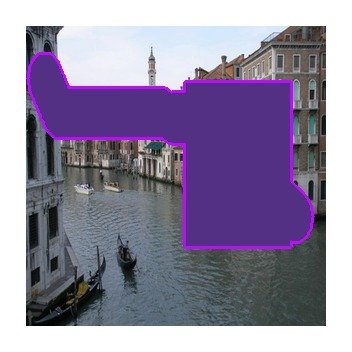} & \includegraphics[width=0.2\linewidth]{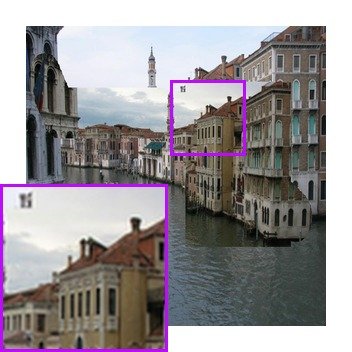} & \includegraphics[width=0.2\linewidth]{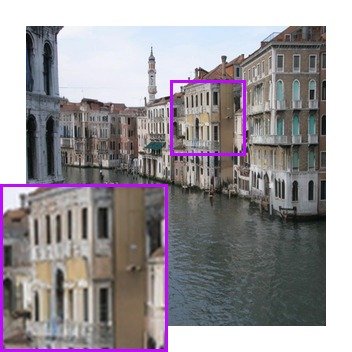} & \includegraphics[width=0.2\linewidth]{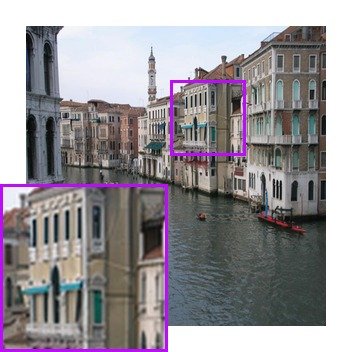} & \includegraphics[width=0.2\linewidth]{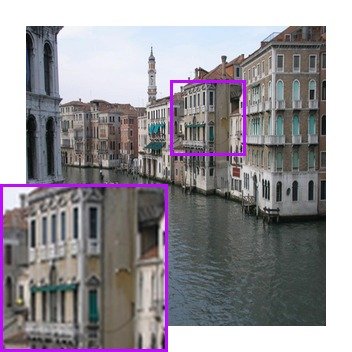} \\
\end{tabular}%
}
\vspace{-0.3cm}
\caption{\textbf{Qualitative multi-reference completion on diverse MegaDepth landmarks}, part 1.}
\label{fig:qual_megadepth_diverse_1}
\end{figure*}

\begin{figure*}[t]
\centering
\setlength{\tabcolsep}{1.5pt}\renewcommand{\arraystretch}{1}
\resizebox{\linewidth}{!}{%
\begin{tabular}{cccccc}
References & Masked query & Nano Banana Pro & \textbf{\modelnamesd} & \textbf{\modelname} & Ground truth \\
\includegraphics[width=0.2\linewidth]{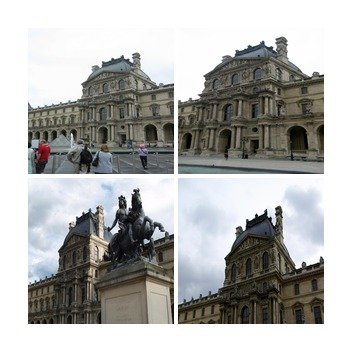} & \includegraphics[width=0.2\linewidth]{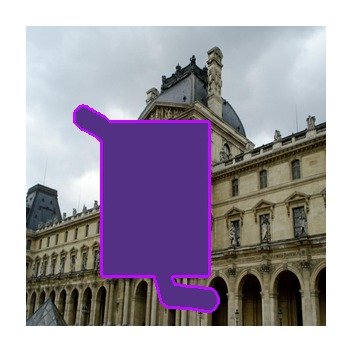} & \includegraphics[width=0.2\linewidth]{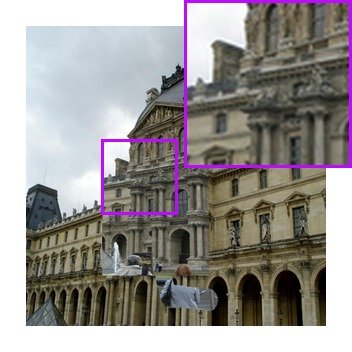} & \includegraphics[width=0.2\linewidth]{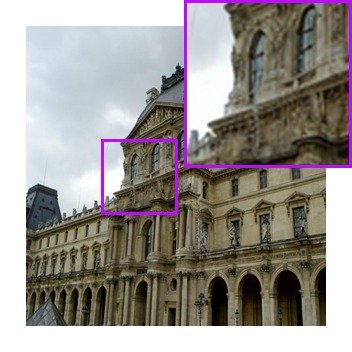} & \includegraphics[width=0.2\linewidth]{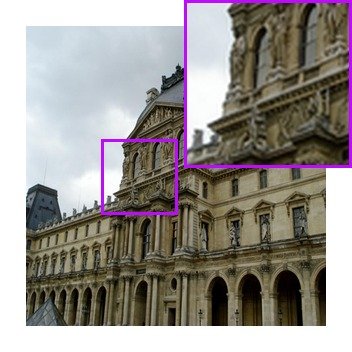} & \includegraphics[width=0.2\linewidth]{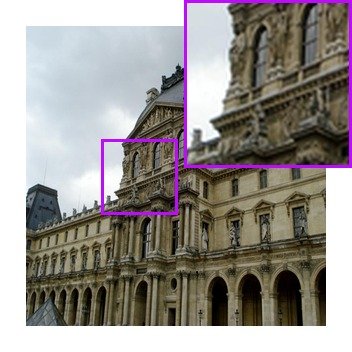} \\
\includegraphics[width=0.2\linewidth]{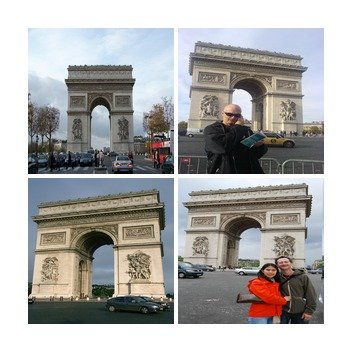} & \includegraphics[width=0.2\linewidth]{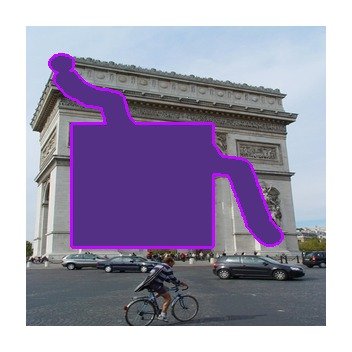} & \includegraphics[width=0.2\linewidth]{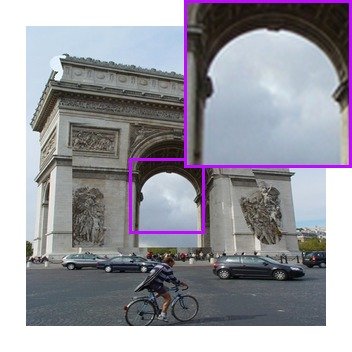} & \includegraphics[width=0.2\linewidth]{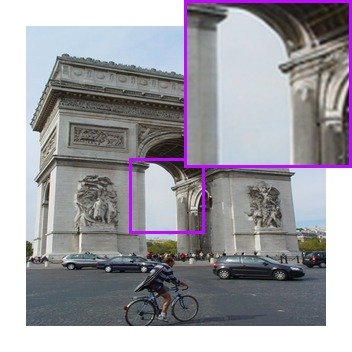} & \includegraphics[width=0.2\linewidth]{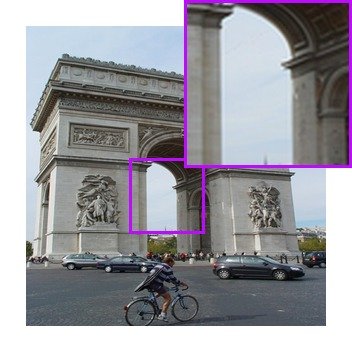} & \includegraphics[width=0.2\linewidth]{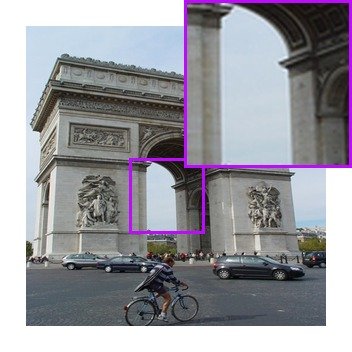} \\
\includegraphics[width=0.2\linewidth]{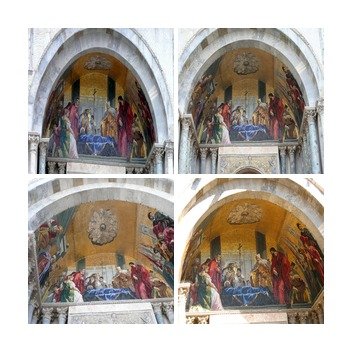} & \includegraphics[width=0.2\linewidth]{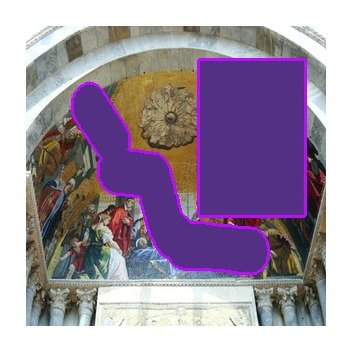} & \includegraphics[width=0.2\linewidth]{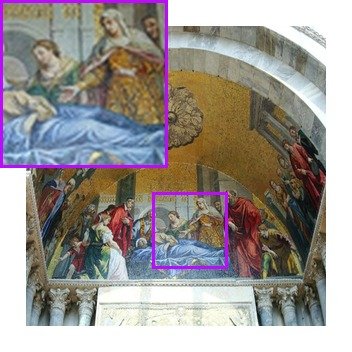} & \includegraphics[width=0.2\linewidth]{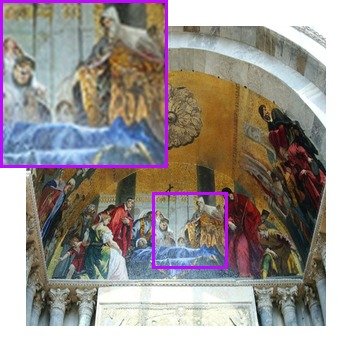} & \includegraphics[width=0.2\linewidth]{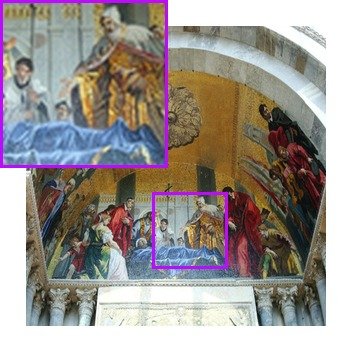} & \includegraphics[width=0.2\linewidth]{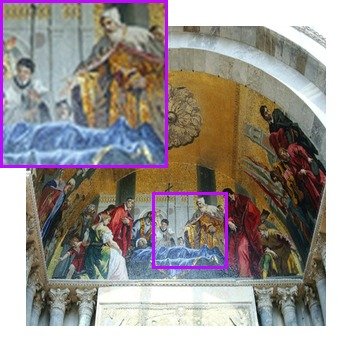} \\
\includegraphics[width=0.2\linewidth]{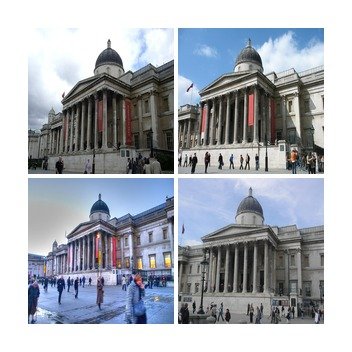} & \includegraphics[width=0.2\linewidth]{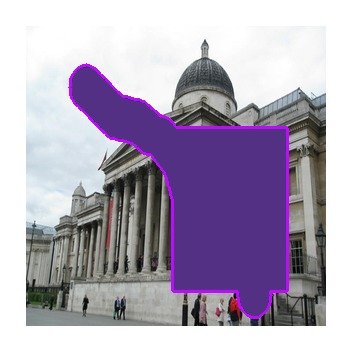} & \includegraphics[width=0.2\linewidth]{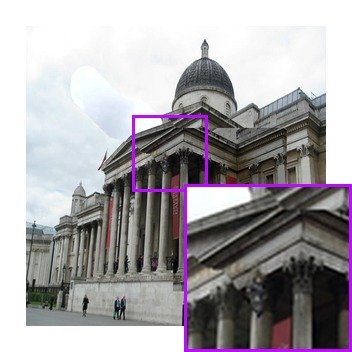} & \includegraphics[width=0.2\linewidth]{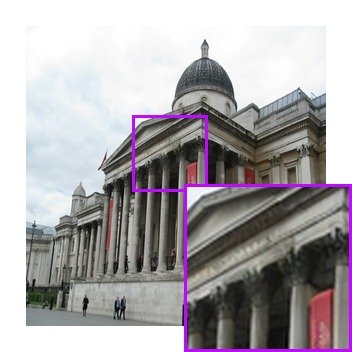} & \includegraphics[width=0.2\linewidth]{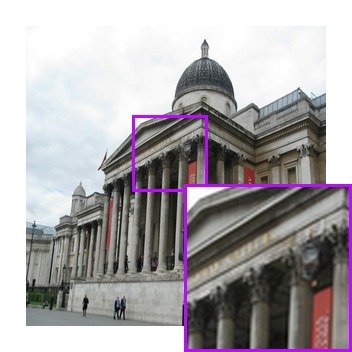} & \includegraphics[width=0.2\linewidth]{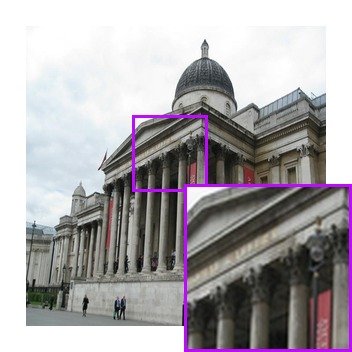} \\
\includegraphics[width=0.2\linewidth]{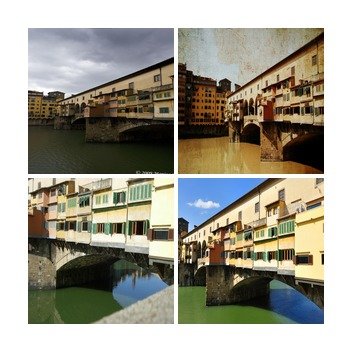} & \includegraphics[width=0.2\linewidth]{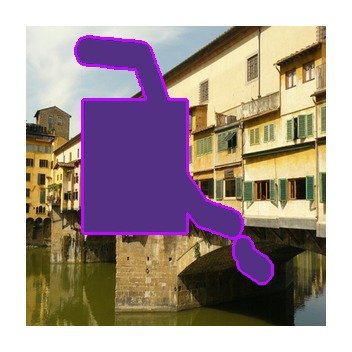} & \includegraphics[width=0.2\linewidth]{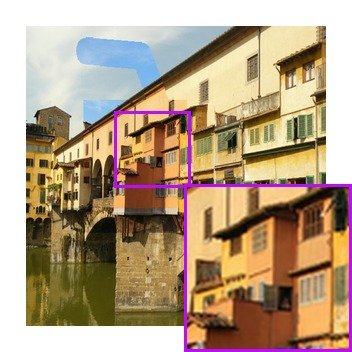} & \includegraphics[width=0.2\linewidth]{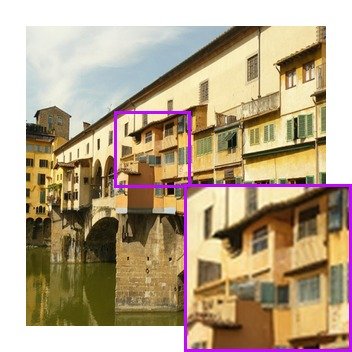} & \includegraphics[width=0.2\linewidth]{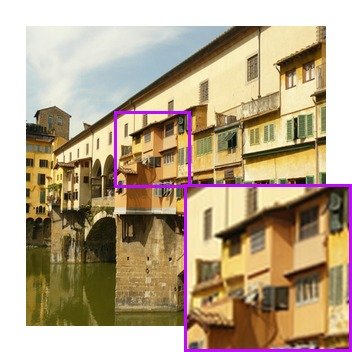} & \includegraphics[width=0.2\linewidth]{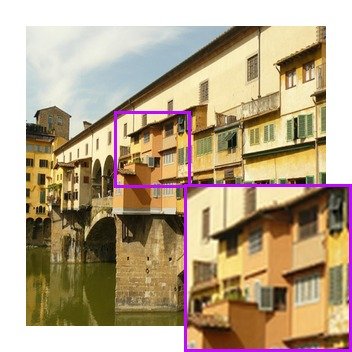} \\
\includegraphics[width=0.2\linewidth]{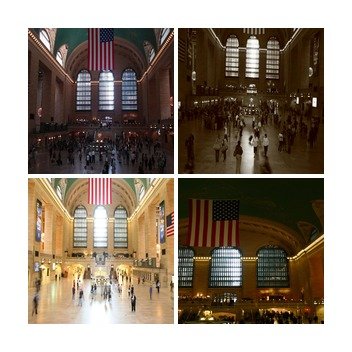} & \includegraphics[width=0.2\linewidth]{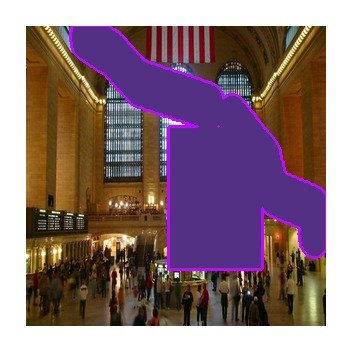} & \includegraphics[width=0.2\linewidth]{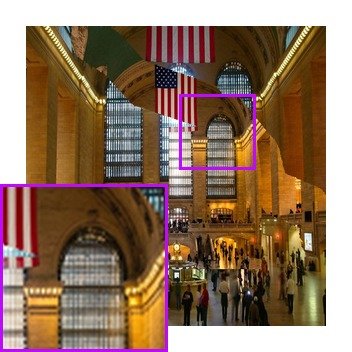} & \includegraphics[width=0.2\linewidth]{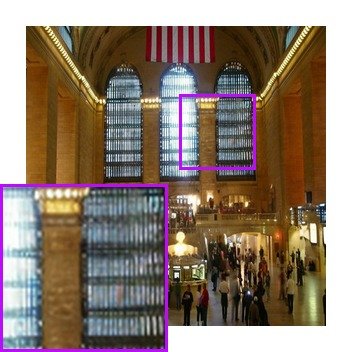} & \includegraphics[width=0.2\linewidth]{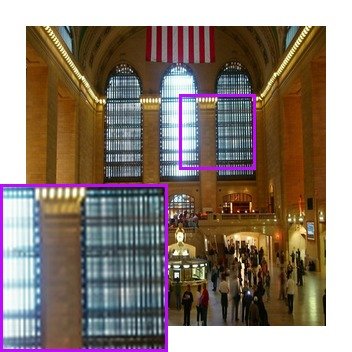} & \includegraphics[width=0.2\linewidth]{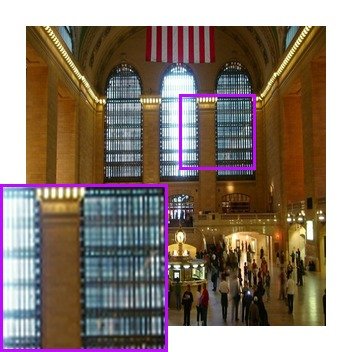} \\
\end{tabular}%
}
\vspace{-0.3cm}
\caption{\textbf{Qualitative multi-reference completion on diverse MegaDepth landmarks}, part 2.}
\label{fig:qual_megadepth_diverse_2}
\end{figure*}

%% file: sections/X_failures.tex
\section{Limitations}
\label{sec:app:limitations}

\input{figures/X_failure_qual}
\input{figures/X_failure_zoom}

\modelname{} can produce visually convincing completions while missing
precise spatial alignment or fine detail. The displacement examples
in Fig.~\ref{fig:limitations} preserve the main structures and appearance
but shift some elements relative to the ground truth, reducing pixelwise
accuracy (Fig.~\ref{fig:failures-zoom}). Thin structures can also be simplified or reconstructed
incorrectly.
Large missing regions present a further challenge: the model may
generate plausible content that does not match the true scene layout.
The outpainting example in Fig.~\ref{fig:limitations}(d) illustrates this
distinction. The completion preserves the target's monochrome appearance
despite receiving color references, but reconstructs some scene elements
incorrectly. Thus, visual coherence does not always imply pixel-perfect
recovery of the underlying scene, especially when the ground truth contains elements that cannot be deduced from the given context and references (\eg, the shape and position of the clouds).

%% file: figures/X_failure_qual.tex
\begin{figure*}[t]
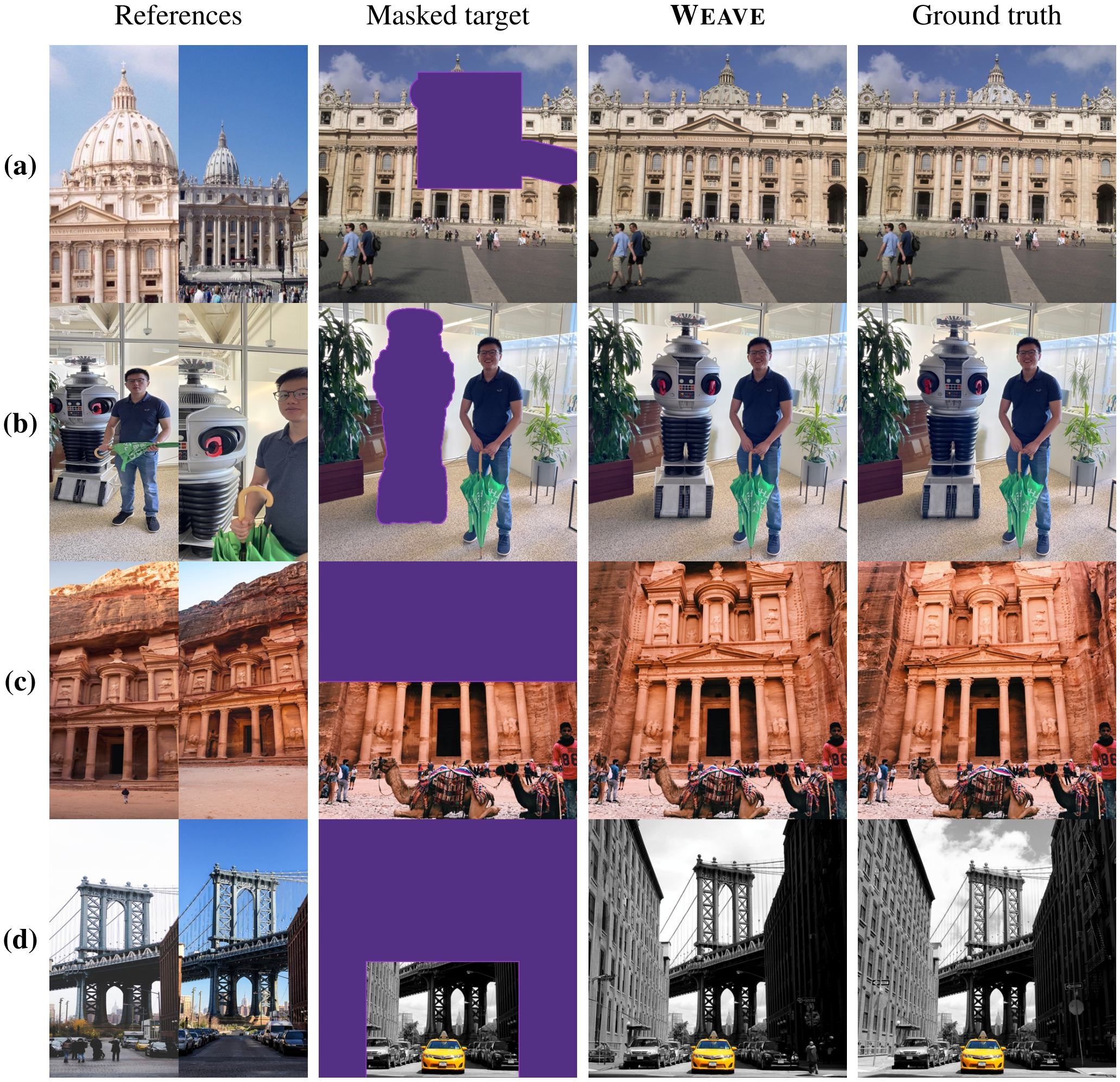

\centering
\setlength{\tabcolsep}{2pt}
\renewcommand{\arraystretch}{1}

\newcommand{\failurepanel}[2]{%
  \raisebox{-0.5\height}{%
    \includegraphics[width=0.225\linewidth]{assets/failures_fig/f#1_#2.jpg}}%
}

\begin{tabular}{@{}ccccc@{}}
 & References & Masked target & \textbf{\modelname{}} & Ground truth \\[4pt]

\textbf{(a)} &
\failurepanel{2}{refs} &
\failurepanel{2}{masked} &
\failurepanel{2}{ours} &
\failurepanel{2}{gt} \\[5pt]

\textbf{(b)} &
\failurepanel{5}{refs} &
\failurepanel{5}{masked} &
\failurepanel{5}{ours} &
\failurepanel{5}{gt} \\[5pt]

\textbf{(c)} &
\failurepanel{3}{refs} &
\failurepanel{3}{masked} &
\failurepanel{3}{ours} &
\failurepanel{3}{gt} \\[5pt]

\textbf{(d)} &
\failurepanel{4}{refs} &
\failurepanel{4}{masked} &
\failurepanel{4}{ours} &
\failurepanel{4}{gt} \\
\end{tabular}
\vspace{-0.2cm}

\caption{\textbf{Qualitative limitations.}
\textbf{(a, b)}~The main structures and appearance are preserved,
but small spatial offsets cause misalignment with ground truth.
\textbf{(c)}~The extended fa\c{c}ade is coherent, but its upper storey
has incorrect lighting.
\textbf{(d)}~The completion retains the target's monochrome appearance
despite color references, but reconstructs parts of the background incorrectly.}
\label{fig:failures}
\label{fig:limitations}
\end{figure*}

%% file: figures/X_failure_zoom.tex
\begin{figure}[t]\centering
\setlength{\tabcolsep}{1pt}\renewcommand{\arraystretch}{0.3}
\resizebox{\linewidth}{!}{%
\begin{tabular}{@{}ccc@{}}
{\textbf{\modelname}} & {Ground Truth} & {$|$error$|$ in hole} \\[1pt]
\includegraphics[width=0.32\linewidth]{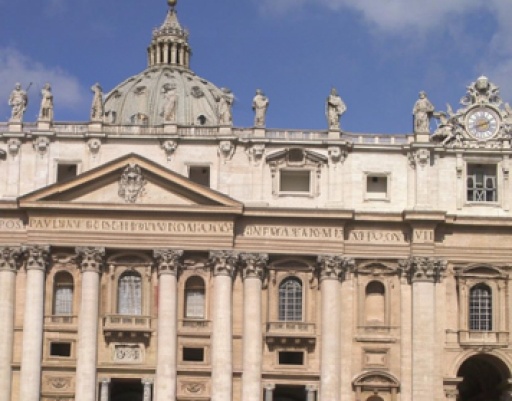} &
\includegraphics[width=0.32\linewidth]{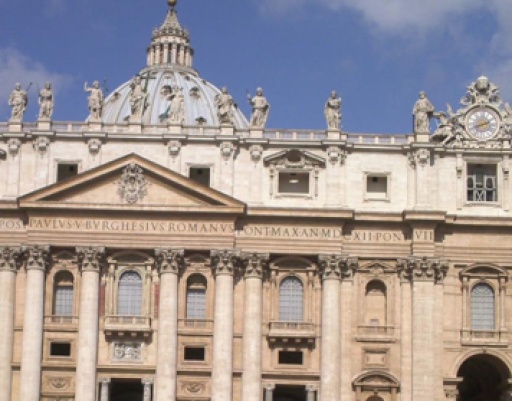} &
\includegraphics[width=0.32\linewidth]{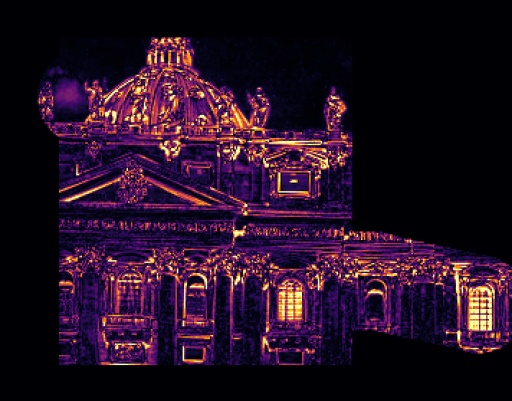} \\
\includegraphics[width=0.32\linewidth]{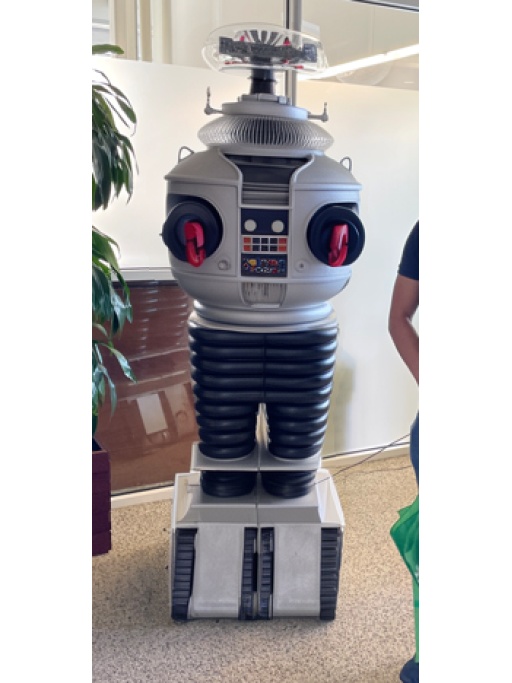} &
\includegraphics[width=0.32\linewidth]{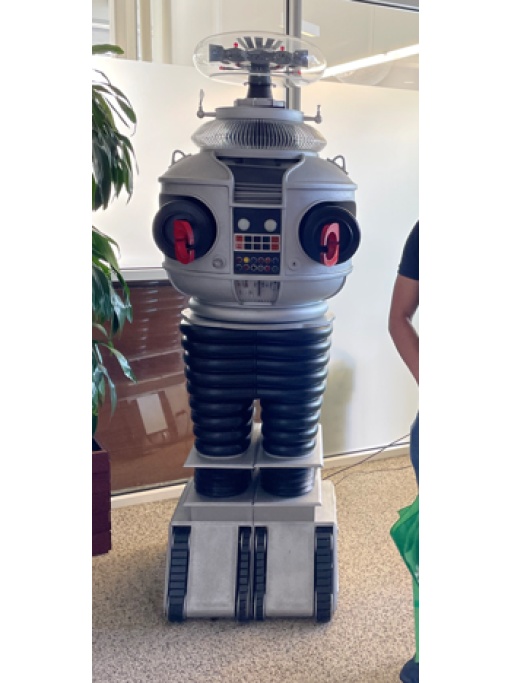} &
\includegraphics[width=0.32\linewidth]{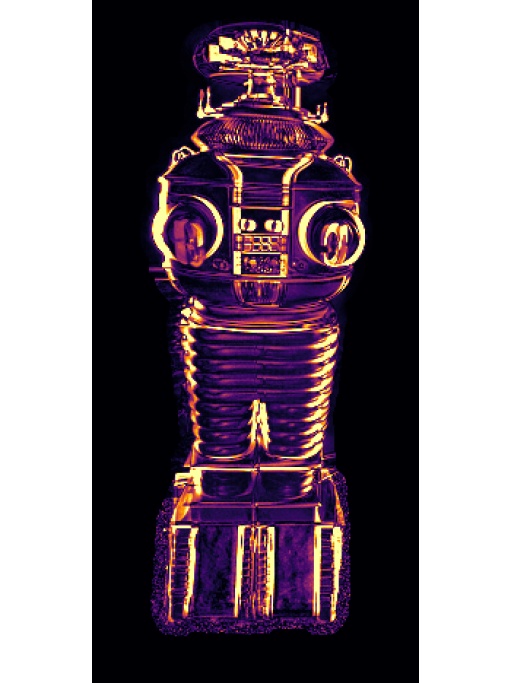} \\
\end{tabular}%
}
\vspace{-0.2cm}
\caption{\textbf{Small spatial offsets reduce pixelwise accuracy.}
Magnified crops of the fa\c{c}ade (top) and figurine (bottom) from
Fig.~\ref{fig:failures}(a,b). The completions closely resemble the
ground truth, but small misalignments produce errors along architectural
edges, the figurine's silhouette, and panel boundaries.
The right column shows absolute pixelwise error within the masked region.}
\label{fig:failures-zoom}
\end{figure}